\documentclass[5p,times]{elsarticle}
\usepackage[T1]{fontenc}
\usepackage[utf8]{inputenc}
\usepackage{times}

\usepackage{amsmath,amssymb}
\usepackage{booktabs,array,graphicx,float,xcolor,multirow,colortbl}
\definecolor{firstc}{HTML}{B7E1A1}\definecolor{secondc}{HTML}{E3F1BC}\definecolor{thirdc}{HTML}{FFF4B3}
\definecolor{oursbg}{HTML}{EEF3FA}\definecolor{dnegc}{HTML}{C0392B}\definecolor{dposc}{HTML}{8A8A8A}
\newcommand{\first}[1]{\textbf{#1}}
\newcommand{\second}[1]{\underline{#1}}
\newcommand{\third}[1]{#1}

\usepackage[labelsep=period,font=small,labelfont=bf]{caption}
\usepackage{enumitem}
\usepackage[colorlinks=true,allcolors=blue]{hyperref}
\usepackage{xurl}
\usepackage{etoolbox}
\usepackage[switch]{lineno}
\graphicspath{{figures/}}
\biboptions{sort&compress}

\providecommand{\fc}{\textit{f.c.}}

\newcommand{\AblBRng}{$-$11.8 to $-$3.3}

\newcommand{\AblKallRng}{$-$0.1 to +0.2}

\newcommand{\AblLastRng}{$-$4.0 to $-$0.1}

\newcommand{\AblMRng}{$-$4.8 to $-$1.4}

\newcommand{\AblTokLoRng}{$-$3.4 to $-$0.2}

\newcommand{\AblWfourRng}{$-$1.0 to +1.5}

\newcommand{\AblWhalfRng}{$-$5.8 to $-$1.5}

\newcommand{\AblWoneRng}{$-$2.8 to $-$0.4}

\newcommand{\AblXloRng}{$-$1.8 to +0.2}
\newcommand{\BelowMv}{0 of 8 categories}
\newcommand{\BelowRi}{3 of 30 categories (toy\_brick, vcpill, woodstick)}

\newcommand{\BootReps}{10000}
\newcommand{\BootSeed}{17}
\newcommand{\BsCatsSixteen}{9 of 33}
\newcommand{\BsCatsSixtyFour}{0 of 33}
\newcommand{\BsCatsThirtyTwo}{1 of 33}
\newcommand{\BsFallback}{visa: 15 of 411}

\newcommand{\BsGeMaxDrop}{0.5}

\newcommand{\BsSixteenHi}{1.4}
\newcommand{\BsSixteenLo}{0.3}
\newcommand{\BsSixteenPapHi}{2.2}
\newcommand{\BsSixteenPapLo}{0.3}

\newcommand{\ContMpddB}{0.7297}
\newcommand{\ContMpddClean}{0.8595}
\newcommand{\ContMpddFull}{0.7244}
\newcommand{\CostBMv}{1.47}
\newcommand{\CostBRi}{1.35}

\newcommand{\CostPgmsMv}{1.70}
\newcommand{\CostPgmsRi}{2.07}
\newcommand{\CostRelMv}{+16\,\%}
\newcommand{\CostRelRi}{+54\,\%}

\newcommand{\DecOverall}{confirmed on both sealed sets (fixed-map bootstrap criterion met; observed gains $\geq$ 0.010)}

\newcommand{\DiffBonfMv}{\mbox{[0.0372, 0.1238]}}
\newcommand{\DiffBonfRi}{\mbox{[0.0909, 0.1002]}}

\newcommand{\DiffCiMv}{\mbox{[0.0421, 0.1184]}}
\newcommand{\DiffCiRi}{\mbox{[0.0914, 0.0996]}}
\newcommand{\DiffMv}{+0.0783}
\newcommand{\DiffRi}{+0.0954}

\newcommand{\EnvGpu}{NVIDIA L4}
\newcommand{\EnvPackages}{78}
\newcommand{\EnvPython}{3.12.3}
\newcommand{\EnvTorch}{2.14.1+cu130}

\newcommand{\HpBlocks}{6/12/18/24}
\newcommand{\HpC}{1024}
\newcommand{\HpCanvas}{2048}
\newcommand{\HpGrid}{48}
\newcommand{\HpK}{64}
\newcommand{\HpKq}{19}
\newcommand{\HpMinRefs}{8}
\newcommand{\HpNBlocks}{24}
\newcommand{\HpP}{2304}
\newcommand{\HpPriorR}{1024}
\newcommand{\HpTiles}{3}
\newcommand{\HpTokRes}{768}
\newcommand{\HpW}{2}
\newcommand{\HpX}{0.3}
\newcommand{\LockFiles}{199}

\newcommand{\MFourPosthocPairs}{Paired fixed-map bootstrap intervals were computed with the locked comparison code and the same resamples as the sealed run, which reproduces the sealed PriMuS $-$ $B$ intervals exactly. They are exploratory and not corrected for multiplicity. On MVTec AD~2, PriMuS $-$ $z(M_4)$ alone is +0.0333 (95\,\% interval \mbox{[0.0009, 0.0640]}) and $z(M_4)$ alone $-$ $B$ is +0.0450 (\mbox{[$-$0.0126, 0.1092]}). On Real-IAD, PriMuS $-$ $z(M_4)$ alone is $-$0.0054 (\mbox{[$-$0.0082, $-$0.0023]}) and $z(M_4)$ alone $-$ $B$ is +0.1008 (\mbox{[0.0950, 0.1065]}). The fusion is therefore not uniformly better than the mutual map alone on held-out data. In AU-PRO@0.05 it is ahead on MVTec AD~2, with a lower bound close to zero, and slightly behind on Real-IAD. On Real-IAD it is clearly ahead in pixel AP (Table~\ref{tab:branches}). On Real-IAD the gain of the mutual map alone over $B$ exceeds the whole gain of PriMuS over $B$ (+0.1008 against +0.0954). On MVTec AD~2 it gives 57\,\% of that gain (+0.0450 of +0.0783), with an interval that includes zero.}

\newcommand{\MeanstdAupN}{3 of 4}

\newcommand{\MedianPapN}{3 of 4}

\newcommand{\MsCatSdMax}{0.0064}
\newcommand{\MsCatSdMaxName}{mvtec12/cable}

\newcommand{\MsMeanAll}{0.8449}
\newcommand{\MsNdep}{30}

\newcommand{\MsSdAll}{0.0002}
\newcommand{\MsSdMax}{0.0009}

\newcommand{\NHistory}{23}
\newcommand{\NIncidents}{24}

\newcommand{\PassesB}{10}
\newcommand{\PassesGlobal}{2}
\newcommand{\PassesPgms}{11}

\newcommand{\Practical}{0.010}

\newcommand{\ResMvB}{0.422}

\newcommand{\ResMvPgms}{0.500}
\newcommand{\ResMvPgmsVar}{0.516}

\newcommand{\ResRiB}{0.807}

\newcommand{\ResRiPgms}{0.902}

\newcommand{\ScopeGainHi}{4.8}
\newcommand{\ScopeGainLo}{1.4}

\newcommand{\TileCostHi}{2.0}
\newcommand{\TileCostLo}{0.0}
\newcommand{\TileGainPriorHi}{5.3}
\newcommand{\TileGainPriorLo}{1.2}
\newcommand{\TransCompMv}{PriMuS $-$ MuSc = +0.2070, 95\,\% interval \mbox{[0.1558, 0.2514]}; PriMuS $-$ MuSc-V2 = +0.2160, 95\,\% interval \mbox{[0.1681, 0.2602]} (descriptive)}
\newcommand{\TransCompRi}{PriMuS $-$ MuSc = +0.0973, 95\,\% interval \mbox{[0.0925, 0.1021]}; PriMuS $-$ MuSc-V2 = +0.1160, 95\,\% interval \mbox{[0.1105, 0.1216]} (descriptive)}


\usepackage[ruled,vlined,linesnumbered]{algorithm2e}
\SetAlgoCaptionSeparator{.}
\SetAlFnt{\small}\SetAlCapFnt{\small}\SetAlCapNameFnt{\small}
\DontPrintSemicolon
\SetArgSty{textnormal}
\let\oldnl\nl
\newcommand{\nonl}{\renewcommand{\nl}{\let\nl\oldnl}}
\AtBeginEnvironment{table}{\selectfont}
\AtBeginEnvironment{tabular}{\selectfont}
\usepackage{adjustbox}
\BeforeBeginEnvironment{tabular}{\begin{adjustbox}{max width=\linewidth,max totalheight=0.8\textheight}}
\AfterEndEnvironment{tabular}{\end{adjustbox}}
\newcommand{\RQ}[1]{\textbf{RQ#1}}

\AddToHook{shipout/after}{\global\hoffset=0pt}
\begin{document}
\begin{frontmatter}
\title{PriMuS: Transductive mutual scoring on foundation-model tokens improves a per-image anomaly detector for zero-shot industrial defect localization}
\author[a,b]{Nguyen Thanh Phong}
\ead{phong.2474802010304@vanlanguni.vn}
\author[a,b]{Tran An Ky}
\ead{ky.2474802010460@vanlanguni.vn}
\author[a,b]{Vo Nguyen Quoc Bao}
\ead{bao.vnq@vlu.edu.vn}
\author[a,b]{Ngo Hoang Tu}
\ead{tu.nh@vlu.edu.vn}
\author[c]{Tran Thien Thanh}
\ead{thanh.tran@ut.edu.vn}
\author[a,b]{Nguyen Thai Anh\corref{cor1}}
\ead{anh.nt@vlu.edu.vn}
\cortext[cor1]{Corresponding author.}
\address[a]{Future Communications and Computer Science Lab, Institute for Advanced Interdisciplinary Research, Van Lang University, Ho Chi Minh City, Vietnam}
\address[b]{Faculty of Electrical Engineering and Computing, Van Lang School of Technology, Van Lang University, Ho Chi Minh City, Vietnam}
\address[c]{Institute of Information Technology and Electrical-Electronics Engineering, Ho Chi Minh City University of Transport, Ho Chi Minh City, 70000, Vietnam}

\begin{abstract}
New products often need inspection before normal training images exist.
For zero-shot defect localization, we ask what transductive inference over an unlabeled batch adds to a per-image anomaly foundation model.
PriMuS (Prior and group-wise Mutual Scoring) trains no weights.
It sums two batch-standardized maps: the released AnomalyVFM detector's tiled high-resolution output and a mutual score between its tokens across the batch.
After preregistration, each method ran once on two benchmarks sealed during design, MVTec AD~2 and Real-IAD.
The primary metric was the category-averaged area under the per-region overlap curve up to a false-positive rate of 0.05.
PriMuS raised it over the detector's tiled map alone from \ResMvB{} to \ResMvPgms{} on MVTec AD~2 and from \ResRiB{} to \ResRiPgms{} on Real-IAD, with both Bonferroni-adjusted bootstrap lower bounds above zero.
A preregistered replication on a second Real-IAD camera view also met its criterion (gain 0.120).
Descriptively, PriMuS led nine zero-shot baselines wherever they had a result; the strongest reached 0.848 against \ResRiPgms{} on Real-IAD.
Post hoc and descriptive analyses attribute most of the gain to mutual scoring; the detector's map added pixel precision on Real-IAD and limited losses where the batch misled.
On development data, blocks 12 and 18 of the backbone gave better mutual maps than its last block, and the mutual branch needed no anomaly-specific adaptation.
Without tiles, PriMuS kept 87\,\% of the second-view gain at 0.42 times the inference time.
PriMuS needs a batch and is weakened by defects recurring within it.
\end{abstract}

\end{frontmatter}

\section{Introduction}\label{sec:intro}
\subsection{Industrial context and zero-shot methods}
Machine-vision defect inspection has moved from hand-designed image processing under controlled illumination to deep networks trained on labeled defect images~\cite{indsurvey1,indsurvey2,indsurvey4}.
Because defects are rare, open-ended in appearance and expensive to annotate at pixel level, most recent work studies the unsupervised setting, in which a model is fitted to normal images of one product and flags deviations from them~\cite{taosurvey,iadsurvey}.
This still requires curated normal images for every product, a bottleneck at product changeovers, material changes and in high-mix, low-volume production.
Zero-shot methods instead return an image score and an anomaly map for test images of an unseen category, without any labeled example or normal training image of it.

Per-image zero-shot methods score each image on its own.
Vision--language methods such as WinCLIP~\cite{winclip}, APRIL-GAN~\cite{aprilgan}, AnomalyCLIP~\cite{anomalyclip}, AdaCLIP~\cite{adaclip} and VCP-CLIP~\cite{vcpclip} compare patch features of a pre-trained vision--language model~\cite{clip} with textual descriptions of normal and abnormal states.
Some of them first learn prompts or projection layers on an auxiliary industrial dataset.
Anomaly foundation models such as AnomalyVFM~\cite{anomalyvfm} adapt a large vision backbone, on synthetic defects, to output an anomaly mask directly.
These methods apply to each test image a function fixed before test time, which makes them inductive.
Batch methods such as MuSc~\cite{musc}, MuSc-V2~\cite{muscv2} and batched AnomalyDINO~\cite{anomalydino} (AnomalyDINO-b) score each patch by its distance to similar patches of the other unlabeled test images of the category.
They rely on the premise that normal structure recurs whereas a given defect does not.
They are \emph{transductive}~\cite{gammerman1998}: the prediction for one image depends on the other test images.
On a production line, the batch requirement of these methods determines latency, the number of parts accumulated before a decision, and the risk from systematic faults that repeat a defect.
The two families tend to make different errors.
A per-image model can miss defects that look plausible in isolation, and its input resolution limits how small a defect it resolves.
Mutual scoring responds to rare normal structure and fails when a defect recurs in the batch.
This suggests combining them, and it raises two questions about learning systems.
Does transductive evidence from the unlabeled batch still add to a strong per-image anomaly foundation model when both use the same network?
Which token representations, and which depths of the network, carry the cross-image signal?
Whether such a gain holds on data that played no role in the design is a question of evaluation practice, discussed next.

\subsection{The evaluation-practice problem}
Zero-shot methods are mostly designed, tuned and finally reported, often from a single run, on the same few public test sets, typically MVTec AD~\cite{mvtecad,mvtecijcv} and VisA~\cite{visa}.
Such reuse makes scores optimistic~\cite{recht2019,dwork2015}, single-seed results ignore variance as large as the differences between methods~\cite{bouthillier2021}, and missing uncertainty estimates and undisclosed selection steps are recurring weaknesses~\cite{gundersen2018, pineau2021,kapoor2023}.
A deployment decision needs an estimate, with its uncertainty, from data that played no role in the design; our own development produced an instance of this problem (Section~\ref{sec:evidence_practice}).

\subsection{This work, research questions and contributions}
\begin{figure*}[!t]
\centering\includegraphics[width=\linewidth]{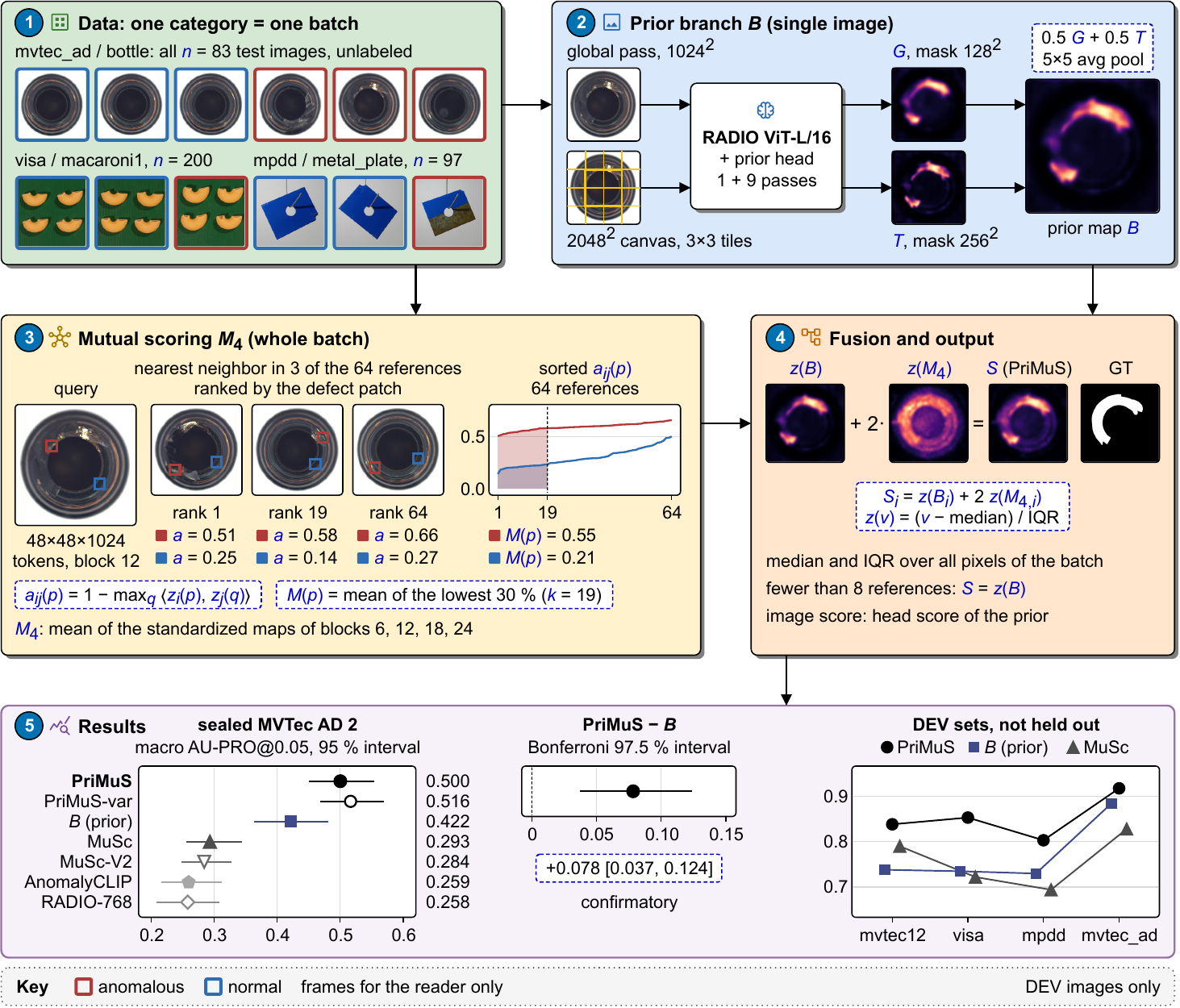}
\caption{\textbf{PriMuS on real development data.} (1) One category of unlabeled test images forms a batch. (2) Prior branch, which gives the prior map $B$: a global pass and \HpTiles$\times$\HpTiles{} tiles on a \HpCanvas$^2$ canvas. (3) Mutual scoring on the tokens of backbone block 12: two query patches and their nearest neighbors in three of the \HpK{} references. References are ranked by the distance of the defect patch (red). Blue values are the distances of the normal patch to the same references. Each curve sorts the distances of one patch, and the shaded part is the lowest 30\,\%. (4) Fusion after batch standardization by the median and interquartile range (IQR), with the ground truth (GT). (5) Macro AU-PRO@0.05 on sealed MVTec AD~2 at original resolution, with 95\,\% bootstrap intervals, and PriMuS $-$ $B$ with its Bonferroni 97.5\,\% interval. Macro: mean over categories. AU-PRO@0.05: area under the per-region overlap curve up to a false-positive rate of 0.05. Sealed: not opened before its single preregistered run. Right: development macros (long side 512) of PriMuS, $B$ and MuSc, joined by lines that only guide the eye. WinCLIP is not shown because its sealed evaluation stopped under the preregistered fail-closed rule. AdaCLIP, VCP-CLIP and AA-CLIP, added under the baseline-extension preregistration (Table~\ref{tab:bootci}), are not shown either. Frames (blue: normal, red: anomalous) are for the reader only; the method uses no label. Only development images are shown.}\label{fig:overview}
\end{figure*}
We study these questions with a deliberately simple method.
PriMuS (Prior and group-wise Mutual Scoring; the group is the batch of unlabeled images of one category) sums two maps standardized with robust batch statistics (Fig.~\ref{fig:overview}).
The first is the anomaly map of the released AnomalyVFM-RADIO detector, run at high resolution with tiles, which we call the prior $B$.
The second is a MuSc-style mutual score computed on the tokens of four depths of the same backbone.
Because $B$ and PriMuS share backbone, preprocessing and image score, comparing them isolates what transductive inference over the unlabeled batch adds to a per-image, inductive model.
On the primary metric, the prior is also the strongest per-image method in our comparisons (Section~\ref{sec:results}), so this control is not a weak baseline.
We designed PriMuS on development (DEV) sets, then locked a preregistration~\cite{nosek2018} and evaluated it once on two sealed benchmarks, MVTec AD~2~\cite{mvtecad2} and Real-IAD~\cite{realiad}.
A sealed set is one whose images were not opened before its single preregistered run.
On Real-IAD, we use the official single-view test split, taken by camera C1 (Real-IAD C1).
A preregistered replication uses camera C2 of the official multi-view test split (Real-IAD C2).
We address three research questions (RQ1 to RQ3):
\begin{description}[leftmargin=2.6em,style=sameline]
\item[\RQ1] Does fusing a high-resolution per-image prior with a mutual score improve region-level localization over the prior alone on held-out benchmarks (confirmatory)?
\item[\RQ2] Where does the gain come from, including which token depths and backbones carry the cross-image signal, and how does PriMuS compare with other zero-shot methods (descriptive, exploratory and DEV experiments)?
\item[\RQ3] Under which operating conditions (batch size and organization, recurring defects, compute) can it be used on a line, and when is the prior alone preferable (DEV experiments and descriptive sealed results)?
\end{description}

\paragraph{Position relative to MuSc and AnomalyVFM} PriMuS does not introduce a new scoring principle.
What this paper adds is a controlled, single-use test of what transductive scoring contributes to a per-image anomaly foundation model, and an analysis of where the contribution comes from.
Mutual scoring and its multi-layer aggregation are inherited from MuSc~\cite{musc}, and the detector and its backbone are used as released~\cite{anomalyvfm}.
Relative to MuSc, PriMuS scores on the tokens of a vision foundation model and adds a per-image prior.
Relative to AnomalyVFM, it uses the test batch and runs the detector at a higher resolution, without retraining.
The prior map $B$ neither selects references nor changes token distances; it enters only at the final sum.
PriMuS trains no weights, but it runs one large backbone eleven times per image and adds a cross-image matching step, so it is not lightweight.

\paragraph{Contributions}
\begin{enumerate}[label=(\roman*),nosep]
\item PriMuS, which adds transductive inference to a released anomaly foundation model without training any weights.
It sums the detector's map, computed at high resolution with tiles, and a multi-depth mutual score on the tokens of the same backbone.
Both maps are standardized with the batch median and interquartile range (IQR), and the weight $w=\HpW$ and the pool and fallback rules are fixed.
\item A preregistered, single-use evaluation on two sealed benchmarks, with a fixed-map paired cluster bootstrap and a full account of deviations.
It is complemented by a preregistered replication on a second camera view of Real-IAD (C2) and a descriptive preregistration adding four recent baselines.
\item An analysis of where the gain comes from: tiled prior, mutual scoring and fusion; the token depths and backbones that carry the cross-image signal; and fusion with six other per-image priors.
\item An engineering analysis of batch size and organization, low and recurring defect rates, cost and a no-wait variant, condensed into conditions of use.
\end{enumerate}
Contribution (i) defines the method tested in \RQ1, (ii) answers \RQ1, (iii) answers \RQ2 together with the descriptive comparison with nine zero-shot baselines, and (iv) answers \RQ3.
Every comparison in the text states its evidence level (Table~\ref{tab:evidence}), dataset and metric.

\begin{table*}[!t]
\centering
\caption{\textbf{Evidence levels used in this paper.} Only the confirmatory level supports a decision; the other levels describe or explore. $B$: prior map alone. RADIO-768: released detector at its default input size of 768. AnomalyDINO-b: batched AnomalyDINO. PriMuS-var: one batch per lighting variant. PriMuS-global: global instead of tiled prior. $z(M_4)$: mutual map alone. C1, C2: Real-IAD camera views.}\label{tab:evidence}
\small
\begin{tabular}{@{}p{0.20\linewidth}p{0.40\linewidth}p{0.34\linewidth}@{}}
\toprule
Level & Content & Status \\
\midrule
Confirmatory & PriMuS $-$ $B$ on sealed MVTec AD~2 and sealed Real-IAD, primary metric; the same comparison on sealed Real-IAD C2 under a separate replication preregistration & preregistered, single use, Bonferroni-adjusted decision rule (single-set rule on Real-IAD C2) \\
Descriptive (sealed) & PriMuS and $B$ against MuSc, MuSc-V2, AnomalyCLIP, RADIO-768 and WinCLIP, and against AdaCLIP, VCP-CLIP, AA-CLIP and AnomalyDINO-b (baseline-extension preregistration); PriMuS-var; PriMuS-global and the mutual map alone on Real-IAD C2 & declared before unsealing or computed by the locked bootstrap; 95\,\% intervals, no decision \\
Exploratory (post hoc) & mutual map alone, $z(M_4)$, on sealed MVTec AD~2 and Real-IAD C1; WinCLIP maps on MVTec AD~2 & defined after unsealing; DEV-type evidence \\
Development (DEV) & multi-seed, ablation, batch size and composition, low anomalous shares, cost, other priors, other backbones, causal variant, comparison of twelve methods & sets used for the design; not held out \\
\bottomrule
\end{tabular}
\end{table*}

Sections~\ref{sec:related} to~\ref{sec:setup} cover related work, the method, the protocol and the setup, and Sections~\ref{sec:results} to~\ref{sec:conclusion} the results, analysis, discussion and conclusions.
The supplementary material contains implementation details, protocol records, all per-category and bootstrap results and the follow-up experiments.

\section{Related work}\label{sec:related}
\subsection{Unsupervised detection with normal training images}\label{sec:rw_unsup}
The dominant paradigm fits a model to defect-free images of one product and scores deviations at test time~\cite{pangsurvey,taosurvey,iadsurvey}: feature-embedding methods such as SPADE~\cite{spade}, PaDiM~\cite{padim} and PatchCore~\cite{patchcore}, normalizing flows such as CFLOW-AD~\cite{cflow} and FastFlow~\cite{fastflow}, and reconstruction, distillation and discrimination methods such as DR{\AE}M~\cite{draem}, reverse distillation~\cite{rd4ad}, SimpleNet~\cite{simplenet}, EfficientAD~\cite{efficientad} and UniAD~\cite{uniad}.
Zero-shot methods target the period before such images exist; mutual scoring can be viewed as a memory bank built on the fly from unlabeled test images.

\subsection{Zero-shot and few-shot vision--language methods}\label{sec:rw_vlm}
WinCLIP~\cite{winclip} compares the contrastive language-image pre-training (CLIP)~\cite{clip} features of sliding windows with handcrafted prompts for normal and damaged objects, without training on industrial data.
APRIL-GAN~\cite{aprilgan} maps patch features into the joint space with linear layers trained with pixel labels of an auxiliary industrial dataset; AnomalyCLIP~\cite{anomalyclip} learns object-agnostic prompts, AdaCLIP~\cite{adaclip} static and image-dependent prompts, VCP-CLIP~\cite{vcpclip} prompts conditioned on visual context, and FiLo~\cite{filo} fine-grained defect descriptions with a localization module.
Further directions include multimodal models such as AnomalyGPT~\cite{anomalygpt}, test-time adaptation~\cite{eaaiad1}, prompt distributions (Bayes-PFL~\cite{bayespfl}) and adapters (AA-CLIP~\cite{aaclip}).
The learned variants are zero-shot for the target category but trained with pixel labels of another dataset.
WinCLIP+~\cite{winclip}, InCTRL~\cite{inctrl}, PromptAD~\cite{promptad} and UniVAD~\cite{univad} use a few normal images of the target.
All these methods score one image at a time.

\subsection{Vision foundation models and anomaly foundation models}\label{sec:rw_fm}
Vision transformers (ViTs)~\cite{vit} pre-trained at scale, in particular self-supervised DINO~\cite{dino} and DINOv2~\cite{dinov2}, give patch features with a useful nearest-neighbor structure~\cite{anomalydino}.
AM-RADIO~\cite{amradio} distills teachers such as CLIP, DINOv2 and the Segment Anything Model (SAM)~\cite{sam} into one student, and RADIOv2.5~\cite{radio} improves its resolution behavior.
AnomalyVFM~\cite{anomalyvfm} adapts such a model with low-rank adapters, a small mask decoder and an image-score head, trained only on synthetic defects.
Its adapters follow low-rank adaptation (LoRA)~\cite{lora} or its weight-decomposed variant (DoRA)~\cite{dora}.
Its default backbone is RADIOv2.5 at an input resolution of 768, adapted in the official code and the released checkpoint with DoRA adapters of rank 64. %
We use this checkpoint unchanged as prior, as baseline and as token source; concurrent training-free work, RADIOlogy~\cite{radiology}, compares RADIO features with text prompts in a single pass.

\subsection{Training-free and transductive batch methods}\label{sec:rw_trans}
Transductive inference predicts for a given set of test points rather than through a general rule~\cite{gammerman1998}.
MuSc~\cite{musc} compares each patch with all patches of the other test images of the category and scores it by the mean of its smallest distances over references.
It aggregates several layers and neighborhood sizes before an image-level re-scoring.
MuSc-V2~\cite{muscv2} extends this to point clouds and adds sample-level re-scoring, and ACR~\cite{acr} adapts a detector through test-batch statistics.
AnomalyDINO~\cite{anomalydino}, a few-shot nearest-neighbor method on DINOv2 patches, can also run in a batched zero-shot mode in which the other test images serve as references (AnomalyDINO-b).
PatchEAD~\cite{patchead} is a training-free, patch-only framework that also reports a batch zero-shot setting.
Such methods add latency, need a minimum batch size and assume rare defects.
Recurring (consistent) anomalies degrade them, and CoDeGraph~\cite{codegraph} addresses this by community detection on an image graph.
PriMuS inherits these properties from MuSc.
Unlike MuSc, MuSc-V2 and AnomalyDINO-b, it adds the map of a per-image anomaly detector computed on the same backbone as the matched tokens.
Unlike ACR, it leaves that detector unchanged and adds the batch evidence as a non-parametric score through a fixed, robustly standardized sum.

\subsection{Benchmarks, metrics and evaluation methodology}\label{sec:rw_bench}\label{sec:rw_eval}
MVTec AD~\cite{mvtecad,mvtecijcv}, VisA~\cite{visa} and MPDD~\cite{mpdd} have shaped many designs and are no longer untouched test sets.
MVTec AD~2~\cite{mvtecad2} adds harder scenarios under several lighting conditions, with a private test part scored by the providers' server, and Real-IAD~\cite{realiad} is a large multi-view dataset of real parts.
The per-region overlap (PRO) curve~\cite{students,mvtecijcv} weights each defect region equally, unlike the pixel-level area under the receiver operating characteristic curve (AUROC).
Average precision (AP) suits strong class imbalance~\cite{davis2006,saito2015}.
Against test-set reuse~\cite{recht2019,roelofs2019,dwork2015} and other sources of irreproducibility~\cite{bouthillier2021,kapoor2023,pineau2021,gundersen2018}, other sciences use preregistration~\cite{nosek2018}, paired~\cite{koehn2004,efron1993} and cluster~\cite{fieldwelsh2007,cameron2008} bootstraps and multiplicity adjustment~\cite{dunn1961}; to our knowledge, these are rarely combined in industrial anomaly detection.

\subsection{Summary and positioning}
Table~\ref{tab:families} positions PriMuS: a transductive method that, unlike MuSc and MuSc-V2, adds a per-image prior trained on synthetic anomalies and, unlike the vision--language methods, uses no real defect labels and no prompts.

\begin{table*}[!t]
\centering
\caption{\textbf{Qualitative comparison of method families for industrial anomaly detection and localization.} ``Per target category'' refers to the product being inspected. Entries summarize the cited descriptions of each family; individual methods may deviate.}\label{tab:families}
\small
\setlength{\tabcolsep}{3.5pt}
\begin{tabular}{@{}>{\raggedright\arraybackslash}p{0.20\linewidth}>{\raggedright\arraybackslash}p{0.22\linewidth}>{\raggedright\arraybackslash}p{0.21\linewidth}>{\raggedright\arraybackslash}p{0.13\linewidth}>{\raggedright\arraybackslash}p{0.16\linewidth}@{}}
\toprule
Family (examples) & Training data & Test-time input & Scoring & Training per target category \\
\midrule
Unsupervised, normal images~\cite{spade,padim,patchcore,cflow,draem,rd4ad,simplenet,efficientad} & normal target images & one image & per image & yes (or memory bank of normal images) \\
Vision--language, handcrafted prompts~\cite{winclip} & none beyond pre-training & one image (+ prompts) & per image &
no \\
Vision--language, learned components~\cite{aprilgan,anomalyclip,adaclip,vcpclip,filo} & auxiliary data with masks & one image & per image & no \\
Few-shot~\cite{winclip,inctrl,promptad,anomalydino} & optional auxiliary data & one image + few normals & per
image & no \\
Anomaly foundation model~\cite{anomalyvfm} & synthetic anomalies (released checkpoint) & one image & per image & no \\
Transductive batch~\cite{musc,muscv2,anomalydino,patchead} & none beyond pre-training & batch of unlabeled test images & depends on batch
& no \\
\textbf{PriMuS} (this work) & synthetic anomalies (released prior) & batch of unlabeled test images & depends on batch &
no \\
\bottomrule
\end{tabular}
\end{table*}

\section{Method}\label{sec:method}
\subsection{Setting and notation}
\begin{figure*}[!t]
\centering\includegraphics[width=\linewidth]{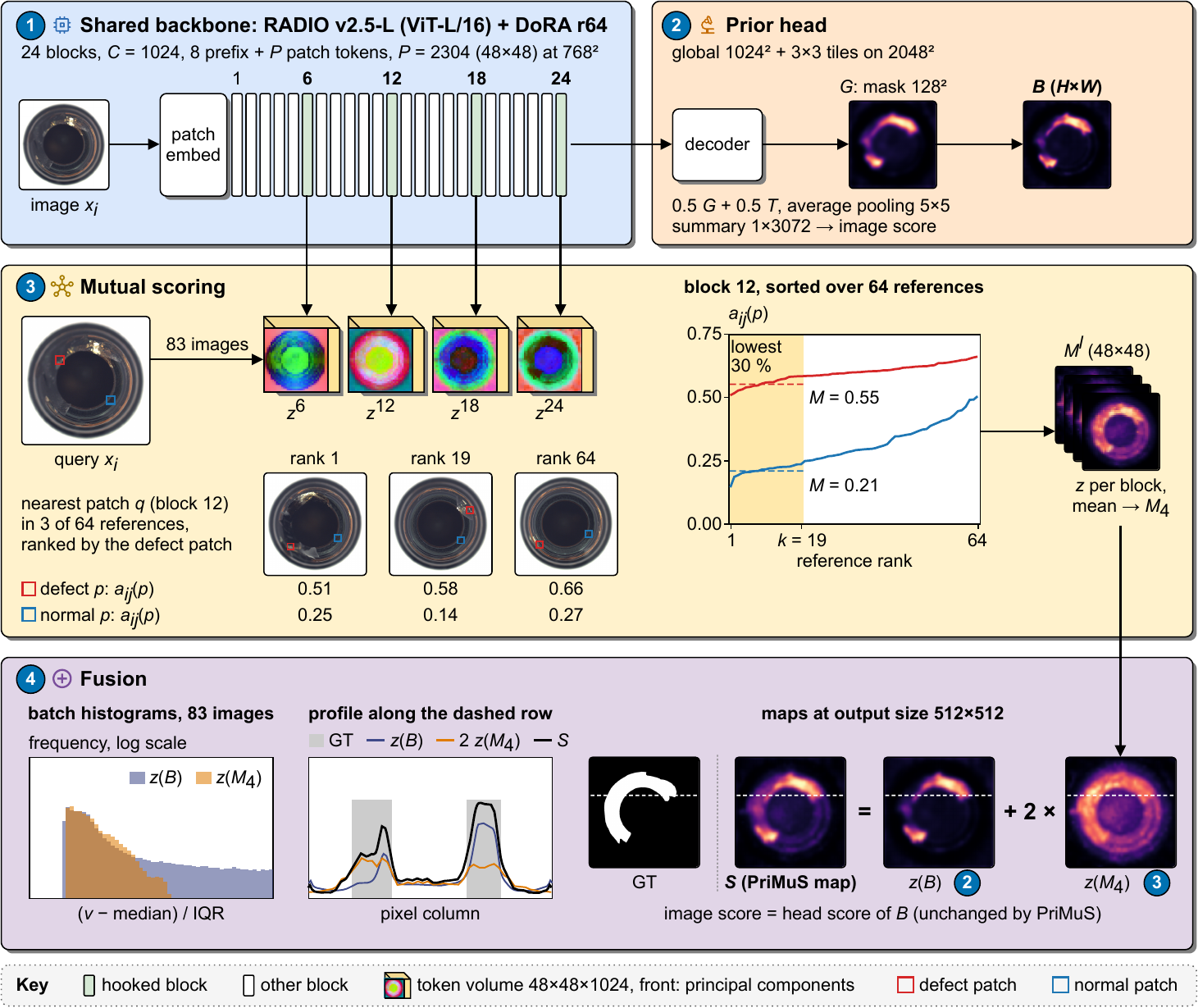}
\caption{\textbf{Architecture, recorded on a real forward pass for one development image and its pool of 64 references.} (1) Shared backbone with the four hooked blocks. (2) Prior head and prior map $B$ ($H\times W$: output size). DoRA r64: released low-rank adapters of rank 64. (3) Four \HpGrid$\times$\HpGrid$\times$\HpC{} token volumes (blocks \HpBlocks; front faces: principal-component views of the real tokens) and nearest patches in three references. References are ranked by the distance of the defect patch, and the second row gives the distance of the normal patch to the same reference. Each curve sorts the 64 distances of one patch, and the lowest 30\,\% ($k=\HpKq$) define $M^l$. (4) Batch histograms (log scale) after standardization by the batch median and interquartile range (IQR), a profile through the defect along the dashed row, and the fusion $S=z(B)+2\,z(M_4)$ at output size. $z(\cdot)$: this standardization. $M^l$: mutual map of block $l$. $M_4$: mean of the four standardized block maps. $C$: token dimension. $P$: patches per image. GT: ground truth.}\label{fig:arch}
\end{figure*}

A batch is the set of $n$ unlabeled test images $\{x_i\}_{i=1}^n$ of one category; PriMuS returns for each image an anomaly map $S_i$ at the output size and an image score, using no label, mask or normal training image.
Figs.~\ref{fig:overview} and~\ref{fig:arch} show the pipeline and the tensor shapes, Algorithm~\ref{alg:pgms} the procedure for one batch, and Table~\ref{tab:hyper} all hyper-parameters, none of which is dataset-, category- or image-specific.

\subsection{Prior branch with tiled high-resolution inference}
The prior uses the released AnomalyVFM-RADIO detector (RADIOv2.5-L backbone, ViT-L/16 with \HpNBlocks{} blocks and token dimension \HpC{}, adapted with DoRA; Table~\ref{tab:hyper}).
Each image is processed in two ways, both at an input size of \HpPriorR{} pixels:
\begin{itemize}
\item a global pass: the image is resized to \HpPriorR$\times$\HpPriorR{} and the detector returns the mask $G_i$;
\item a tiled pass: the image is resized to a \HpCanvas$\times$\HpCanvas{} canvas, from which \HpTiles$\times$\HpTiles{} overlapping tiles of \HpPriorR$\times$\HpPriorR{} are processed; the tile masks are blended on the canvas with a separable triangular window to give $T_i$.
\end{itemize}
The prior map is $B_i = 0.5\,G_i + 0.5\,T_i$ after bilinear upsampling of $G_i$, followed by the detector's $5\times5$ average pooling and bilinear resizing to the output size (long side 512).
The image score is the head score of the global pass, which PriMuS does not change, and no weight is trained or adapted.
Downscaling a large industrial image to the training resolution of the detector shrinks small defects to a few token positions; the tiles let each part of a 2048-pixel canvas be seen at the native resolution, while the global pass preserves context.
The equal blend was fixed on the DEV data; label-based oracles over the blend weight gained little over it (Supplementary Table S19). %

\subsection{Mutual scoring on the same backbone}
One further forward pass at \HpTokRes$\times$\HpTokRes{} with hooks at the outputs of blocks \HpBlocks{} gives, per block $l$, $P=\HpP$ ($\HpGrid\times\HpGrid$) L2-normalized patch tokens $\mathbf{z}^l_i(p)\in\mathbb{R}^{\HpC}$ per image (bold, to distinguish them from the standardization $z(\cdot)$ of Eq.~\eqref{eq:z}).
For a query image $i$ and a reference image $j$, the distance of patch $p$ to its nearest patch $q$ in $j$ is given by
\begin{equation}
a^l_{ij}(p) = 1-\max_{q}\, \big\langle \mathbf{z}^l_i(p), \mathbf{z}^l_j(q)\big\rangle .
\label{eq:dist}
\end{equation}
Let $\mathcal{R}(i)$ be the reference pool of image $i$ (the query is never in its own pool).
The mutual score of patch $p$ at block $l$ is the mean of the $k$ smallest distances over the pool, given by
\begin{equation}
M^l_i(p) = \frac1k\sum_{j\in\mathcal{S}^l_k(i,p)} a^l_{ij}(p), \qquad k=\max\!\big(1,\mathrm{round}(x\,|\mathcal{R}(i)|)\big),
\label{eq:mutual}
\end{equation}
where $\mathcal{S}^l_k(i,p)$ are the $k$ references with the smallest $a^l_{ij}(p)$ and $x=\HpX$ ($k=\HpKq$ for a pool of \HpK).
A patch with close matches in many references, as normal structure has, receives a low score.
Averaging over the lowest fraction reduces the influence of a few references with a similar defect, and discarding the largest distances that of references that differ for benign reasons such as pose or illumination.
Eqs.~\eqref{eq:dist}--\eqref{eq:mutual} follow the mutual scoring of MuSc~\cite{musc}, here applied to raw tokens of the AnomalyVFM-RADIO backbone (no local aggregation).

\paragraph{Reference pool} If $n-1\le\HpK$, the pool contains all other images of the batch; otherwise it is a random subset of \HpK{} other images drawn with a seed that depends on the batch and the query index, the only source of randomness of PriMuS.

\subsection{Fusion and order of the standardization steps}
The prior and the mutual maps have different units and distributions, and mutual scores are heavy-tailed.
PriMuS therefore standardizes every map $v$ with its median $\mathrm{med}(v)$ and its IQR, both computed over all pixels of all images of the batch, according to
\begin{equation}
z(v)=\frac{v-\mathrm{med}(v)}{\max(\mathrm{IQR}(v),10^{-6})},
\label{eq:z}
\end{equation}
and sums the two standardized maps with a fixed weight $w$, which gives
\begin{equation}
S_i = z(B_i) + w\,z(M_{4,i}),\qquad w=\HpW .
\label{eq:fusion}
\end{equation}
Here $M_{4,i}$, the mutual map of image $i$, is the mean of the four block maps $M^l_i$, each standardized with its own batch statistics, upsampled bilinearly to the output size ($U_i$ in Algorithm~\ref{alg:pgms}); the subscript 4 counts the hooked blocks.
Let $\mathrm{up}(\cdot)$ denote bilinear upsampling from the \HpGrid$\times$\HpGrid{} token grid to the output size of each image, and let $\mathrm{stats}(\cdot)$ return the median and $\max(\mathrm{IQR},10^{-6})$ over all pixels of all $n$ maps passed to it.
Because bilinear interpolation is a convex combination of grid values, $\mathrm{up}((M-m)/s)=(\mathrm{up}(M)-m)/s$, so standardizing each block on the token grid and averaging before upsampling is identical to standardizing the upsampled block maps and averaging them at output size, provided that the same constants are used.
In the locked implementation, the median and IQR of every block ($m_l,s_l$) and of the averaged map ($m_4,s_4$) are computed on the maps upsampled to output size (Algorithm~\ref{alg:pgms}, lines 12 and 14) and then applied on the token grid.
Every evaluated pixel, rather than every token, thus has the same weight (constants computed on the token grid differ slightly).
With fewer than \HpMinRefs{} references, the output is the prior alone.
Because the image score is the head score of the prior, the image-level AUROC of PriMuS equals that of $B$: PriMuS is a localization method.

\begin{algorithm}[!t]
\caption{\textbf{PriMuS for one batch (locked implementation).} Inputs: unlabeled images $x_1,\dots,x_n$ of one category. Outputs: anomaly maps $S_1,\dots,S_n$ at output size and image scores $c_1,\dots,c_n$.}\label{alg:pgms}
\nonl\textit{Prior branch (per image, independent of the batch)}\;
\For{$i=1,\dots,n$}{
$G_i\leftarrow$ detector mask of $x_i$ resized to \HpPriorR$^2$; \quad $c_i\leftarrow$ head score of this pass\;
$T_i\leftarrow$ triangular-window blend of the masks of \HpTiles$\times$\HpTiles{} tiles (\HpPriorR$^2$) of $x_i$ resized to \HpCanvas$^2$\;
$B_i\leftarrow\mathrm{resize}_{512}(\mathrm{avgpool}_{5\times5}(0.5\,\mathrm{up}(G_i)+0.5\,T_i))$\;
$\mathbf{z}^l_i\leftarrow$ L2-normalized patch tokens of $x_i$ at \HpTokRes$^2$, blocks $l\in\{\HpBlocks\}$ (\HpGrid$\times$\HpGrid$\times$\HpC{} each)\;
}
\nonl\textit{Batch statistics and fallback}\;
$(m_B,s_B)\leftarrow\mathrm{stats}(\{B_i\})$\;
\lIf{$n-1<\HpMinRefs$}{\Return{$S_i=(B_i-m_B)/s_B$ and $c_i$ for all $i$ \quad \mbox{(prior-only fallback)}}}
\nonl\textit{Mutual scoring (transductive)}\;
\lFor{$i=1,\dots,n$}{$\mathcal{R}(i)\leftarrow$ all $j\ne i$ if $n-1\le\HpK$, else \HpK{} indices $j\ne i$ drawn with seed (batch, $i$)}
$A_i\leftarrow 0$ on the token grid for all $i$\;
\For{each block $l$}{
\lFor{$i=1,\dots,n$}{compute $M^l_i$ on the token grid with Eqs.~\eqref{eq:dist}--\eqref{eq:mutual} over $\mathcal{R}(i)$}
$(m_l,s_l)\leftarrow\mathrm{stats}(\{\mathrm{up}(M^l_i)\})$ \quad (statistics after upsampling)\;
$A_i\leftarrow A_i+(M^l_i-m_l)/(4\,s_l)$ for all $i$ \quad (standardization on the token grid)\;
}
\nonl\textit{Fusion}\;
$U_i\leftarrow\mathrm{up}(A_i)$; \quad $(m_4,s_4)\leftarrow\mathrm{stats}(\{U_i\})$\;
\Return{$S_i=(B_i-m_B)/s_B+\HpW\,(U_i-m_4)/s_4$ and $c_i$ for all $i$}\;
\end{algorithm}

\begin{table}[!htbp]
\centering
\caption{\textbf{Hyper-parameters of PriMuS.} Values are taken from the locked implementation or recorded on a forward pass of the released model; none is dataset-, category- or image-specific. Squash: resized to a square without keeping the aspect ratio. $r$: neighborhood size of the local patch aggregation of MuSc (1: raw tokens). $\mathcal{R}$: reference pool. $n$: batch size. IQR: interquartile range.}\label{tab:hyper}
\vspace{3pt}
\small
\begin{tabular}{@{}>{\raggedright\arraybackslash}p{0.42\linewidth}>{\raggedright\arraybackslash}p{0.54\linewidth}@{}}
\toprule
Quantity & Value \\
\midrule
Hooked blocks & 6/12/18/24 (1-based) \\
Token input size & 768$\times$768 (squash) \\
Token grid / tokens & 48$\times$48 = 2304 \\
Token dimension $C$ & 1024 \\
Prefix tokens dropped & 8 \\
Transformer blocks & 24 \\
Local aggregation $r$ & 1 (raw tokens) \\
Lowest fraction $x$ & 0.3 \\
$k$ for a pool of 64 & 19, from $\max(1,\mathrm{round}(x\,|\mathcal{R}|))$ \\
Reference pool size $K$ & 64 \\
Pool rule & all others if $n-1\le64$, else a seeded random subset of 64 \\
Pool seed & set by the batch identifier and the query index $i$ \\
Fusion weight $w$ & 2 \\
Standardization & median / IQR over all batch pixels \\
IQR floor & $10^{-6}$ \\
Prior-only fallback & fewer than 8 references ($n-1<8$) \\
Prior: global resolution & 1024$\times$1024 (4096 tokens) \\
Prior: global mask & 128$\times$128 \\
Prior: canvas / tiles & 2048$\times$2048, 3$\times$3 tiles of 1024 \\
Prior: tile offsets & 0/512/1024 \\
Prior: canvas mask & 256$\times$256 \\
Summary vector & 1$\times$3072 (score head) \\
Backbone parameters & 329.4\,M (incl. DoRA) \\
\bottomrule
\end{tabular}
\end{table}

\subsection{Computational cost and complexity}\label{sec:complexity}
\paragraph{Backbone passes} Per image, PriMuS runs the backbone \PassesPgms{} times: one global pass and \HpTiles$\times$\HpTiles{} tile passes for $B$, and one token pass at \HpTokRes{} for the mutual map.
The prior alone needs \PassesB{} passes, and the released detector at its default resolution needs one.
This cost is linear in the number of images and independent of the batch.

\paragraph{Matching} For each query, block and reference, every one of the $P$ query tokens is compared with all $P$ tokens of the reference.
With $L=4$ blocks and a pool of $K=\HpK$ references, the matching step needs $L\,K\,P^2\,C$ multiply--accumulate operations per query image ($P=\HpP$, $C=\HpC$), i.e.\ of the order of $10^{12}$, followed by a partial sort of $K$ values per patch.
With the cap, the matching cost of a whole batch is linear in its size $n$ instead of quadratic.
The token tensors ($L\,P\,C$ values per image) of batches of several hundred images exceed the memory of one graphics processing unit (GPU), so the locked implementation keeps them in host memory and streams them to the GPU in chunks, which changes the run time but not the arithmetic.

\paragraph{Measured cost} On DEV data, measured before the lock on one NVIDIA L4, the backbone passes (prior plus token pass, including image loading) took 1.46\,s per image, and the mutual step took 0.63\,s per image with host-resident tokens, against 0.11\,s per image with GPU-resident tokens for a small batch; the peak host memory for the largest DEV batch was 24\,GB (Supplementary Table S1).
Section~\ref{sec:cost} gives the costs on the sealed sets.

\subsection{Design rationale}\label{sec:rationale}
Every choice was made on the DEV sets and is evaluated there by the locked ablation (Section~\ref{sec:abl}; not held out).
Both branches use the tokens of the prior's own backbone, which avoids a second model; during development, maps of other models were not complementary to the prior, whereas cross-image matching on the RADIO tokens recovered most of the headroom indicated by label-based oracles (Supplementary Section S6.4 and Tables S20 and S21).
Four blocks are used instead of the last one.
The last block is adapted for the anomaly head and was the weakest single depth for matching on three of the four DEV sets (Supplementary Table S21).
The lowest 30\,\% of the pool keeps the statistic comparable across pool sizes, and the cap of \HpK{} references bounds the matching cost.
Median/IQR standardization is robust to the heavy tails of mutual scores.
The weight $w=\HpW$ reflects that the mutual map carries most of the localization signal on the DEV sets.
Below \HpMinRefs{} references, the prior is the safer output.

\section{Preregistered evaluation protocol}\label{sec:protocol}
\subsection{Development and sealed sets}
All design choices were made on the DEV sets from MVTec AD, VisA and MPDD, with their test labels (Section~\ref{sec:data}).
The sealed sets, MVTec AD~2 (its public test split, TEST\_pub; we sealed this public part ourselves and did not use the private part) and Real-IAD (single-view setting), were not opened during the design: only file names, counts and sizes were known, a hashed inventory of the raw bytes of every file was taken without decoding any image, and before every sealed run the runner verified the data file by file against it. %

\subsection{Lock and single use}
The configuration of every method, the primary metric, the bootstrap, the decision rule and the start order were written into a preregistration and locked before any sealed file was decoded.
The lock (SHA-256 in Supplementary Section S2.1) stores the hashes of \LockFiles{} files, including the code and the enforced software environment.
Each (method, dataset) pair could be started only once, and a crashed run could be continued only with identical code and environment hashes; on DEV data, interrupted and recovered runs produced bit-identical outputs.
The preregistration also lists \NHistory{} disclosure items about the development history, including rejected variants, the selection budget spent on DEV labels and the provenance of the checkpoint (Supplementary Section S6.4).

\subsection{Metrics}\label{sec:metrics}
\paragraph{Primary metric} Let a category have test images with ground-truth masks, and let $\{R_r\}$ be the connected defect regions of all its anomalous images.
For a threshold $t$ on the anomaly maps, the per-region overlap is defined as
\begin{equation}
\mathrm{PRO}(t)=\frac{1}{|\{R_r\}|}\sum_r \frac{|R_r\cap \{S\ge t\}|}{|R_r|},
\label{eq:pro}
\end{equation}
and the false-positive rate $\mathrm{FPR}(t)$ is the fraction of normal pixels (over all images of the category) with $S\ge t$~\cite{students,mvtecijcv}.
AU-PRO@$\alpha$ is the area under the PRO curve as a function of FPR on $[0,\alpha]$, divided by $\alpha$.
The primary metric is the category-macro AU-PRO@0.05, the unweighted mean of AU-PRO@0.05 over the categories of a set (macro for short).
It is computed at the original mask resolution: the maps, stored with a long side of 512 pixels, are upsampled bilinearly to the size of the ground-truth mask before the curve is computed.
Small defects thus count as much as large ones, and the low false-positive limit reflects the operating range of an inspection system.
The thresholds of the curve are fixed once from the full sample of a category, and evaluation stops (fails closed) if a curve does not reach a false-positive rate of 0.05.
Every category counts equally, and the two sealed sets are reported separately.
Differences given in points are hundredths of a metric (one point is 0.01).

\paragraph{Secondary metrics} The secondary metrics are image AUROC, pixel AUROC, pixel AP and AU-PRO@0.30.
Tables abbreviate the first three as I-AUROC, P-AUROC and P-AP.
Pixel AP is sensitive to false positives~\cite{davis2006,saito2015}.
All four are computed on maps resized to long side 512.
On the DEV sets, this also holds for AU-PRO@0.05, so DEV and sealed values of this metric do not share one resolution.
A run is reported only if every category of the manifest was evaluated with finite outputs; otherwise it has no macro value and enters no comparison.

\subsection{Paired cluster bootstrap and estimand}\label{sec:bootstrap}
Uncertainty is quantified with a paired cluster bootstrap~\cite{efron1993,fieldwelsh2007} with \BootReps{} replicates (seed \BootSeed), using identical resamples for all methods and strata defined by category and label.
On MVTec AD~2, all lighting variants of one physical object form one resampling unit; on single-view Real-IAD, every image is its own unit.
The bootstrap holds the predicted maps and the category thresholds fixed and resamples evaluation units only.
The estimand is therefore a \emph{fixed-map} quantity: the macro difference between the maps that the locked code actually produced on the sealed batches.
The intervals do not cover re-running PriMuS on new batches, and their nominal coverage is not validated, because the images of a category share references and statistics; the Bonferroni adjustment~\cite{dunn1961} addresses multiplicity, not this dependence.
Re-running the method per replicate would cost a full run each (about 11 GPU hours for PriMuS on Real-IAD) and reuse the sealed sets thousands of times; instead, a preregistered replication on a third sealed set tests the stability of the conclusion (Section~\ref{sec:c2}). %
Seed variance, a common weakness of single-run reports~\cite{bouthillier2021}, is small here.
The only random element of PriMuS, the reference-pool seed, gave a standard deviation of at most \MsSdMax{} in the macro AU-PRO@0.05 of each DEV set (Section~\ref{sec:abl}).

\subsection{Hypothesis and decision rule}\label{sec:decision}
The primary hypothesis is that, on each sealed set, the maps of PriMuS have a higher category-macro AU-PRO@0.05 than those of its prior $B$.
PriMuS is declared better than $B$ if, on both sealed sets, the lower end of the Bonferroni-adjusted 97.5\,\% bootstrap interval of $\mathrm{macro}(S)-\mathrm{macro}(B)$ is above zero.
A practical gain additionally requires an observed difference of at least \Practical{} on both sets; this is a threshold on the point estimate, not a statistical test.
All other comparisons were declared descriptive.
Any analysis defined after the sealed results were seen is reported as exploratory.

The comparison against the prior isolates the batch-level mechanism under identical backbone, preprocessing and image score; comparisons with other methods also reflect backbone, resolution and training data and are descriptive.
Whether the prior is still needed once the mutual map is available was not a hypothesis of the main preregistration, because the mutual map alone was not a candidate operating point at the lock; it was declared as a descriptive quantity for the replication on Real-IAD C2 (Section~\ref{sec:c2}) and examined post hoc on the other two sets (Section~\ref{sec:m4alone}).

\subsection{Deviations and incidents}\label{sec:deviations}
The append-only incident log of the sealed run has \NIncidents{} entries; six affected a result, the start order or the interpretation (Supplementary Table S4).
\begin{itemize}
\item \textbf{WinCLIP on MVTec AD~2 failed closed.} After all maps were committed, the locked evaluator stopped on a secondary metric (AU-PRO on a per-lighting-variant subset of one category did not reach a false-positive rate of 0.05), so by the fail-closed rule no metric is reported for this descriptive baseline and the run was not retried; the saved maps were evaluated after unsealing for exploration only (Supplementary Table S5), which does not change any table.
\item \textbf{One logged recovery.} PriMuS on Real-IAD was killed by the out-of-memory killer during the locked evaluation, after all predictions were committed, and continued once under identical code and environment hashes; no prediction was recomputed.
\item \textbf{Overlap and start order.} Because the locked evaluator is slow on Real-IAD, a declared pair could start while the previous one was still being evaluated, so some Real-IAD inference times were measured under contention for the central processing unit (CPU) and are indicative; MuSc-V2 started before MuSc on Real-IAD for resource reasons. Every pair had exactly one start, and no result informed any ordering decision.
\item \textbf{Exploratory analyses after unsealing.} The WinCLIP evaluation, the mutual map alone on MVTec AD~2 and Real-IAD C1 (Section~\ref{sec:m4alone}), the DEV follow-up experiments (Supplementary Section S8) and the MuSc control of Section~\ref{sec:sysgain} were defined after unsealing and are not part of the decision.
\end{itemize}

\subsection{Preregistered replication on a third sealed set}\label{sec:replprereg}
After the results above were known, we preregistered a single-use replication of the primary comparison on a set that did not exist on our machines when PriMuS was designed or locked: camera view C2 of the official multi-view Real-IAD test split (Table~\ref{tab:datasets}).
Its images come from a pinned release, verified by checksum, and none was opened before the locked runs (Supplementary Section S9 gives the order of these steps).
The 19 code files of the locked method and harness are byte-identical to the main lock.
The decision rule is the one of Section~\ref{sec:decision} for a single set: the 2.5\,\% quantile of the fixed-map paired cluster bootstrap distribution of macro(PriMuS) $-$ macro($B$) on AU-PRO@0.05 must be above zero; the observed difference is again compared with 0.010 as a separate practical criterion.
Two secondary, descriptive quantities were declared before unsealing: the variant with the global instead of the tiled prior (PriMuS-global, motivated by the DEV cost comparison of Section~\ref{sec:cost}) and the mutual map alone, derived from the saved maps.
Real-IAD C2 shows the same 30 categories as C1 from another viewpoint and with partly different samples, so it tests a change of viewpoint and image content, not new categories.
The SHA-256 of the replication lock begins with \texttt{80ec36ae1454}; both replication runs were interrupted once by a network outage and resumed under the same lock through the preregistered recovery path. %

\subsection{Baseline-extension preregistration: four further baselines on the sealed sets}\label{sec:extprereg}
The four zero-shot methods that had been run only on the DEV sets, AdaCLIP~\cite{adaclip}, VCP-CLIP~\cite{vcpclip}, AA-CLIP~\cite{aaclip} and AnomalyDINO-b~\cite{anomalydino}, were added to the sealed comparison under a further, descriptive preregistration (baseline-extension preregistration).
It runs neither PriMuS nor $B$ again, changes no earlier decision, and reuses the stored maps and bootstrap statistics of the earlier runs, frozen by SHA-256 in the new lock.
Each method runs once per set in its official configuration (Table~\ref{tab:baselines}); a configuration that does not fit the hardware is reported as ``not run'', without a code change.
Before the lock, each method reproduced its DEV result on three MVTec AD categories in the new environment (equal to four decimals for AA-CLIP, VCP-CLIP and AdaCLIP; AnomalyDINO-b equal on two categories and different on the third because the preregistered configuration disables its masking step).
The SHA-256 of the baseline-extension lock begins with \texttt{07ea91425daf}. %

\section{Experimental setup}\label{sec:setup}
\subsection{Datasets}\label{sec:data}
The DEV sets (Table~\ref{tab:datasets}) are subsets of public benchmarks used with their test labels: twelve categories of MVTec AD (mvtec12), the categories bottle, carpet and screw of MVTec AD (mvtec\_ad, the source split of the preregistration), twelve categories of VisA and six categories of MPDD, 33 categories in total.
They are anomaly-heavy (57--75\,\% anomalous test images on average per set), so they are a stress condition for mutual scoring rather than a typical one. %
MVTec AD~2 captures each physical object under several lighting variants (regular, overexposed, underexposed and up to four shifted illuminations).
In the following, Real-IAD without a camera suffix denotes the official single-view C1 test split.
For each method, a category forms one batch, with the lighting variants of an MVTec AD~2 category pooled; as preregistered, MuSc and MuSc-V2 split each Real-IAD category (543--759 images) into three or four label-free seeded subsets of at most 200 images, as the official MuSc code does for large categories (MuSc-V2 has no such loop, so the split is a wrapper adaptation).
No sealed image was ever viewed or is shown, so the sets remain usable as held-out data for other preregistered studies. %

\begin{table*}[!t]
\centering
\caption{\textbf{Datasets.} DEV: development sets, used with their test labels for the design (not held out). TEST\_pub: public test split of MVTec AD~2. C1, C2: Real-IAD camera views. Sealed: opened only for the single preregistered run (the post hoc analyses reuse its saved maps). Anomalous counts of the DEV subsets are not tabulated; their anomaly share per category is 32--84\,\%.}\label{tab:datasets}
\small
\setlength{\tabcolsep}{4pt}
\begin{tabular}{@{}llllrrr@{}}
\toprule
Name & Role & Source benchmark & Split / content & Categories & Test images & Anomalous \\
\midrule
mvtec12 & DEV & MVTec AD~\cite{mvtecad} & 12 categories & 12 & 1365 & -- \\
mvtec\_ad & DEV (source split) & MVTec AD~\cite{mvtecad} & bottle, carpet, screw & 3 & 360 & -- \\
visa & DEV & VisA~\cite{visa} & 12 categories & 12 & 2162 & -- \\
mpdd & DEV & MPDD~\cite{mpdd} & 6 categories & 6 & 458 & -- \\
MVTec AD~2 & sealed & MVTec AD~2~\cite{mvtecad2} & TEST\_pub, all lighting variants & 8 & 1084 & 705 \\
Real-IAD & sealed & Real-IAD~\cite{realiad} & single-view C1 test & 30 & 19802 & 9415 \\
Real-IAD C2 & sealed (replication) & Real-IAD~\cite{realiad} & multi-view test, camera C2 & 30 & 22917 & 10163 \\
\bottomrule
\end{tabular}
\end{table*}

\begin{table*}[!t]
\centering
\caption{\textbf{Compared methods.} T: transductive; S: single image; +aux: components trained with pixel labels of an auxiliary industrial dataset. ``Sets'': sealed (MVTec AD~2 and Real-IAD, plus Real-IAD C2 for PriMuS, PriMuS-global and $B$), sealed (ext.): added under the baseline-extension preregistration (Section~\ref{sec:extprereg}; AdaCLIP not on Real-IAD C2), and/or DEV. Backbone parameter counts in millions (M) in parentheses (approximate for published backbones), followed by the input size in pixels. RGB: image-only variant of MuSc-V2. The methods differ in backbone size and input resolution, so every comparison with them is descriptive; Section~\ref{sec:backbones} varies the backbone of the mutual branch.}\label{tab:baselines}
\small
\setlength{\tabcolsep}{4pt}
\begin{tabular}{@{}lllll@{}}
\toprule
Method & Setting & Backbone / input & Training data of released weights & Sets \\
\midrule
\textbf{PriMuS} (ours) & T & AnomalyVFM-RADIO (329\,M); prior tiled, tokens 768 & synthetic anomalies (prior) & sealed, DEV \\
PriMuS-var & T & as PriMuS, one batch per lighting variant & synthetic anomalies (prior) & sealed MVTec AD~2 \\
PriMuS-global & T & as PriMuS, global 1024 prior instead of the tiles & synthetic anomalies (prior) & sealed Real-IAD C2, DEV \\
$B$ (prior) & S & AnomalyVFM-RADIO (329\,M), global 1024 + 3$\times$3 tiles & synthetic anomalies & sealed, DEV \\
RADIO-768~\cite{anomalyvfm} & S & AnomalyVFM-RADIO (329\,M), 768 & synthetic anomalies & sealed, DEV \\
MuSc~\cite{musc} & T & CLIP ViT-L/14-336 ($\approx$304\,M), 518 & none (training-free) & sealed, DEV \\
MuSc-V2~\cite{muscv2} & T & DINO ViT-B/8 ($\approx$86\,M), 224 (RGB) & none (training-free) & sealed, DEV \\
AnomalyDINO-b~\cite{anomalydino} & T & DINOv2-S/14 ($\approx$21\,M), 448 & none (training-free) & DEV, sealed (ext.) \\
WinCLIP~\cite{winclip,anomalib} & S & CLIP ViT-B/16+, 240 (anomalib re-implementation) & none (handcrafted prompts) & sealed, DEV \\
AnomalyCLIP~\cite{anomalyclip} & S+aux & CLIP ViT-L/14-336 ($\approx$304\,M), 518 & auxiliary industrial dataset & sealed, DEV \\
APRIL-GAN~\cite{aprilgan} & S+aux & CLIP ViT-L/14-336 ($\approx$304\,M), 518 & MVTec AD or VisA (cross-dataset) & DEV \\
AdaCLIP~\cite{adaclip} & S+aux & CLIP ViT-L/14-336 ($\approx$304\,M), 518 & MVTec AD+ColonDB or VisA+ClinicDB (cross-dataset) & DEV, sealed (ext.) \\
VCP-CLIP~\cite{vcpclip} & S+aux & CLIP ViT-L/14-336 ($\approx$304\,M), 518 & MVTec AD or VisA (cross-dataset) & DEV, sealed (ext.) \\
AA-CLIP~\cite{aaclip} & S+aux & CLIP ViT-L/14-336 ($\approx$304\,M), 518 (adapters trained by us) & MVTec AD or VisA (cross-dataset) & DEV, sealed (ext.) \\
\bottomrule
\end{tabular}
\end{table*}

\subsection{Compared methods and fairness}\label{sec:baselines}
Table~\ref{tab:baselines} lists the compared methods: on the sealed sets the declared comparators ($B$, the released detector at its default resolution of 768 (RADIO-768)~\cite{anomalyvfm}, MuSc~\cite{musc}, MuSc-V2~\cite{muscv2}, AnomalyCLIP~\cite{anomalyclip} and WinCLIP~\cite{winclip}) and the descriptive variant PriMuS-var (one batch per lighting variant of MVTec AD~2), and on the DEV sets also AnomalyDINO-b~\cite{anomalydino}, APRIL-GAN~\cite{aprilgan}, AdaCLIP~\cite{adaclip}, VCP-CLIP~\cite{vcpclip} and AA-CLIP~\cite{aaclip}.
In total, ten baselines are compared with PriMuS and $B$.
All baselines were run from official code with released weights and default settings, except WinCLIP (anomalib re-implementation~\cite{anomalib}) and AA-CLIP, which releases no checkpoint: we trained its adapters once per auxiliary dataset with the official code and defaults (full-shot, seed 111) and sum the two raw terms of its image score instead of normalizing them over a category, so its image AUROC differs from the official evaluation.
Methods with auxiliary training use the checkpoint trained on MVTec AD for VisA and MPDD targets and the one trained on VisA for MVTec AD targets. %
Nothing was tuned on our data, and all methods are scored on the same manifests with the same evaluator.
Because transductive methods see the whole batch and methods with auxiliary training have seen pixel labels of another dataset, these comparisons are descriptive; the like-for-like ones are PriMuS against the other transductive methods and $B$ against the per-image methods, and the gain of PriMuS over $B$ is the gain of using the test batch.

\subsection{Implementation, hardware and compute}
All sealed runs used one \EnvGpu{} GPU on a cloud notebook runtime with 12 virtual CPUs and 52\,GB of host memory, Python \EnvPython{} and PyTorch \EnvTorch{}, with \EnvPackages{} pinned packages and deterministic settings (TensorFloat-32 arithmetic disabled, deterministic cuDNN kernels). %
A run refused to start if any software version, the GPU model, the driver branch or the package-list hash differed from the locked values (Supplementary Section S1.3).
Generative artificial intelligence (AI) assistants (see the declaration) were used to write and debug the experiment code and to run and monitor the experiments; all code behind a sealed result was hashed in the lock before unsealing, and the authors double-checked the code line by line and reviewed the runs and every reported number.

\section{Results}\label{sec:results}
\subsection{Primary decision (confirmatory)}\label{sec:primary}
Table~\ref{tab:sealed_main} gives the main metrics of every declared method on the two sealed sets.
On MVTec AD~2, the macro AU-PRO@0.05 is \ResMvPgms{} for PriMuS and \ResMvB{} for $B$; the paired difference is \DiffMv{} with 95\,\% interval \DiffCiMv{} and Bonferroni 97.5\,\% interval \DiffBonfMv.
On Real-IAD, it is \ResRiPgms{} against \ResRiB, a difference of \DiffRi{} with 95\,\% interval \DiffCiRi{} and Bonferroni interval \DiffBonfRi.
On both sets, the lower Bonferroni bound is above zero and the observed gain exceeds \Practical.
The preregistered decision is: \DecOverall.
This answers \RQ1 positively for the two sealed benchmarks.

These fixed-map intervals do not state how PriMuS would perform when re-run on new batches (Section~\ref{sec:bootstrap}); the claim is only that PriMuS produced large observed gains on the evaluated batches and passed the preregistered rule.
The wider interval on MVTec AD~2 reflects the smaller set and the clustering of lighting variants into one resampling unit.

\begin{table*}[!t]
\centering
\caption{\textbf{Results on the two sealed sets.} Category macro on MVTec AD~2 (8 categories, 1084 images) and Real-IAD C1 (30 categories, 19802 images); the two sets are never pooled. T: transductive, S: single image, +aux: trained on an auxiliary dataset; $B$ is the prior branch alone, PriMuS-var the declared variant with one batch per lighting variant (MVTec AD~2 only). \fc: failed closed, no metric reported (Section~\ref{sec:deviations}). AU-PRO@0.05 at the original resolution is the primary metric; the other metrics at long side 512. Macro: mean over categories. I-AUROC, P-AUROC: image- and pixel-level area under the receiver operating characteristic curve. P-AP: pixel average precision. Second header row: venue and year. \textit{n.d.}: not declared for this set. $^\dagger$: added under the baseline-extension preregistration (Section~\ref{sec:extres}); \textit{n.r.}: not run (the official configuration exceeds the memory of the inference GPU). Only PriMuS against $B$ on AU-PRO@0.05 is confirmatory; all other entries are descriptive. Bold: best; underlined: second best of each row (ties share a rank).}\label{tab:sealed_main}
\vspace{2pt}
\footnotesize
\setlength{\tabcolsep}{2.2pt}
\begin{adjustbox}{max width=\linewidth}
\begin{tabular}{@{}llcccccccccccc@{}}
\toprule
\multirow{3}{*}{Sealed set} & \multirow{3}{*}{Metric} & WinCLIP & RADIO-768 & AnomalyCLIP & AdaCLIP$^\dagger$ & VCP-CLIP$^\dagger$ & AA-CLIP$^\dagger$ & AnomalyDINO-b$^\dagger$ & MuSc & MuSc-V2 & \multicolumn{3}{c}{\textbf{Ours}} \\
\cmidrule(lr){3-11}\cmidrule(l){12-14}
&& {\tiny CVPR 2023} & {\tiny CVPR 2026} & {\tiny ICLR 2024} & {\tiny ECCV 2024} & {\tiny ECCV 2024} & {\tiny CVPR 2025} & {\tiny WACV 2025} & {\tiny ICLR 2024} & {\tiny TPAMI 2026} & $B$ (prior) & PriMuS-var & PriMuS \\
&& S & S & S+aux & S+aux & S+aux & S+aux & T & T & T & S & T & T \\
\midrule
\multirow{5}{*}{\shortstack[l]{MVTec\\AD~2}} & AU-PRO@0.05 \textit{(primary)} & \fc & 0.258 & 0.259 & 0.270 & 0.260 & 0.248 & \textit{n.r.} & 0.293 & 0.284 & \third{0.422} & \first{0.516} & \second{0.500} \\
 & AU-PRO@0.30 & \fc & 0.506 & 0.468 & 0.517 & 0.476 & 0.442 & \textit{n.r.} & 0.533 & 0.501 & \third{0.681} & \first{0.737} & \second{0.725} \\
 & P-AP & \fc & 0.145 & 0.101 & 0.112 & 0.146 & 0.129 & \textit{n.r.} & \third{0.223} & 0.210 & 0.194 & \first{0.285} & \second{0.277} \\
 & P-AUROC & \fc & 0.874 & 0.807 & 0.775 & 0.815 & 0.806 & \textit{n.r.} & \third{0.878} & 0.856 & 0.872 & \first{0.924} & \second{0.923} \\
 & I-AUROC & \fc & \second{0.677} & 0.581 & 0.554 & 0.595 & 0.612 & \textit{n.r.} & 0.631 & \third{0.650} & \first{0.691} & \first{0.691} & \first{0.691} \\
\midrule
\multirow{5}{*}{Real-IAD} & AU-PRO@0.05 \textit{(primary)} & 0.281 & 0.664 & 0.698 & 0.706 & 0.679 & 0.477 & \second{0.848} & 0.805 & 0.786 & \third{0.807} & \textit{n.d.} & \first{0.902} \\
 & AU-PRO@0.30 & 0.605 & 0.861 & 0.871 & 0.891 & 0.885 & 0.753 & \second{0.948} & 0.937 & 0.918 & \third{0.942} & \textit{n.d.} & \first{0.975} \\
 & P-AP & 0.052 & 0.355 & 0.303 & 0.411 & 0.371 & 0.270 & 0.335 & 0.416 & \third{0.434} & \second{0.471} & \textit{n.d.} & \first{0.538} \\
 & P-AUROC & 0.871 & 0.963 & 0.957 & 0.971 & 0.971 & 0.947 & 0.983 & \second{0.986} & \third{0.985} & 0.978 & \textit{n.d.} & \first{0.991} \\
 & I-AUROC & 0.745 & \second{0.883} & 0.787 & 0.791 & 0.773 & 0.710 & 0.863 & 0.867 & \third{0.871} & \first{0.888} & \textit{n.d.} & \first{0.888} \\
\bottomrule
\end{tabular}
\end{adjustbox}
\end{table*}

\subsection{Per-category results on the sealed sets}\label{sec:percat}
\begin{figure*}[!t]
\centering\includegraphics[width=\linewidth]{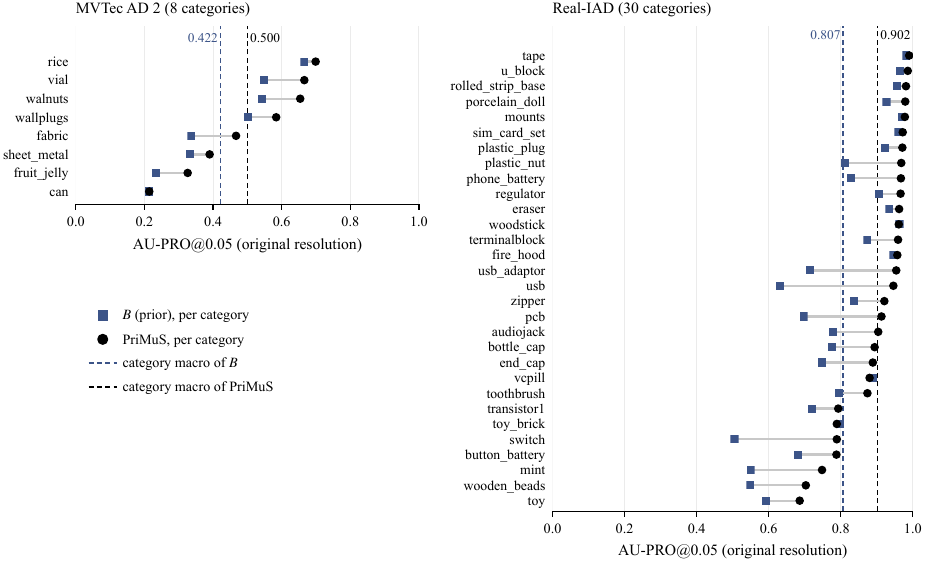}
\caption{\textbf{Per-category AU-PRO@0.05 (original resolution) of PriMuS and of its prior $B$ on the sealed sets, sorted by the PriMuS value.} Left: MVTec AD~2, 8 categories; right: Real-IAD, 30 categories. Squares: $B$; circles: PriMuS; dashed lines: category macros of $B$ (blue) and PriMuS (black). The macro difference is the confirmatory comparison, and the per-category values are descriptive.}\label{fig:dumbbell}
\end{figure*}

Fig.~\ref{fig:dumbbell} shows the per-category values; Supplementary Tables S6 and S8 give them for every method.
PriMuS is below $B$ in \BelowMv{} of MVTec AD~2 and in \BelowRi{} of Real-IAD.
The gain is largest where the prior is weak, for example on Real-IAD usb (+0.3135) and switch (+0.2843), and small where it is strong (tape, mounts); on MVTec AD~2, it ranges from can (+0.0009) to fabric (+0.1293).
The three Real-IAD categories in which PriMuS is slightly below $B$ are those in which the mutual map alone falls furthest below the prior (Section~\ref{sec:m4alone}).

\subsection{Lighting variants on MVTec AD~2}\label{sec:variants}
On the four lighting variants present in all eight categories, the gain of PriMuS over $B$ lies between 0.076 and 0.082, and PriMuS-var, PriMuS and $B$ take the first three places; PriMuS-var and PriMuS are the two best methods on all seven variants, and illumination shifts the absolute level only moderately (descriptive; Table~\ref{tab:mv_variants}).

\begin{table*}[!t]
\centering
\caption{\textbf{AU-PRO@0.05 per lighting variant on sealed MVTec AD~2.} Cat./img.: categories and images with the variant. T, S and +aux as in Table~\ref{tab:sealed_main}. Original resolution; macro over the categories that contain the variant, with category thresholds fixed from the full category. Variants with fewer categories are not comparable with the others. WinCLIP failed closed and is not shown. $^\dagger$: added under the baseline-extension preregistration, evaluated on its stored maps after the run. Bold: best; underlined: second best of each row (ties share a rank). Descriptive.}\label{tab:mv_variants}
\vspace{2pt}
\small
\setlength{\tabcolsep}{3.0pt}
\begin{adjustbox}{max width=\linewidth}
\begin{tabular}{@{}llcccccccccc@{}}
\toprule
\multirow{3}{*}{Lighting variant} & \multirow{3}{*}{Cat./img.} & RADIO-768 & AnomalyCLIP & AdaCLIP$^\dagger$ & VCP-CLIP$^\dagger$ & AA-CLIP$^\dagger$ & MuSc & MuSc-V2 & \multicolumn{3}{c}{\textbf{Ours}} \\
\cmidrule(lr){3-9}\cmidrule(l){10-12}
&& {\tiny CVPR 2026} & {\tiny ICLR 2024} & {\tiny ECCV 2024} & {\tiny ECCV 2024} & {\tiny CVPR 2025} & {\tiny ICLR 2024} & {\tiny TPAMI 2026} & $B$ (prior) & PriMuS-var & PriMuS \\
&& S & S+aux & S+aux & S+aux & S+aux & T & T & S & T & T \\
\midrule
regular & 8 / 184 & 0.258 & 0.251 & 0.271 & 0.257 & 0.240 & 0.289 & 0.296 & \third{0.418} & \first{0.511} & \second{0.499} \\
overexposed & 8 / 184 & 0.250 & 0.242 & 0.265 & 0.253 & 0.238 & 0.288 & 0.293 & \third{0.419} & \first{0.510} & \second{0.501} \\
underexposed & 8 / 184 & 0.255 & 0.246 & 0.270 & 0.255 & 0.244 & 0.295 & 0.296 & \third{0.413} & \first{0.503} & \second{0.489} \\
shift\_1 & 8 / 184 & 0.249 & 0.268 & 0.266 & 0.253 & 0.246 & 0.284 & 0.275 & \third{0.430} & \first{0.528} & \second{0.511} \\
shift\_2 & 7 / 164 & 0.291 & 0.254 & 0.288 & 0.290 & 0.252 & 0.294 & 0.278 & \third{0.453} & \first{0.545} & \second{0.522} \\
shift\_3 & 7 / 164 & 0.295 & 0.265 & 0.294 & 0.297 & 0.261 & 0.296 & 0.286 & \third{0.458} & \first{0.563} & \second{0.539} \\
shift\_4 & 1 / 20 & 0.484 & 0.426 & 0.563 & 0.639 & \third{0.665} & 0.572 & 0.616 & 0.545 & \first{0.700} & \second{0.667} \\
\bottomrule
\end{tabular}
\end{adjustbox}
\end{table*}

\subsection{Comparison with other zero-shot methods on the sealed sets (descriptive)}
On AU-PRO@0.05, PriMuS is above every baseline with a result on each sealed set, with all paired intervals above zero (Fig.~\ref{fig:forest}, Table~\ref{tab:bootci}; all pairs in Supplementary Tables S17 and S18).
Against the transductive baselines, the differences are: on MVTec AD~2, \TransCompMv; on Real-IAD, \TransCompRi.
The prior alone is already a strong per-image method: on MVTec AD~2, $B$ $-$ MuSc is +0.1288 with a 95\,\% interval above zero, whereas on Real-IAD the two are close ($B$ $-$ MuSc +0.0019, 95\,\% interval \mbox{[$-$0.0039, 0.0075]}, computed by the locked bootstrap but not declared). %

\begin{figure*}[!t]
\centering\includegraphics[width=\linewidth]{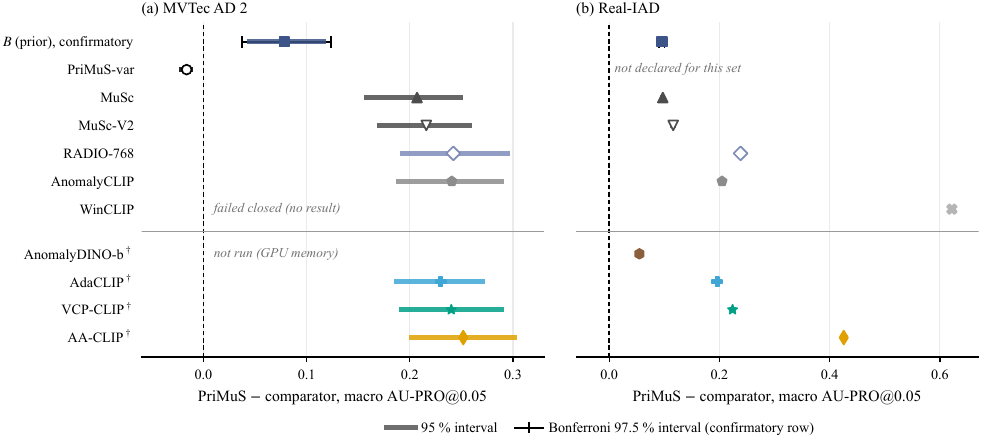}
\caption{\textbf{Paired cluster bootstrap differences of the macro AU-PRO@0.05 (original resolution), PriMuS minus each comparator.} Points: estimates. Colored bars: 95\,\% intervals. Thin black bar with end marks: Bonferroni 97.5\,\% interval of the confirmatory difference PriMuS $-$ $B$. Fixed-map estimand. (a) MVTec AD~2; WinCLIP failed closed (no result). (b) Real-IAD, where the intervals are narrower than the markers; PriMuS-var was not declared for this set. $^\dagger$: added under the baseline-extension preregistration (AnomalyDINO-b not run on MVTec AD~2 because of GPU memory). Only PriMuS $-$ $B$ is confirmatory, and all other rows are descriptive and unadjusted.}\label{fig:forest}
\end{figure*}

\begin{table*}[!t]
\centering
\caption{\textbf{Macro AU-PRO@0.05 with bootstrap intervals on the sealed sets.} Original resolution; 95\,\% paired cluster bootstrap intervals (fixed-map estimand). The two sets are never pooled. \fc: failed closed, no result. \textit{n.d.}: not declared for this set (PriMuS-var: MVTec AD~2 only). $^\dagger$: added under the baseline-extension preregistration; \textit{n.r.}: not run (GPU memory). Bold: best; underlined: second best macro of each set (ties share a rank).}\label{tab:bootci}
\vspace{2pt}
\small
\setlength{\tabcolsep}{6pt}
\begin{tabular*}{\linewidth}{@{\extracolsep{\fill}}lrlrl@{}}
\toprule
 & \multicolumn{2}{c}{MVTec AD~2 (8 cat., 1084 images)} & \multicolumn{2}{c}{Real-IAD (30 cat., 19802 images)} \\
\cmidrule(lr){2-3}\cmidrule(l){4-5}
Method & Macro & 95\,\% interval & Macro & 95\,\% interval \\
\midrule
\textbf{PriMuS} & \second{0.5001} & \mbox{[0.4506, 0.5533]} & \first{0.9023} & \mbox{[0.8991, 0.9057]} \\
PriMuS-var & \first{0.5164} & \mbox{[0.4678, 0.5698]} & \textit{n.d.} & \textit{n.d.} \\
$B$ (prior) & \third{0.4219} & \mbox{[0.3634, 0.4809]} & \third{0.8069} & \mbox{[0.8011, 0.8126]} \\
MuSc & 0.2931 & \mbox{[0.2556, 0.3444]} & \third{0.8050} & \mbox{[0.7989, 0.8111]} \\
MuSc-V2 & 0.2841 & \mbox{[0.2478, 0.3272]} & 0.7863 & \mbox{[0.7799, 0.7929]} \\
RADIO-768 & 0.2579 & \mbox{[0.2079, 0.3086]} & 0.6640 & \mbox{[0.6559, 0.6721]} \\
AnomalyCLIP & 0.2594 & \mbox{[0.2162, 0.3115]} & 0.6976 & \mbox{[0.6898, 0.7052]} \\
WinCLIP & \fc & \fc & 0.2806 & \mbox{[0.2737, 0.2882]} \\
\midrule
AnomalyDINO-b$^\dagger$ & \textit{n.r.} & \textit{n.r.} & \second{0.8476} & \mbox{[0.8430, 0.8522]} \\
AdaCLIP$^\dagger$ & 0.2701 & \mbox{[0.2328, 0.3153]} & 0.7064 & \mbox{[0.6990, 0.7140]} \\
VCP-CLIP$^\dagger$ & 0.2600 & \mbox{[0.2217, 0.3064]} & 0.6785 & \mbox{[0.6710, 0.6859]} \\
AA-CLIP$^\dagger$ & 0.2483 & \mbox{[0.2074, 0.2940]} & 0.4768 & \mbox{[0.4687, 0.4848]} \\
\bottomrule
\end{tabular*}
\end{table*}

On the secondary metrics, PriMuS has the highest pixel AUROC, pixel AP and AU-PRO@0.30 among the methods with a primary result on both sets, apart from PriMuS-var on MVTec AD~2; its image AUROC equals that of $B$ by construction, and per category the pixel-AP ranking sometimes differs from the AU-PRO ranking (Supplementary Tables S7 and S9).

\subsection{Replication on Real-IAD C2 (replication preregistration)}\label{sec:c2}
Table~\ref{tab:c2} reports the single-use run on the third sealed set (Section~\ref{sec:replprereg} and Supplementary Section S9); its primary comparison is confirmatory, its secondary quantities descriptive.
On AU-PRO@0.05 at the original mask resolution, PriMuS reaches 0.8969 and $B$ 0.7769.
The paired difference is +0.1200 with a 95\,\% interval of [0.1160, 0.1241]; its 2.5\,\% quantile, 0.1160, is above zero and the observed difference exceeds 0.010, so, in the preregistered wording, the primary comparison is replicated on Real-IAD C2 (fixed-map bootstrap criterion met; observed gain $\geq$ 0.010).
The difference is larger than on Real-IAD C1, and PriMuS is above $B$ in all 30 categories, from +0.004 (toy\_brick) to +0.343 (usb; Supplementary Table S38). %
Pixel AP rises from 0.418 to 0.489, AU-PRO@0.30 from 0.932 to 0.974 and pixel AUROC from 0.981 to 0.992; image AUROC is 0.870 for both. %

The secondary variant, PriMuS-global, reaches 0.8817 AU-PRO@0.05, +0.1048 above $B$ (95\,\% interval [0.1006, 0.1091]) and 0.0152 below PriMuS ([0.0140, 0.0164]), at 0.42 times the inference time of PriMuS; this ratio is higher than on DEV, where the configurations were timed in one process on the same batches (Section~\ref{sec:cost}).
PriMuS-global is above $B$ in 27 of the 30 categories and keeps 87\,\% of the AU-PRO@0.05 gain of PriMuS over $B$ but only 38\,\% of the pixel-AP gain (0.445 against 0.418 for $B$ and 0.489 for PriMuS); on this set, the tiles thus contribute mainly pixel precision, more than on the DEV sets.
The mutual map alone, derived from the saved maps as in Section~\ref{sec:m4alone} and declared before unsealing, reaches 0.9038 AU-PRO@0.05, +0.1269 above $B$ ([0.1216, 0.1322]) and 0.0069 above PriMuS ([$-$0.0091, $-$0.0047] for PriMuS $-$ mutual map), but its pixel AP is lower than that of $B$ (0.391).
As on Real-IAD C1 (Section~\ref{sec:m4alone}), the whole region-coverage gain over $B$ comes from mutual scoring, and the fusion is ahead of the mutual map alone in pixel precision while retaining the prior's image score.

\begin{table*}[!t]
\centering
\caption{\textbf{Replication on the third sealed set, Real-IAD camera C2 (replication preregistration, single use).} Category macro over 30 categories (22917 images). PriMuS and $B$: primary comparison; PriMuS-global (global instead of tiled prior) and the mutual map alone: secondary and descriptive, declared before unsealing. Intervals: 10000 replicates. Last two columns: PriMuS minus the method in AU-PRO@0.05, fixed-map paired cluster bootstrap. $^\dagger$: added under the baseline-extension preregistration (Section~\ref{sec:extres}); AdaCLIP was not declared for this set. Bold: the primary method. The mutual map alone is derived from the saved maps of the PriMuS run. orig.: original resolution; 512: long side 512; P-AP: pixel average precision.}\label{tab:c2}
\small
\begin{tabular*}{\linewidth}{@{\extracolsep{\fill}}lcccc@{}}
\toprule
 & AU-PRO@0.05 (orig.) & P-AP (512) & PriMuS $-$ method & 95\,\% interval \\
\midrule
\textbf{PriMuS} & \textbf{0.8969} & \textbf{0.4890} & -- & -- \\
$B$ (prior), primary comparison & 0.7769 & 0.4177 & +0.1200 & [0.1160, 0.1241] \\
PriMuS-global & 0.8817 & 0.4451 & +0.0152 & [0.0140, 0.0164] \\
Mutual map alone, $z(M_4)$ (derived) & 0.9038 & 0.3911 & $-$0.0069 & [$-$0.0091, $-$0.0047] \\
\midrule
AnomalyDINO-b$^\dagger$ & 0.8417 & 0.3106 & +0.0552 & [0.0519, 0.0585] \\
VCP-CLIP$^\dagger$ & 0.6660 & 0.3362 & +0.2309 & [0.2255, 0.2364] \\
AA-CLIP$^\dagger$ & 0.4013 & 0.2034 & +0.4956 & [0.4882, 0.5030] \\
\bottomrule
\end{tabular*}
\end{table*}

\subsection{Four further baselines on the sealed sets (baseline-extension preregistration, descriptive)}\label{sec:extres}
Tables~\ref{tab:sealed_main} and~\ref{tab:c2} include the four methods of Section~\ref{sec:extprereg} (all metrics, paired intervals, per-category and per-lighting-variant results in Supplementary Tables S39 to S44).
PriMuS is above each of them in AU-PRO@0.05 and in pixel AP on every set on which they produced a result.
On Real-IAD C1, PriMuS is above AdaCLIP, VCP-CLIP and AA-CLIP in all 30 categories, and on C2 above VCP-CLIP and AA-CLIP in all 30 (AdaCLIP was not declared for C2).
On each Real-IAD view, it is above AnomalyDINO-b in 26 of the 30 categories, and on MVTec AD~2 above each added baseline in at least 7 of the 8 categories.
Among the baselines and the prior, excluding its own variants and the mutual map alone, PriMuS has the highest AU-PRO@0.05 in 22 of the 30 Real-IAD C1 categories.
The corresponding counts are 26 of the 30 C2 categories and 5 of the 8 MVTec AD~2 categories.
The strongest is AnomalyDINO-b, the only other transductive method among them: on Real-IAD C1 it reaches 0.8476, above MuSc and $B$, and on both views it stays 0.055 below PriMuS, with the lowest pixel AP of the transductive methods (0.335 and 0.311), below that of $B$.
Paired fixed-map intervals (10000 replicates, the same resamples as the earlier sealed bootstraps) give PriMuS $-$ AnomalyDINO-b = +0.0548 [0.0511, 0.0585] on Real-IAD C1 and +0.0552 [0.0519, 0.0585] on C2; since the prior alone is below AnomalyDINO-b ($B$ $-$ AnomalyDINO-b $-$0.0407 [$-$0.0464, $-$0.0350] on C1 and $-$0.0648 [$-$0.0700, $-$0.0595] on C2), the margin over this baseline comes from the fusion. %
Against the three vision--language methods with auxiliary training, the differences of PriMuS range from +0.1959 to +0.4255 on Real-IAD C1 and from +0.2301 to +0.2518 on MVTec AD~2.
On C2, where AdaCLIP was not declared, they are +0.2309 against VCP-CLIP and +0.4956 against AA-CLIP.
All these intervals are above zero.
AnomalyDINO-b was not run on MVTec AD~2.
At a shorter side of 448 pixels, the four-times-wider sheet\_metal images yield about 4096 patches (32$\times$128) each.
The patch-distance tensor grows with the square of this number and needs more than the about 22\,GB usable on the inference GPU.
The first stop was caused by a leftover process holding GPU memory; after one recovery, the run again exceeded the GPU memory, so it is reported as not run, as preregistered.
AA-CLIP on Real-IAD C2 stopped once in its evaluation step (host memory) and was resumed under an identical run identity without repeating any prediction.

\subsection{Development sets: comparison of twelve methods (not held out)}\label{sec:devcomp}
\begin{table*}[!t]
\centering
\caption{\textbf{Development sets, all metrics.} Category-macro of all five metrics over the 33 DEV categories (maps at long side 512), same manifests and evaluator for every method. Not held out: the DEV sets were used to design PriMuS. Metric abbreviations, header rows and T, S and +aux as in Table~\ref{tab:sealed_main}. Bold: best; underlined: second best of each row (ties share a rank).}\label{tab:dev_all}
\vspace{2pt}
\scriptsize
\setlength{\tabcolsep}{2.8pt}
\begin{tabular}{@{}llcccccccccccc@{}}
\toprule
\multirow{3}{*}{Level} & \multirow{3}{*}{Metric} & WinCLIP & RADIO-768 & APRIL-GAN & AnomalyCLIP & AdaCLIP & VCP-CLIP & AA-CLIP & AnomalyDINO-b & MuSc & MuSc-V2 & \multicolumn{2}{c}{\textbf{Ours}} \\
\cmidrule(lr){3-12}\cmidrule(l){13-14}
&& {\tiny CVPR 2023} & {\tiny CVPR 2026} & {\tiny arXiv 2023} & {\tiny ICLR 2024} & {\tiny ECCV 2024} & {\tiny ECCV 2024} & {\tiny CVPR 2025} & {\tiny WACV 2025} & {\tiny ICLR 2024} & {\tiny TPAMI 2026} & $B$ (prior) & PriMuS \\
&& S & S & S+aux & S+aux & S+aux & S+aux & S+aux & T & T & T & S & T \\
\midrule
\multirow{2}{*}{Region} & AU-PRO@0.05 & 0.252 & 0.685 & 0.627 & 0.624 & 0.641 & 0.668 & 0.572 & 0.687 & \second{0.751} & 0.674 & \third{0.749} & \first{0.845} \\
 & AU-PRO@0.30 & 0.548 & 0.893 & 0.857 & 0.863 & 0.875 & 0.890 & 0.852 & 0.898 & \second{0.934} & 0.886 & \third{0.915} & \first{0.956} \\
\midrule
\multirow{2}{*}{Pixel} & P-AUROC & 0.769 & 0.942 & 0.911 & 0.936 & 0.931 & 0.943 & 0.935 & 0.958 & \first{0.978} & \third{0.970} & 0.942 & \second{0.976} \\
 & P-AP & 0.127 & 0.387 & 0.325 & 0.285 & 0.358 & 0.382 & 0.338 & 0.392 & \second{0.510} & \third{0.482} & 0.430 & \first{0.545} \\
\midrule
\multirow{1}{*}{Image} & I-AUROC & 0.798 & \second{0.932} & 0.813 & 0.848 & 0.847 & 0.839 & 0.793 & 0.866 & \third{0.906} & 0.875 & \first{0.933} & \first{0.933} \\
\bottomrule
\end{tabular}
\end{table*}

\begin{figure}[!t]
\centering\includegraphics[width=\linewidth]{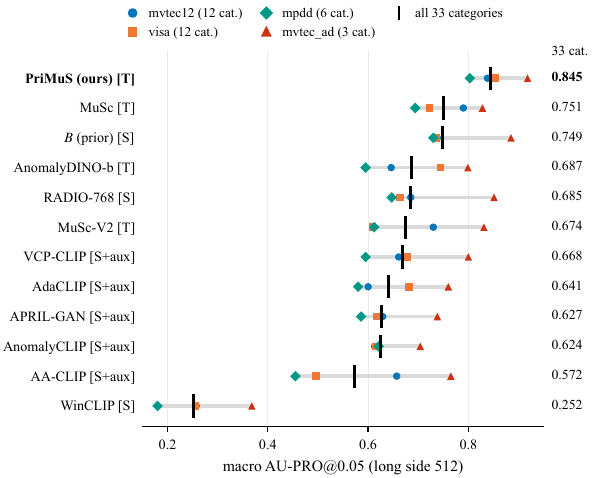}
\caption{\textbf{Comparison of twelve zero-shot methods on the development sets.} Methods are sorted by the macro AU-PRO@0.05 over all 33 development categories (black bar, value on the right). Colored markers: macro per development set, maps at long side 512; the gray line spans the four sets. T: transductive; S: single image; +aux: trained on an auxiliary dataset. PriMuS: locked implementation, pool seed 0. The development sets were used for the design: not held out.}\label{fig:devsota}
\end{figure}

On the DEV sets, which were used for its design and therefore give optimistic values (Fig.~\ref{fig:devsota}, Table~\ref{tab:dev_all}), PriMuS has the highest AU-PRO@0.05 and AU-PRO@0.30 on all four sets (per-set values of all metrics in Supplementary Tables S10 to S14), and the prior alone is above every other single-image method in AU-PRO@0.05 on all four sets. %
On other metrics, PriMuS is not always ahead: over all 33 categories, MuSc is slightly ahead in pixel AUROC, and the transductive baselines lose image AUROC on MPDD, where the AnomalyVFM image score, which PriMuS reuses, keeps it.
The low AA-CLIP values on VisA and MPDD (0.496 and 0.455 AU-PRO@0.05, Supplementary Table S10) describe our protocol and single training run, not the method under its published setting.

\section{Analysis}\label{sec:analysis}
\subsection{System gain and mechanism gain}\label{sec:sysgain}
The gap between PriMuS and the other methods has two sources.
On sealed MVTec AD~2, the tiled prior adds +0.1639 (from unrounded values) to the macro AU-PRO@0.05 of the same released detector at a single resolution of 768 (RADIO-768 to $B$, descriptive), and the fusion adds a further \DiffMv{} ($B$ to PriMuS, the confirmatory comparison).
On Real-IAD, this system gain is +0.1429 (95\,\% interval [0.1374, 0.1485]) and the mechanism gain \DiffRi; the system gain is thus about 1.5 times the mechanism gain on Real-IAD, against about 2.1 times on MVTec AD~2.
This system gain measures resolution and tiling together, since RADIO-768 is not the global 1024 pass used inside $B$.
On DEV, tiling matters mostly for the prior alone: the tiles add \TileGainPriorLo--\TileGainPriorHi{} points to the global prior, but replacing $B$ by the global pass inside the fusion costs only \TileCostLo--\TileCostHi{} points, at \PassesGlobal{} instead of \PassesPgms{} backbone passes per image (DEV, not held out).

\paragraph{From MuSc to PriMuS, step by step} Table~\ref{tab:decomp} decomposes the difference between MuSc and PriMuS.
Step~1 replaces MuSc by the mutual map on RADIO tokens, which changes backbone, resolution and pipeline details at once.
A DEV control run after the sealed evaluations separates these effects: the official MuSc pipeline on the same RADIO tokens, with nothing tuned.
Of the +0.059 AU-PRO of step~1 (+0.060 from the rounded table values), it attributes about +0.034 to the representation and resolution and about +0.025 to the PriMuS mutual map.
The corresponding pixel-AP changes are small ($-$0.004 and $-$0.020; unrounded means).
Steps~2 and~3 add the global and then the tiled prior.
On region coverage, step~1 dominates on every set (+0.060 on DEV, +0.174 on MVTec AD~2, +0.103 on Real-IAD, against +0.034, +0.033 and $-$0.006 for the two fusion steps; differences of the rounded table values), whereas the pixel-AP gain comes from the fusion on DEV and Real-IAD and from mutual scoring on MVTec AD~2.
Real-IAD C2, the only sealed set with all three configurations, shows the same pattern.
The sealed mutual-map rows of MVTec AD~2 and Real-IAD C1 are post hoc (Section~\ref{sec:m4alone}), and the comparison with MuSc is descriptive.

\begin{table*}[!t]
\centering
\caption{\textbf{From MuSc to PriMuS, step by step.} Category macro. AU-PRO: AU-PRO@0.05, at long side 512 on DEV and at original resolution on the sealed sets. P-AP: pixel average precision. DEV: 33 development categories (not held out). Sealed: on MVTec AD~2 and Real-IAD C1, the mutual map alone is derived after unsealing (post hoc) and the global-prior step was not run; on Real-IAD C2, both were declared before unsealing (Section~\ref{sec:c2}), and MuSc was not run. \textit{n.r.}: not run. Step 1 changes backbone, resolution and pipeline details together; the row ``MuSc pipeline on RADIO tokens'' (DEV only, run after the sealed evaluations) keeps the official MuSc pipeline and replaces only its features by those of step 1, which separates the two. Best value of each column in bold. Evidence levels as in Table~\ref{tab:evidence}.}\label{tab:decomp}
\small
\setlength{\tabcolsep}{3pt}
\begin{tabular*}{\linewidth}{@{\extracolsep{\fill}}lcccccccc@{}}
\toprule
 & \multicolumn{2}{c}{DEV (33 cat.)} & \multicolumn{2}{c}{MVTec AD~2} & \multicolumn{2}{c}{Real-IAD C1} & \multicolumn{2}{c}{Real-IAD C2} \\
\cmidrule(lr){2-3}\cmidrule(lr){4-5}\cmidrule(lr){6-7}\cmidrule(l){8-9}
Configuration & AU-PRO & P-AP & AU-PRO & P-AP & AU-PRO & P-AP & AU-PRO & P-AP \\
\midrule
MuSc (official, CLIP ViT-L/14-336) & 0.751 & 0.510 & 0.293 & 0.223 & 0.805 & 0.416 & \textit{n.r.} & \textit{n.r.} \\
MuSc pipeline on RADIO tokens & 0.786 & 0.505 & \textit{n.r.} & \textit{n.r.} & \textit{n.r.} & \textit{n.r.} & \textit{n.r.} & \textit{n.r.} \\
1. mutual map on RADIO tokens & 0.811 & 0.486 & 0.467 & \textbf{0.278} & \textbf{0.908} & 0.429 & \textbf{0.904} & 0.391 \\
2. $+$ global prior (PriMuS-global) & 0.837 & 0.531 & \textit{n.r.} & \textit{n.r.} & \textit{n.r.} & \textit{n.r.} & 0.882 & 0.445 \\
3. $+$ tiled prior (\textbf{PriMuS}) & \textbf{0.845} & \textbf{0.545} & \textbf{0.500} & 0.277 & 0.902 & \textbf{0.538} & 0.897 & \textbf{0.489} \\
\bottomrule
\end{tabular*}
\end{table*}

\subsection{Mutual map alone on sealed MVTec AD~2 and Real-IAD C1 (exploratory, post hoc)}\label{sec:m4alone}
After unsealing, we derived $z(M_4)$ alone exactly from the saved maps of the sealed PriMuS run ($z(M_4)=(S-z(B))/2$, with $z(B)$ recomputed from the saved prior maps and the stored batch statistics) and evaluated it with the locked evaluator and the locked bootstrap code.
Because $z(M_4)$ is a per-category affine transformation of $M_4$, its AU-PRO and AUROC equal those of $M_4$.
Because it was defined after the sealed results were known, this analysis is DEV-type evidence and cannot establish whether $B$ is needed on held-out data.

\begin{table*}[!t]
\centering
\caption{\textbf{Prior, mutual map alone and fusion on sealed MVTec AD~2 and Real-IAD C1.} Category-macro values. $B$ and PriMuS: sealed runs. Mutual map alone, $z(M_4)$: exploratory, recovered after unsealing from the saved maps of the sealed PriMuS run; no role in the preregistered decision. P-AP: pixel average precision. Best value of each row in bold.}\label{tab:branches}
\small
\begin{tabular*}{\linewidth}{@{\extracolsep{\fill}}llrrr@{}}
\toprule
Set & Metric & Prior $B$ & Mutual $z(M_4)$ alone \textit{(post hoc)} & \textbf{PriMuS} \\
\midrule
MVTec AD~2 & AU-PRO@0.05 (primary) & 0.422 & 0.467 & \textbf{0.500} \\
 & P-AP & 0.194 & \textbf{0.278} & 0.277 \\
\midrule
Real-IAD & AU-PRO@0.05 (primary) & 0.807 & \textbf{0.908} & 0.902 \\
 & P-AP & 0.471 & 0.429 & \textbf{0.538} \\
\bottomrule
\end{tabular*}
\end{table*}

Table~\ref{tab:branches} gives the macro results. \MFourPosthocPairs

On Real-IAD, the mutual map alone is ahead of PriMuS in 17 of 30 categories (Supplementary Table S16) and below the prior in six, including toy\_brick, woodstick and vcpill, where the fusion recovers most of its loss.
The prior thus contributes mainly pixel precision on Real-IAD, while on MVTec AD~2 the two pixel AP values differ by 0.001.
A weighted sum of standardized maps does not constrain the AU-PRO of the fused map to lie between those of its branches, and the per-category counts show both cases (exploratory).
On AU-PRO@0.05, PriMuS is above both branches in 6 of 8 categories of MVTec AD~2 and in 10 of 30 categories of Real-IAD.
For example, on fabric, it reaches 0.4668, against 0.3915 for the mutual map alone and 0.3375 for the prior.
It lies between the branches in the other categories and is below both in none of the 38.
Where it lies between them, the prior pulls the fusion up where the mutual map is weak (toy\_brick: 0.613 to 0.789, prior 0.798) and down where the prior is weak (fruit\_jelly: 0.477 to 0.326, prior 0.233).
On the DEV sets, the locked ablation places the fusion above the mutual map alone by \ScopeGainLo--\ScopeGainHi{} points (Section~\ref{sec:abl}; DEV, not held out).

\subsection{Seed stability, ablation and batch organization}\label{sec:abl}
\begin{figure*}[!t]
\centering\includegraphics[width=\linewidth]{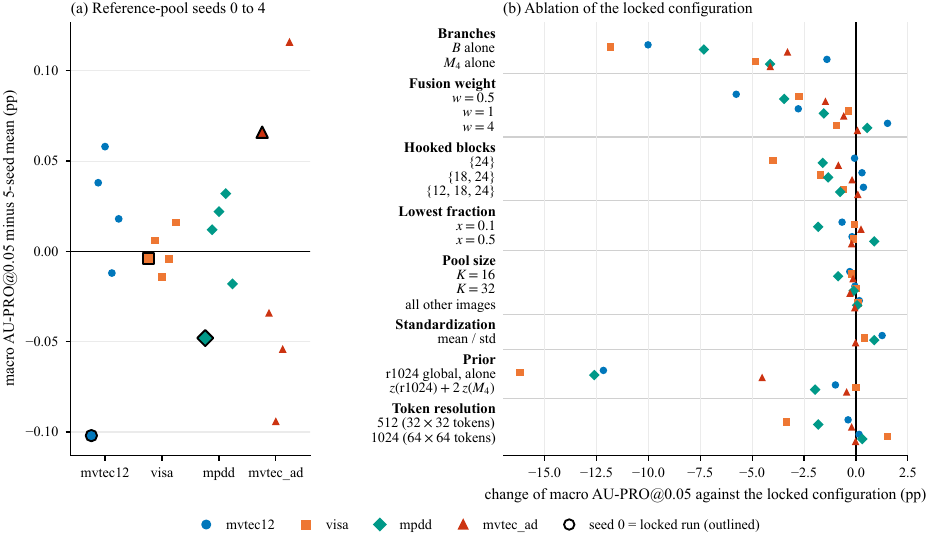}
\caption{\textbf{Follow-up experiments on the DEV sets with the locked implementation.} (a) Macro AU-PRO@0.05 per reference-pool seed minus the 5-seed mean of the set, in points (pp; one point is 0.01); seed 0, the locked run, outlined. (b) Change of the macro AU-PRO@0.05 against the locked configuration for every ablation setting, per DEV set, in pp. In (b), bold labels name groups of settings, $B$ is the prior and $M_4$ the mutual map. $w$: fusion weight. Hooked blocks: backbone blocks whose tokens enter the mutual map. $x$: lowest fraction of the pool. $K$: pool size. Mean / std: mean and standard-deviation standardization. r1024: global prior at 1024 pixels instead of the tiles. Token resolution: input resolution of the mutual branch. DEV, not held out.}\label{fig:followup}
\end{figure*}

These experiments use the locked implementation unchanged; on DEV they describe sensitivity, not held-out performance (Fig.~\ref{fig:followup}; Supplementary Tables S28 to S31).

\paragraph{Reference-pool seeds (DEV)} The only randomness of PriMuS, the seeded reference pool, matters in \MsNdep{} of the 33 DEV categories (those with more than \HpK{} other images).
Over pool seeds 0--4, the sample standard deviation of the macro AU-PRO@0.05 is at most \MsSdMax{} per DEV set, the 33-category macro is \MsMeanAll{} $\pm$ \MsSdAll{}, and the largest per-category standard deviation is \MsCatSdMax{} (\MsCatSdMaxName); seed variation is therefore small compared with the differences between methods, and the image AUROC does not depend on the seed.

\paragraph{Ablation (DEV)} Fig.~\ref{fig:followup}(b) varies one factor at a time around the locked configuration; the ranges below are changes of the AU-PRO@0.05 over the four DEV sets, in points, per group of settings (Supplementary Table S29 lists the values).
Both branches are needed: the prior alone gives \AblBRng{} and the mutual map alone \AblMRng.
Lower fusion weights are worse ($w=0.5$: \AblWhalfRng, $w=1$: \AblWoneRng), whereas $w=4$ gives \AblWfourRng, so the locked weight lies on a broad plateau.
Among the remaining groups, the method is most sensitive to the hooked blocks (last block alone: \AblLastRng) and the token resolution (input of 512: \AblTokLoRng), mildly sensitive to the lowest fraction ($x=0.1$: \AblXloRng) and insensitive to the pool size above 16 (all other images: \AblKallRng).
Mean/standard-deviation standardization gives the higher AU-PRO@0.05 on \MeanstdAupN{} DEV sets and median/IQR the higher pixel AP on \MedianPapN, so neither is uniformly better; the global instead of the tiled prior inside the fusion costs \TileCostLo--\TileCostHi{} points.
The locked configuration is reasonable but not optimal on every DEV set (all settings: Supplementary Tables S29 and S30).

\paragraph{Batch size (DEV)} Each DEV category was split into random disjoint sub-batches of target size $b\in\{16,32,64\}$ (three partition seeds), each scored with its own pool, statistics and fallback.
With $b\ge32$, the macro AU-PRO@0.05 is at most \BsGeMaxDrop{} points below the full category batch on every DEV set, and \BsCatsThirtyTwo{} categories ($b=32$) and \BsCatsSixtyFour{} ($b=64$) drop by more than 1 point.
With $b=16$, the drop is \BsSixteenLo--\BsSixteenHi{} points in AU-PRO@0.05 and \BsSixteenPapLo--\BsSixteenPapHi{} points in pixel AP, \BsCatsSixteen{} categories drop by more than 1 point, and some sub-batches have only 8 images and fall back to the prior alone (\BsFallback{} sub-batches; Supplementary Table S31).
Since these sub-batches contain many defective images, the mutual score does not appear to need many clean references as long as defects differ.

\paragraph{Batch organization (sealed MVTec AD~2, descriptive)} PriMuS-var builds one batch per lighting variant instead of pooling the variants of a category, so the references of a query contain no other view of the same object.
It reached \ResMvPgmsVar{} against \ResMvPgms{} for PriMuS (PriMuS $-$ PriMuS-var $= -0.0163$, 95\,\% interval $[-0.0236, -0.0101]$). %
This split, based on acquisition metadata only, changes same-object references, illumination homogeneity and batch size at once, so their individual effects remain unresolved.
Same-object references can let a defect patch match the same defect seen under another illumination, which is the recurring-defect mechanism of Section~\ref{sec:contam}.

\subsection{Failure under recurring defects}\label{sec:contam}
Mutual scoring assumes that a defect is rare in the batch, and defects that recur across the batch are treated as common structure.
With reference pools of 12 images of controlled anomalous share, the fused map of a pre-lock prototype on DEV MPDD (fast approximation of AU-PRO@0.05) fell from \ContMpddClean{} with a clean pool to \ContMpddFull{} with a fully anomalous pool, below the prior alone (\ContMpddB), whereas on mvtec12 it declined only from 0.8408 to 0.8258 (Supplementary Tables S23 and S26); two predeclared contamination-robust variants failed their criteria (Supplementary Tables S24 to S27).
In simulated batches of 32 images of the locked method (Supplementary Table S33 and Section S8.2), PriMuS was above the prior on average in every setting, but with one recurring defect type making up 50 or 75\,\% of the batch its margin fell to 0.038 and 0.039 and it was below the prior in 16 and 20\,\% of the batches; these settings also retain fewer defect types, on which the prior alone is higher.
Two label-free batch monitors (the share of images flagged by the prior and the rank correlation of the two branches' image scores) did not identify the batches in which PriMuS falls below the prior (AUROC 0.45 and 0.50).

\paragraph{Low anomalous shares in production-size batches (DEV, declared)} Batches of 32 cannot represent the low defect rates of a running line.
A second simulation, declared before it was run, uses batches of 200 images with 2, 4 or 10 anomalous images (1, 2 and 5\,\%), drawn with mixed defects (10 draws) or with one recurring defect type (5 draws per type).
Normals are test normals completed with up to 400 training normals (28 categories can fill a batch; the recurring cells cover the 16 with more than one defect type), and all configurations come from one extraction per category (Table~\ref{tab:lowshare}).
In every cell, PriMuS is above the prior, by 0.111 to 0.132 in AU-PRO@0.05 and by 0.115 to 0.138 in pixel AP, with all category-bootstrap intervals above zero; its category mean in AU-PRO@0.05 is below that of the prior in no category, while 2.1 to 6.4\,\% of the individual batches fall below the prior.
The mutual map alone is level with PriMuS in AU-PRO@0.05 (PriMuS minus mutual map alone: $-0.019$ to $+0.001$, every interval including zero; the mutual map is nominally higher in the recurring cells) and below it in pixel AP by 0.012 to 0.033.
PriMuS-global is above the tiled PriMuS in AU-PRO@0.05 in all six cells (by 0.003 to 0.008; the interval excludes zero only at 2\,\% mixed) and in pixel AP in four of them, at about a fifth of the inference time.
With 95 to 99\,\% normal images the batch is a clean reference and the tiles add little, whereas they added pixel precision on the anomaly-rich sealed Real-IAD C2 view (Section~\ref{sec:c2}).

\begin{table*}[!t]
\centering
\caption{\textbf{Production-size batches with low anomalous shares (DEV, batches of 200, declared before the run).} Macro over categories of the per-category mean batch-wise AU-PRO@0.05 and pixel AP; difference to the prior in AU-PRO@0.05 with category-bootstrap 95\,\% interval (10000 replicates); last column: share of batches in which PriMuS is below the prior. Share: anomalous images per batch. Cat.: categories. Mixed: mixed defect types. Recurring: one defect type per batch, in categories with more than one defect type. Not held out.}\label{tab:lowshare}
\small
\begin{adjustbox}{max width=\linewidth}
\begin{tabular}{@{}llrrcccccc@{}}
\toprule
 & & & & \multicolumn{4}{c}{AU-PRO@0.05 / pixel AP} & & \\
\cmidrule(lr){5-8}
Scenario & Share & Cat. & Batches & Prior & PriMuS-global & Mutual map alone & \textbf{PriMuS} & PriMuS $-$ prior [95\,\%] & Batches $<$ prior \\
\midrule
Mixed & 1\,\% & 28 & 280 & 0.802 / 0.333 & 0.932 / 0.454 & 0.927 / 0.415 & 0.927 / 0.448 & +0.126 [0.087, 0.169] & 6.4\,\% \\
 & 2\,\% & 28 & 280 & 0.782 / 0.327 & 0.920 / 0.457 & 0.915 / 0.425 & 0.914 / 0.449 & +0.132 [0.095, 0.174] & 5.4\,\% \\
 & 5\,\% & 28 & 280 & 0.790 / 0.353 & 0.924 / 0.472 & 0.921 / 0.440 & 0.921 / 0.473 & +0.132 [0.090, 0.181] & 2.1\,\% \\
\midrule
Recurring & 1\,\% & 16 & 380 & 0.793 / 0.394 & 0.923 / 0.538 & 0.934 / 0.513 & 0.915 / 0.525 & +0.122 [0.062, 0.197] & 3.7\,\% \\
 & 2\,\% & 16 & 380 & 0.804 / 0.430 & 0.922 / 0.572 & 0.934 / 0.551 & 0.916 / 0.568 & +0.113 [0.056, 0.186] & 5.0\,\% \\
 & 5\,\% & 16 & 370 & 0.799 / 0.456 & 0.915 / 0.580 & 0.928 / 0.555 & 0.910 / 0.587 & +0.111 [0.055, 0.184] & 4.1\,\% \\
\bottomrule
\end{tabular}
\end{adjustbox}
\end{table*}

\subsection{Qualitative analysis}\label{sec:qual}
\begin{figure*}[!t]
\centering\includegraphics[width=0.95\linewidth]{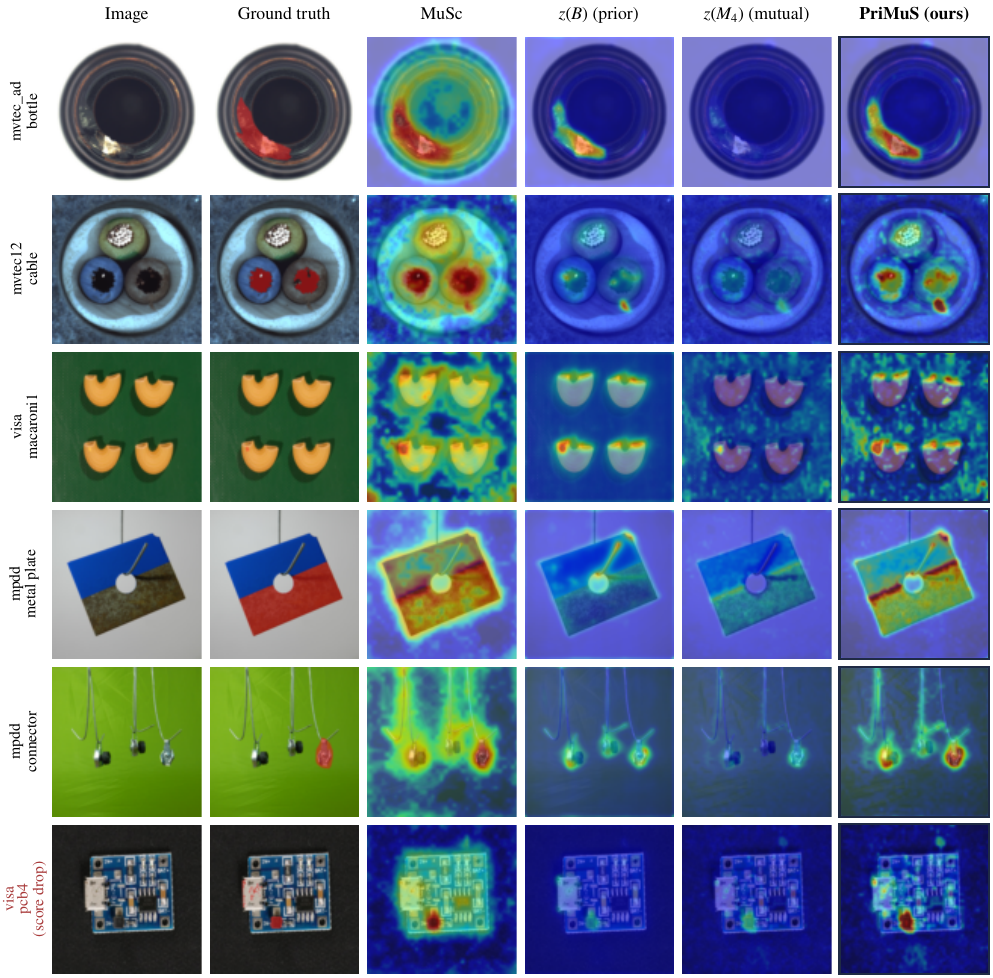}
\caption{\textbf{Visualization of anomaly localization of MuSc, the prior $z(B)$, the mutual map $z(M_4)$ and PriMuS.} Development images only, locked implementation (full category batch, pool seed 0); maps are drawn as overlays on the input, the ground truth in red. $z(\cdot)$ denotes batch standardization (Eq.~\eqref{eq:z}). Within a row, $z(B)$, $z(M_4)$ and PriMuS share one color scale; the official MuSc map has its own range. Each row shows the anomalous test image with the median defect area of its category. In the bottle and metal plate rows, PriMuS keeps the background suppression of the prior. On macaroni1 and pcb4, it inherits scattered responses of the mutual map. Last row: VisA pcb4, a category in which PriMuS has a lower AU-PRO@0.05 than $B$ (0.713 against 0.731, Supplementary Table S15). The label refers to the category, not to the image. No sealed image is shown.}\label{fig:qual}
\end{figure*}

In Fig.~\ref{fig:qual} (DEV images selected by rule), the prior $z(B)$ is smooth and object-aware but sometimes covers only part of a defect (cable) or responds to salient normal structures, while the mutual map $z(M_4)$ follows defect boundaries more closely at the price of scattered responses on textured or variable regions; the MuSc map is coarser, consistent with its lower AU-PRO at low false-positive rates.
In the failure case (VisA pcb4), the mutual map responds to small, high-contrast components that vary between boards, and the fusion inherits these false positives.

\subsection{Cost}\label{sec:cost}
\begin{figure*}[!t]
\centering\includegraphics[width=\linewidth]{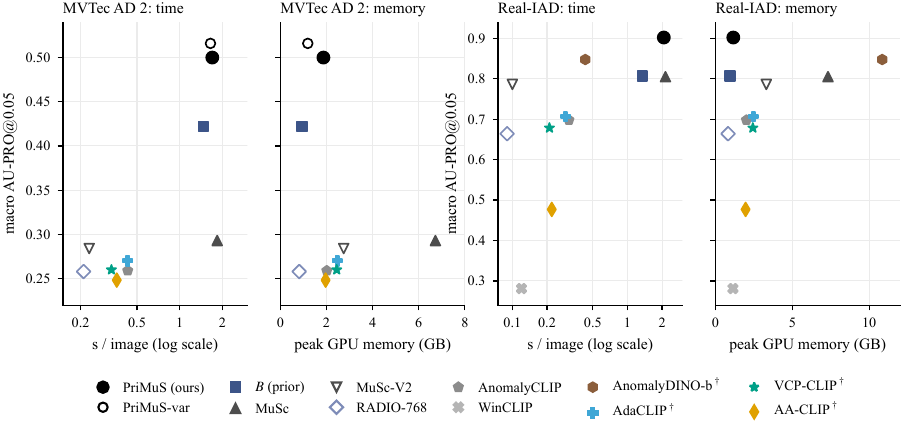}
\caption{\textbf{Accuracy against cost of the completed sealed runs on one NVIDIA L4.} Macro AU-PRO@0.05 against inference time per image (log scale) and peak allocated GPU memory (1\,GB on the axis is 1024\,MB of Table~\ref{tab:costsealed}); left pair: MVTec AD~2, right pair: Real-IAD. Real-IAD times are indicative (Table~\ref{tab:costsealed}). Peak GPU memory excludes host memory, which held the token tensors of PriMuS on Real-IAD. $^\dagger$: added under the baseline-extension preregistration, each run alone on its machine.}\label{fig:cost}
\end{figure*}

Measured on the sealed runs on one NVIDIA L4, PriMuS needed \CostPgmsMv{}\,s per image on MVTec AD~2 against \CostBMv{}\,s for $B$ (\CostRelMv), and \CostPgmsRi{}\,s against \CostBRi{}\,s on Real-IAD (\CostRelRi; both relative changes computed from the total times in Table~\ref{tab:costsealed}).
The Real-IAD times are indicative (Section~\ref{sec:deviations}).
The peak GPU memory of PriMuS was 1910\,MB on MVTec AD~2 and 1184\,MB on Real-IAD, below MuSc and MuSc-V2; the single-image $B$ and RADIO-768 needed 961 and 834\,MB on both sets.
On Real-IAD, PriMuS kept its tokens in host memory (Section~\ref{sec:complexity}).
Fig.~\ref{fig:cost} places every method in the plane of accuracy against time and memory; on Real-IAD, RADIO-768, MuSc-V2 and WinCLIP needed 0.09--0.12\,s per image, more than ten times less than PriMuS.
The strongest added baseline, AnomalyDINO-b, needed 0.43\,s per image on Real-IAD but 10.8\,GB of GPU memory (11109\,MB), nine times the peak of PriMuS, because its memory grows with the square of the number of patches per image (Section~\ref{sec:extres}).

\begin{table*}[!t]
\centering
\caption{\textbf{Measured inference cost of the completed sealed runs (one NVIDIA L4).} Infer: total inference time; s/img: seconds per image; GPU: peak allocated GPU memory. Real-IAD times are indicative (some runs overlapped with another run's evaluation). \textit{n.d.}: not declared for this set (PriMuS-var was declared for MVTec AD~2 only); \fc: failed closed at evaluation (Section~\ref{sec:deviations}), so no cost is listed. $^\dagger$: added under the baseline-extension preregistration, each run alone on its machine; \textit{n.r.}: not run (GPU memory).}\label{tab:costsealed}
\small
\begin{tabular*}{\linewidth}{@{\extracolsep{\fill}}lrrrrrr@{}}
\toprule
 & \multicolumn{3}{c}{MVTec AD~2 (1084 images)} & \multicolumn{3}{c}{Real-IAD (19802 images)} \\
\cmidrule(lr){2-4}\cmidrule(l){5-7}
Method & Infer (s) & s/img & GPU (MB) & Infer (s) & s/img & GPU (MB) \\
\midrule
\textbf{PriMuS} & 1840 & 1.70 & 1910 & 40904 & 2.07 & 1184 \\
PriMuS-var & 1788 & 1.65 & 1215 & \textit{n.d.} & \textit{n.d.} & \textit{n.d.} \\
$B$ (prior) & 1589 & 1.47 & 961 & 26641 & 1.35 & 961 \\
RADIO-768 & 225 & 0.21 & 834 & 1695 & 0.09 & 834 \\
MuSc & 1997 & 1.84 & 6886 & 42473 & 2.14 & 7496 \\
MuSc-V2 & 252 & 0.23 & 2809 & 1977 & 0.10 & 3383 \\
AnomalyCLIP & 469 & 0.43 & 2059 & 6162 & 0.31 & 2059 \\
WinCLIP & \fc & \fc & \fc & 2359 & 0.12 & 1162 \\
\midrule
AdaCLIP$^\dagger$ & 462 & 0.43 & 2523 & 5668 & 0.29 & 2523 \\
VCP-CLIP$^\dagger$ & 360 & 0.33 & 2501 & 4110 & 0.21 & 2488 \\
AA-CLIP$^\dagger$ & 392 & 0.36 & 2008 & 4388 & 0.22 & 2003 \\
AnomalyDINO-b$^\dagger$ & \textit{n.r.} & \textit{n.r.} & \textit{n.r.} & 8435 & 0.43 & 11109 \\
\bottomrule
\end{tabular*}
\end{table*}

\paragraph{Cost and quality of the two branches (DEV)} Most of the prior's time goes to the nine tiles: PriMuS runs \PassesPgms{} backbone passes per image and PriMuS-global \PassesGlobal{}.
Run in one process on one NVIDIA L4 on the same DEV category batches, the mutual map alone, PriMuS-global and the full PriMuS reached 33-category macros of 0.811, 0.837 and 0.845 in AU-PRO@0.05 (0.486, 0.531 and 0.545 in pixel AP) at 0.20, 0.34 and 1.55\,s per image, with the same peak GPU memory, which is reached in the batch step (Supplementary Table S32). %
On DEV, the global prior thus gives most of the pixel-precision benefit of the prior at a small fraction of the cost of the tiles.

\subsection{Does the fusion transfer to other priors? (DEV)}\label{sec:generality}
To test whether the benefit comes from the fusion rule itself, the locked mutual map of every DEV category was fused, with the same rule and weight, $z(\tilde B) + 2\,z(M_4)$, with the saved maps of six other per-image zero-shot methods used as priors $\tilde B$ (Supplementary Tables S34, S35 and S37).
The fusion improved the AU-PRO@0.05 of every prior, in 197 of the 198 prior--category pairs, and the pixel AP of every prior on average.
A gain over the mutual map alone appeared only with the two strongest priors, RADIO-768 and VCP-CLIP ($+0.022$ and $+0.028$, 95\,\% intervals $[0.004, 0.041]$ and $[0.010, 0.047]$); the weakest prior, WinCLIP, was neutral, and the fused maps of the three mid-range priors (AnomalyCLIP, AdaCLIP and APRIL-GAN) fell below the mutual map.

\subsection{Does the mutual branch depend on the backbone? (DEV)}\label{sec:backbones}
To test whether the mutual branch needs the tokens of an anomaly foundation model, the locked mutual scoring (same layers at the same relative depths, same reference pools, same aggregation) was recomputed on the tokens of five other backbones, and each mutual map was fused with the saved prior $B$ by the locked rule (Table~\ref{tab:backbones}).
The declared backbones, all at a 48$\times$48 token grid, are the adapter-free RADIOv2.5-L from which AnomalyVFM starts, DINOv2 ViT-L/14 with registers, CLIP ViT-L/14-336 as in MuSc, and DINOv3 if obtainable without gated-repository credentials, else SigLIP~2 So400m/14.
SigLIP~2 was run as this fourth backbone.
DINOv3 ViT-L/16 was added afterwards with gated-repository credentials, contrary to that condition, and is reported as a supplementary row.
Re-extracted AnomalyVFM-RADIO tokens reproduced the locked maps (macro differences below $10^{-7}$).
The fusion raises AU-PRO@0.05 over the mutual map alone for every backbone, by 0.015 (DINOv3) to 0.083 (SigLIP~2).
For the mutual map alone, the anomaly foundation model is not the best backbone: the adapter-free RADIOv2.5-L is 0.0075 above it ([$-$0.0145, $-$0.0013] for AnomalyVFM $-$ RADIOv2.5-L), DINOv2 and DINOv3 are level with it, and only CLIP and SigLIP~2 are clearly below. DINOv3 tokens alone give the highest pixel AP of all rows (0.5805, above every fused map), which makes DINOv3 a candidate for the mutual branch where pixel precision matters.
After fusion, the backbones are closer (0.817 to 0.845), and AnomalyVFM-RADIO is 0.002 above the adapter-free RADIOv2.5-L ([0.0009, 0.0036]).
By the declared rule, the mutual branch therefore does not require an anomaly foundation model.
On the DEV sets, the tokens of RADIOv2.5-L and DINOv2, and of the later-added DINOv3, serve about as well, whereas those of CLIP and SigLIP~2 do not.
DINOv3 was run with bfloat16 autocast instead of the declared float16, because float16 produced non-finite tokens on the first image (a deviation recorded before its run).

\begin{table*}[!t]
\centering
\caption{\textbf{Mutual scoring on other backbones (DEV, 33 categories, declared before the runs).} Mutual map alone and fusion with the saved prior $B$ by the locked rule. Last two columns: AnomalyVFM-RADIO minus the backbone, AU-PRO@0.05, category bootstrap 95\,\% interval (10000 replicates). reg: with registers; bf16: bfloat16 autocast instead of the declared float16. P-AP: pixel average precision. Not held out. Bold: best of each column.}\label{tab:backbones}
\footnotesize\setlength{\tabcolsep}{3pt}
\begin{tabular*}{\linewidth}{@{\extracolsep{\fill}}lcccccc@{}}
\toprule
 & \multicolumn{2}{c}{Mutual map alone} & \multicolumn{2}{c}{Fusion} & \multicolumn{2}{c}{AnomalyVFM $-$ backbone} \\
\cmidrule(lr){2-3}\cmidrule(lr){4-5}\cmidrule(lr){6-7}
Backbone & AU-PRO & P-AP & AU-PRO & P-AP & mutual & fusion \\
\midrule
AnomalyVFM-RADIO & 0.8105 & 0.4857 & \textbf{0.8445} & 0.5446 & -- & -- \\
RADIOv2.5-L (no adapter) & 0.8180 & 0.5096 & 0.8424 & 0.5443 & $-$0.0075 [$-$0.0145, $-$0.0013] & +0.0021 [0.0009, 0.0036] \\
DINOv2 ViT-L/14 (reg) & 0.8110 & 0.5221 & 0.8394 & 0.5471 & $-$0.0005 [$-$0.0153, 0.0145] & +0.0051 [$-$0.0036, 0.0164] \\
CLIP ViT-L/14-336 & 0.7815 & 0.4976 & 0.8166 & 0.5228 & +0.0290 [0.0078, 0.0514] & +0.0279 [0.0104, 0.0507] \\
SigLIP~2 So400m/14 & 0.7407 & 0.4216 & 0.8237 & 0.5273 & +0.0698 [0.0512, 0.0903] & +0.0209 [0.0114, 0.0332] \\
DINOv3 ViT-L/16 (bf16) & \textbf{0.8191} & \textbf{0.5805} & 0.8342 & \textbf{0.5664} & $-$0.0086 [$-$0.0292, 0.0142] & +0.0103 [$-$0.0044, 0.0299] \\
\bottomrule
\end{tabular*}
\end{table*}

\subsection{Scoring without waiting for a batch (DEV, exploratory)}\label{sec:online}
A causal variant scores each image at arrival against the most recent 64 previous images of its category (the prior alone while fewer than 8 are available), with the median and IQR taken over the current window and otherwise the locked components and weight.
On the DEV sets, it reached a macro AU-PRO@0.05 of 0.824 (mean of three arrival orders), against 0.845 for the batch version and 0.749 for the prior alone, i.e.\ 79\,\% of the gain of the batch version without waiting for a batch (95\,\% interval of this share: 65--88\,\%; Supplementary Tables S36 and S37).
It was defined after the sealed results were known and is future work, not a validated method.

\section{Discussion}\label{sec:discussion}
\subsection{What the results show about foundation-model tokens and transductive inference}\label{sec:fmtokens}
Three observations concern the learning system rather than the inspection task; each carries its evidence level.
First, training-free matching across the batch on the backbone's tokens localized defects better than the detector's own anomaly map.
This held although the prior used ten backbone passes per image and the mutual map one.
The mutual map alone was above the prior on the DEV sets (0.811 against 0.749 in AU-PRO@0.05) and on Real-IAD C1 (0.908 against 0.807, post hoc).
It was also above the prior on Real-IAD C2 (0.904 against 0.777, declared) and, with an interval that includes zero, on MVTec AD~2 (0.467 against 0.422, post hoc).
This suggests that the tokens carry localization evidence that the head, trained on synthetic anomalies, does not exploit.
The batch supplies the reference distribution that a per-image model does not have.

Second, this evidence lies mainly at middle depths of the network and does not depend on anomaly-specific adaptation.
In the development grid, blocks 12 and 18 gave better single-depth mutual maps than the last block on all four DEV sets (Supplementary Table S21).
In the locked ablation, using the last block alone changed the fused AU-PRO@0.05 by \AblLastRng{} points over the four DEV sets (Section~\ref{sec:abl}).
For the mutual map alone, the adapter-free RADIOv2.5-L tokens were slightly better than the adapted ones, and DINOv2 tokens were level with the adapted ones (Table~\ref{tab:backbones}; DEV, declared).
DINOv3 tokens, added after the declaration, were also level, whereas the language-aligned CLIP and SigLIP~2 tokens were below.
Adaptation on synthetic anomalies thus seems to specialize the network for its head without improving the patch similarity that transductive scoring uses.

Third, the per-image and the batch scores fail in different places, so, relative to its better branch, their sum works as a hedge more than as a uniform gain.
On the 38 sealed categories, the fused map was never below both branches (exploratory), but on the primary metric the mutual map alone matched or exceeded the fusion on both Real-IAD views.
On DEV, the fusion raised each of six other per-image priors, yet it exceeded the mutual map alone only with the two strongest of them (Section~\ref{sec:generality}).
A per-image model therefore adds most to transductive scoring when it is strong: in pixel precision on Real-IAD, and in the categories where the batch misleads (Section~\ref{sec:m4alone}).
\subsection{Why the fusion helps: complementary errors}
The per-category results suggest where each branch fails.
The prior is weak on some categories, such as switch and usb on Real-IAD (AU-PRO@0.05 of 0.505 and 0.632), plausibly where defects or normal variability differ from its synthetic training anomalies.
Mutual scoring measures only how unusual a patch is relative to the batch, so it is strong where normal appearance is repetitive (its map alone reaches 0.933 on switch, Supplementary Table S16).
Conversely, mutual scoring fails where normal appearance varies or defects resemble normal structure elsewhere in the batch, as on toy\_brick and woodstick.
After robust standardization, the sum keeps a high response where either branch is confident.
On the 38 sealed categories of Section~\ref{sec:m4alone} (exploratory), the fusion gave up some of the best case but avoided the worst case of either branch.
This property is useful when the characteristics of a new product are unknown.
On Real-IAD, pixel AP, which penalizes false-positive pixels more than AU-PRO, shows the same complementarity (Table~\ref{tab:branches}).
This agrees with the qualitative examples (Section~\ref{sec:qual}): the object-aware prior suppresses scattered false positives of the mutual map, and the mutual map sharpens the defect boundaries of the prior.

\subsection{When the fusion does not help}
When the prior is already near its ceiling (for example tape, mounts and woodstick on Real-IAD), the fusion adds little and can lose a little.
When the batch contains recurring defects, the mutual map degrades and the fused map can fall below the prior, mainly when one defect type makes up half or more of the batch (Section~\ref{sec:contam}).
When the mutual map is much better than the prior, as on fruit\_jelly or switch, the fixed weight leaves accuracy unused; on both Real-IAD views, the mutual map alone was slightly ahead in macro AU-PRO@0.05.
When only image-level decisions are needed, PriMuS adds nothing, because its image score is that of the prior, and when latency or compute is critical, a single-pass model is an order of magnitude faster (Section~\ref{sec:cost}).

\subsection{Engineering implications and deployment guidance}\label{sec:deploy}
The following conditions of use answer \RQ3; they are derived from the reported measurements and were not tested on a production line.
\begin{itemize}
\item \textbf{Batch requirement and latency.} PriMuS needs a batch of one product category (the prior alone below \HpMinRefs{} references); about 32 images is a reasonable starting point (Section~\ref{sec:abl}), and waiting for the batch suits lot release or offline review rather than immediate rejection.
\item \textbf{Recurring defects.} If a process fault produces the same defect on many parts, the fused map can fall below the prior alone, and the label-free monitors we tested did not identify such batches (Section~\ref{sec:contam}); switching to the prior-only mode may need process information, for example a known tool change.
\item \textbf{Batch composition.} A batch should preferably not contain several images of the same part, for example under several illuminations, because a defect on that part then recurs in the batch.
Acquisition conditions should also be homogeneous where possible.
On sealed MVTec AD~2, one batch per lighting variant, which removes the other views of the same object from the references, scored higher than pooled variants (descriptive; Section~\ref{sec:abl}).
That comparison changes same-object references, illumination homogeneity and batch size at once, so it does not show which of them matters.
\item \textbf{Operating points.} The mutual map alone (one backbone pass per image), PriMuS-global (two) and PriMuS (eleven) trade time against pixel precision (Table~\ref{tab:c2}, Section~\ref{sec:cost}).
The fastest, the mutual map alone, covered defect regions as well as PriMuS on both Real-IAD views.
It had lower pixel AP than the prior there, however (Tables~\ref{tab:branches} and~\ref{tab:c2}), and fell below the prior in six Real-IAD categories.
Its image score would have to come from the detector head on the same pass, which we did not evaluate as an operating point.
\item \textbf{Low defect rates.} With 1 to 5\,\% defective parts, PriMuS-global is the better default: it matched or exceeded the tiled PriMuS in AU-PRO@0.05 in every low-share setting at about a fifth of the time (Section~\ref{sec:contam}); the tiles are likely to be worth their cost when defects are frequent or very small and pixel-accurate maps are needed.
\item \textbf{When to use the prior alone.} For accept/reject decisions only, single images, very small batches and batches with likely recurring defects.
\item \textbf{Validation.} PriMuS should be validated on a few labeled batches of the target line with the metric that matches the downstream decision.
\end{itemize}

\subsection{Evidence for the evaluation-practice problem in this study}\label{sec:evidence_practice}
The development of PriMuS produced two examples of the problem that motivated the protocol.
An earlier candidate method, a learned head on frozen DINOv2 features, was ahead of its strongest comparator by 0.069 in mean AU-PRO@0.05 on the development folds on which it had been designed.
In a locked confirmation on unused categories, it was behind the same comparator by 0.056 (95\,\% interval of the difference $[-0.1105, 0.0041]$), and the predeclared outcome was no confirmed advantage (Supplementary Section S6.5).
A retrospective leave-one-group-out selection on the DEV sets was 0.001 to 0.021 below the best configuration of each held-out group (Supplementary Table S22).
Both support evaluating a locked method once on unused data.

\subsection{Threats to validity}\label{sec:threats}
\paragraph{Internal validity} The comparison with the prior holds backbone, preprocessing, image score and evaluator fixed, so the gain can be attributed to the batch-level mechanism; recoveries reused committed predictions under identical hashes, the failed WinCLIP evaluation removes one descriptive baseline only, and the post hoc mutual-map analysis keeps its selection effect.

\paragraph{External validity} Two curated benchmarks with 38 categories (plus a second view of 30 of them) do not represent all inspection tasks; real lines have other cameras and illumination and a much lower defect rate than the sealed sets (65\,\% anomalous images on MVTec AD~2, 48\,\% on Real-IAD and 44\,\% on Real-IAD C2), which may favor mutual scoring, while recurring defects may be more frequent. %
The private test part of MVTec AD~2 would add a check independent of our own seal, and only one backbone and checkpoint were evaluated on the sealed sets.

\paragraph{Construct validity} AU-PRO@0.05 measures region coverage at low false-positive rates, not image-level detection or pixel precision; the per-lighting-variant analysis uses thresholds fixed from the full category, not separately calibrated systems.

\paragraph{Statistical conclusion validity} The fixed-map intervals exclude re-running variability and have unvalidated coverage (Section~\ref{sec:bootstrap}); Bonferroni covers only the two primary comparisons, Real-IAD C2 has its own single-set rule, and all other intervals are descriptive. DEV numbers of PriMuS are optimistic and describe sensitivity only.

\subsection{Limitations}\label{sec:limits}
Besides the threats above, the main limitations are:
\begin{itemize}
\item \textbf{Transductive setting.} The output depends on the batch; single images fall back to the prior.
\item \textbf{Recurring defects.} The method has no contamination-robust mechanism; the two variants we tested failed their predeclared criteria.
\item \textbf{Attribution.} On MVTec AD~2, much of the gain over other baselines comes from the tiled prior.
Most of the gain over the prior comes from the mutual map: all of it on both Real-IAD views, and on MVTec AD~2 57\,\% of it, with an interval that includes zero.
Whether the prior is needed on held-out data is not established.
The mutual map alone was evaluated post hoc on MVTec AD~2 and Real-IAD C1.
On Real-IAD C2, it was slightly ahead of PriMuS in AU-PRO@0.05, while the prior raised pixel AP.
With 1--5\,\% anomalous images on DEV, it was level with PriMuS in AU-PRO@0.05 (Section~\ref{sec:contam}).
The MuSc pipeline on RADIO features was run on DEV only.
\item \textbf{Checkpoint provenance.} Overlap of the training data of the released checkpoint, or of any backbone's pre-training data, with the sealed sets cannot be excluded.
\item \textbf{Selection on DEV.} All choices were made on the DEV sets with their test labels.
\item \textbf{Scope of the sealed comparison.} Four baselines were added only under a descriptive preregistration, AnomalyDINO-b could not run on MVTec AD~2 and AdaCLIP was not declared for Real-IAD C2 (Section~\ref{sec:extres}); APRIL-GAN was compared on DEV only, and Bayes-PFL~\cite{bayespfl} and RADIOlogy~\cite{radiology} were not evaluated here.
\item \textbf{Backbone and image-level scores.} Other backbones were tested on DEV only (Section~\ref{sec:backbones}). Image scores taken from the fused map (maximum, top-1\,\%, or their sum with the head score after standardization) changed the DEV macro image AUROC by $-0.010$ to $+0.008$, every interval including zero, so the head score was kept.
\item \textbf{Aspect ratio.} Square resizing (768 for tokens, 1024 and 2048 for the prior) compresses elongated parts such as sheet\_metal, so thin defects along the long side may fall below the token resolution.
\end{itemize}

\subsection{Future work}
Open directions follow from the limits above.
A fusion weight could adapt to the agreement of the two maps, fixed in advance and tested on held-out data.
An automatic switch to the prior under recurring defects is needed; graph-based filtering as in CoDeGraph~\cite{codegraph} is an untested candidate.
An image score from the fused map, and the causal variant (Section~\ref{sec:online}), need held-out validation.
The same single-use protocol could test other backbones for the mutual branch, the MuSc pipeline on RADIO features and new data with realistic defect rates.

\section{Conclusion}\label{sec:conclusion}
PriMuS adds transductive mutual scoring between the unlabeled images of a batch to the tiled high-resolution map of a released anomaly foundation model, on one shared backbone and without training any weights.
A preregistered, single-use evaluation met its primary criterion on both sealed benchmarks, and a preregistered replication on a second Real-IAD camera view met its single-set criterion (\RQ1).
The unlabeled batch thus added localization accuracy to a strong per-image model on data never used for the design.
PriMuS was descriptively above every evaluated zero-shot baseline on the sealed sets, and its lead combines the tiled prior with mutual scoring (\RQ2).
Post hoc and descriptive analyses attribute most of the gain over the prior to mutual scoring, and all of it on both Real-IAD views (\RQ2).
The prior added pixel precision on Real-IAD and limited losses in the categories where the batch misled.
On the DEV sets, the tokens of blocks 12 and 18 carried more of the cross-image signal than those of the last block, and the mutual branch did not require anomaly-specific adaptation of the backbone (\RQ2).
On the DEV sets, batches of about 32 images sufficed and the gain persisted at 1--5\,\% anomalous images, whereas recurring defects reduced it (\RQ3).
There, a global prior was a cheaper operating point and the better default for rare defects.
PriMuS is a usable option for defect maps of new products when batches are available; for single images, very small batches or likely recurring defects, the prior alone is safer.
Beyond the application, the results suggest that frozen foundation-model tokens, used transductively, carry localization evidence that a per-image anomaly head does not exploit.
The study also shows that a preregistered, single-use evaluation on sealed test sets is feasible in industrial anomaly detection and yields claims with an explicit scope.

\section*{CRediT authorship contribution statement}
\textbf{Nguyen Thanh Phong:} Conceptualization, Methodology, Software, Validation, Formal analysis, Investigation, Data curation, Writing -- original draft, Writing -- review \& editing, Visualization, Project administration.
\textbf{Tran An Ky:} Validation, Writing -- review \& editing.
\textbf{Vo Nguyen Quoc Bao:} Validation, Writing -- review \& editing.
\textbf{Ngo Hoang Tu:} Formal analysis, Methodology, Validation, Writing -- review \& editing.
\textbf{Tran Thien Thanh:} Validation, Writing -- review \& editing.
\textbf{Nguyen Thai Anh:} Formal analysis, Methodology, Conceptualization, Supervision, Writing -- review \& editing.

\section*{Declaration of competing interest}
The authors declare that they have no known competing financial interests or personal relationships that could have appeared to influence the work reported in this paper.

\section*{Funding}
This research did not receive any specific grant from funding agencies in the public, commercial, or not-for-profit sectors.

\bibliographystyle{elsarticle-num}
\section*{Declaration of generative AI and AI-assisted technologies in the manuscript preparation process}
During the preparation of this work the authors used Claude Opus 5.5 via Claude Code (Anthropic) and Codex with Sol 6.1 (OpenAI) to implement and debug experiment code, which the authors double-checked line by line, to run and monitor the experiments, and to edit the text.
After using these tools, the authors reviewed and edited the content as needed and take full responsibility for the content of the publication.

\bibliography{refs}
\end{document}


\pagestyle{supp}
\begin{frontmatter}
\title{Supplementary material for ``PriMuS: Transductive mutual scoring on foundation-model tokens improves a per-image anomaly detector for zero-shot industrial defect localization''}
\author[a,b]{Nguyen Thanh Phong}
\author[a,b]{Tran An Ky}
\author[a,b]{Vo Nguyen Quoc Bao}
\author[a,b]{Ngo Hoang Tu}
\author[c]{Tran Thien Thanh}
\author[a,b]{Nguyen Thai Anh\corref{cor1}}
\ead{anh.nt@vlu.edu.vn}
\cortext[cor1]{Corresponding author.}
\address[a]{Future Communications and Computer Science Lab, Institute for Advanced Interdisciplinary Research, Van Lang University, Ho Chi Minh City, Vietnam}
\address[b]{Faculty of Electrical Engineering and Computing, Van Lang School of Technology, Van Lang University, Ho Chi Minh City, Vietnam}
\address[c]{Institute of Information Technology and Electrical-Electronics Engineering, Ho Chi Minh City University of Transport, Ho Chi Minh City, 70000, Vietnam}
\end{frontmatter}

\section*{Overview}
This supplement accompanies the article on PriMuS (Prior and group-wise Mutual Scoring) and documents what the article summarizes.
The preregistered primary comparison of PriMuS with its prior $B$ was \DecOverall.
It was replicated on camera C2 of Real-IAD under a single-use replication preregistration, and four further baselines were added on the sealed sets under a baseline-extension preregistration.
Section~\ref{sec:impl} gives implementation details, Section~\ref{sec:prereg} the sealed protocol with its deviations and incidents, and Section~\ref{sec:eval} evaluation details.
Sections~\ref{sec:results} and \ref{sec:boot} report the per-category and bootstrap results on the sealed sets, together with the comparison of all methods on the development (DEV) sets.
Section~\ref{sec:history} documents the development history, including the negative results and the history disclosure of the main preregistration.
Sections~\ref{sec:followup} and \ref{sec:revision} report follow-up experiments on the DEV sets.
Sections~\ref{sec:c2supp} and \ref{sec:v6supp} document the replication on Real-IAD C2 and the four further baselines.

\section*{How to read this supplement}
\begin{itemize}
\item \textbf{Held-out evidence.} Only the sealed results are held-out evidence: Sections~\ref{sec:results} (except \ref{sec:devres_supp} and \ref{sec:m4alone_supp}), \ref{sec:boot}, \ref{sec:c2supp} and \ref{sec:v6supp}.
Section~\ref{sec:m4alone_supp} is a post hoc analysis of saved sealed maps.
\item \textbf{Development numbers.} Section~\ref{sec:devres_supp} and Sections~\ref{sec:history} to \ref{sec:revision} use the DEV sets, whose test labels were used to design PriMuS.
Their numbers are not held-out estimates.
\item \textbf{Intervals.} All intervals are fixed-map bootstrap intervals (Section~\ref{sec:unc}).
They do not cover a re-run of PriMuS on new batches.
\item \textbf{Cross-references.} Section and table numbers with the prefix S refer to this supplement.
Numbers without the prefix refer to the main text.
\item \textbf{Records.} Every table is generated from the stored run results, and preregistered text is summarized.
The preregistrations with their lock files, the verbatim history disclosure, the full incident log and the result files are available from the corresponding author on reasonable request.
\end{itemize}

\clearpage
\begingroup
\small
\tableofcontents
\listoftables
\endgroup

\section*{Abbreviations and symbols}
\addcontentsline{toc}{section}{Abbreviations and symbols}
\begingroup
\small
\paragraph*{Metrics and statistics}
\begin{description}[style=sameline,leftmargin=9em,labelwidth=8.5em,labelsep=0.5em,itemsep=0pt,parsep=0pt,topsep=2pt,font=\normalfont]
\item[AUROC] Area under the receiver operating characteristic (ROC) curve.
\item[I-AUROC, P-AUROC] Image-level and pixel-level AUROC.
\item[AP, P-AP] Average precision; pixel-level AP.
\item[AU-PRO@$\alpha$] Area under the per-region overlap (PRO) curve up to a false-positive rate (FPR) of $\alpha$, divided by $\alpha$.
\item[Fast AU-PRO] A fast approximation of AU-PRO@0.05, used in some development tables.
\item[Macro] Unweighted mean over the categories of a set.
\item[Points, pp] Hundredths of a metric (one point is 0.01).
\item[sd, std] Sample standard deviation.
\item[CI] Bootstrap interval.
\item[IQR] Interquartile range.
\item[GT] Ground truth.
\end{description}
\paragraph*{Data, runs and tables}
\begin{description}[style=sameline,leftmargin=9em,labelwidth=8.5em,labelsep=0.5em,itemsep=0pt,parsep=0pt,topsep=2pt,font=\normalfont]
\item[DEV] The development sets mvtec12, visa, mpdd and mvtec\_ad (not held out).
\item[mvtec12, mvtec\_ad] Twelve categories of MVTec AD, and its remaining three categories bottle, carpet and screw.
\item[visa, mpdd] The 12 categories of VisA and the 6 categories of MPDD.
\item[C1] The official single-view test split of Real-IAD, taken by camera C1.
\item[C2] Camera C2 of the official multi-view test split of Real-IAD.
\item[TEST\_pub] Public test split of MVTec AD~2.
\item[$N$/an.] Test images / anomalous images of a category.
\item[orig., 512] Metric at the original mask resolution; maps resized to a long side of 512 pixels.
\item[T, S, S+aux] Transductive; single image; single image with training on an auxiliary dataset.
\item[\textit{f.c.}, \textit{n.r.}, \textit{n.d.}] Failed closed (no metric reported); not run; not declared.
\item[s/img] Seconds per image.
\item[CPU, GPU] Central and graphics processing unit.
\item[VM] Virtual machine.
\item[RGB] Color image input.
\item[CRC-32] 32-bit cyclic redundancy check.
\item[SHA-256] Secure hash algorithm with a 256-bit digest.
\end{description}
\paragraph*{Methods and symbols}
\begin{description}[style=sameline,leftmargin=9em,labelwidth=8.5em,labelsep=0.5em,itemsep=0pt,parsep=0pt,topsep=2pt,font=\normalfont]
\item[$B$] Prior map: mean of a global pass at \HpPriorR{} pixels and \HpTiles$\times$\HpTiles{} tiles on a \HpCanvas-pixel canvas.
\item[$M^l$, $M_4$] Mutual map of block $l$; mean of the four standardized block maps.
\item[$z(\cdot)$] Batch standardization by median and IQR.
\item[$S$, $w$] Fused map $S=z(B)+w\,z(M_4)$; fusion weight ($w=\HpW$).
\item[$x$] Lowest fraction of the per-reference distances that is averaged ($x=\HpX$).
\item[$K$] Reference-pool size ($K=\HpK$).
\item[$n$, $b$] Batch size; target size of a sub-batch (Section~\ref{sec:batchsplit}).
\item[$r$] Size of the local token aggregation of MuSc ($r=1$: raw tokens).
\item[RADIO-768] Released detector at its default input size of 768 pixels.
\item[r1024] Global prior pass at 1024 pixels.
\item[AnomalyDINO-b] Batched AnomalyDINO.
\item[PriMuS-var] PriMuS with one batch per lighting variant.
\item[PriMuS-global] PriMuS with the r1024 global pass as its prior instead of $B$.
\end{description}
\endgroup
\clearpage

\section{Implementation details}\label{sec:impl}
\subsection{Method and comparators}
PriMuS fuses two signals computed with one released AnomalyVFM-RADIO model~\cite{anomalyvfm}.
The model is RADIOv2.5-L~\cite{radio} (ViT-L/16, \HpNBlocks{} blocks, token dimension \HpC{}), fine-tuned with DoRA~\cite{dora} of rank 64.
PriMuS trains no weights, but it is not a lightweight system.
It runs one backbone eleven times per image: one global pass and \HpTiles$\times$\HpTiles{} tiles for the prior $B$, and one token pass at \HpTokRes{} pixels.
The cross-image matching step comes on top.
Figs.~1 and 2 of the main text show the pipeline on real development data, the tensor shapes, the normalization and the fusion.

The sealed test sets are MVTec AD~2~\cite{mvtecad2} and Real-IAD~\cite{realiad}.
The development (DEV) sets are drawn from MVTec AD~\cite{mvtecad}, VisA~\cite{visa} and MPDD~\cite{mpdd}.
The comparators on the sealed sets are the prior alone ($B$), the released model at a single resolution of 768 pixels (RADIO-768), MuSc~\cite{musc}, MuSc-V2~\cite{muscv2}, AnomalyCLIP~\cite{anomalyclip} and WinCLIP~\cite{winclip}.
On the DEV sets, AnomalyDINO-b (batched AnomalyDINO~\cite{anomalydino}), APRIL-GAN~\cite{aprilgan}, AdaCLIP~\cite{adaclip}, VCP-CLIP~\cite{vcpclip} and AA-CLIP~\cite{aaclip} are added.
No checkpoint of AA-CLIP was released, so its adapters were trained by us with the official code.

The prior branch, the mutual-scoring branch, the fusion with the order of its standardization steps and all hyper-parameters are given in Section~3, Algorithm~1 and Table~3 of the main text.
The seeded reference pool is drawn without replacement from a random generator seeded with (0, CRC-32 of the batch name, query index).
The batch name is the category for PriMuS and category/variant for PriMuS-var, and the query index is the position of the image in the manifest order.

\subsection{GPU memory gate and CPU-token path}
The sealed prediction step uses 8 CPU threads and caps the process at 5/24 of the GPU memory.
The normalized tokens of a depth stay on the GPU only if they need at most 1.5\,GB and the free GPU memory exceeds their size by 3\,GB.
Otherwise, reference chunks of 32 images are moved to the GPU for each query (CPU-token path).
Real-IAD categories (2.6--3.6\,GB per depth) always take the CPU-token path.
Both paths perform the same arithmetic, so the choice affects the run time, not the predicted maps.
Table~\ref{tab:cost} gives the costs measured before the lock.
\begin{table}[!htbp]
\centering
\caption[Cost of PriMuS measured on DEV data before the lock]{\textbf{Cost of PriMuS measured on DEV data before the lock.} One NVIDIA L4; planning figures from the cost section of the main preregistration. The realized costs of the sealed runs are in Table~14 of the main text.}\label{tab:cost}
\footnotesize
\begin{tabular}{@{}lr@{}}
\toprule
Quantity & Value \\
\midrule
Pass 1: prior, token forward pass and image loading (s/img) & 1.46 \\
Mutual step, CPU-token path as in the sealed runs (s/img) & 0.63 \\
Mutual step, GPU-resident tokens, small batch (s/img) & 0.11 \\
Host RAM peak, largest batch (GB) & 24 \\
Planned PriMuS inference, Real-IAD (h) & 11.5 \\
Planned PriMuS inference, MVTec AD~2 (h) & 0.5--0.65 \\
Planned $B$ alone, Real-IAD (h) & 7.6 \\
\bottomrule
\end{tabular}
\end{table}

\subsection{Software and hardware}
Table~\ref{tab:env} lists the frozen software and hardware environment of the sealed runs, taken from the lock file and the run identities.
\begin{table}[!htbp]
\centering
\caption[Frozen software and hardware environment of the sealed runs]{\textbf{Frozen software and hardware environment of the sealed runs.} Taken from the lock file and the run identities.}\label{tab:env}
\footnotesize
\begin{tabular}{@{}>{\raggedright\arraybackslash}p{0.30\linewidth}>{\raggedright\arraybackslash}p{0.66\linewidth}@{}}
\toprule
Item & Value \\
\midrule
Machine & Cloud virtual machine with one L4 GPU (12 virtual CPUs, 52 GB of RAM) \\
GPU & NVIDIA L4, 23034 MB \\
OS / kernel & Ubuntu 24.04.4 LTS / 6.6.159+ \\
Python & 3.12.3 \\
PyTorch / torchvision & 2.14.1+cu130 / 0.29.1+cu130 \\
CUDA / cuDNN & 13.0 / 92400 \\
NVIDIA driver (enforced branch) & 580.82.07 (580) \\
NumPy / Pillow / SciPy & 2.5.4 / 13.0.0 / 1.18.1 \\
Pinned packages & 78 (all with wheel hashes) \\
Package-list SHA-256 & \texttt{d4e04f042627a2f891026314402edc99148daae6e84f69aebcb5c915f39f0834} \\
Enforced at every run start & Python, PyTorch, torchvision, CUDA, cuDNN, GPU model and memory, driver branch, package-list SHA-256 \\
Determinism & seed=0, cudnn\_benchmark=False, cudnn\_deterministic=True, tf32\_matmul=False, tf32\_cudnn=False, matmul\_precision=highest \\
Code SHA-256 (run identity) & \texttt{26f10dfe34decd183494d2b5fdafe2a2cd201d05e1792014957e4103b402db6e} \\
Environment SHA-256 (run identity) & \texttt{566e6790055c1354fe9894e1835f6b9ea5a982b32ea615d921015df56f9bd3e6} \\
Files hashed by the lock & 199 \\
AnomalyVFM commit & \texttt{4da96b493a0b12e4e380fa5bf6573c126342855c} \\
AnomalyCLIP commit & \texttt{3911738c0867544f545a076ad78f3f11d9ecbfdf} \\
anomalib commit & \texttt{1684b8ab316d098beb997e4f2d340262b4c21566} \\
MuSc commit & \texttt{b76b93da8bd3096a99964a96ae29d46f197a0651} \\
MuSc-V2 commit & \texttt{b5e911dbc089bfa82cd30cf0af1888dac8a6438e} \\
\bottomrule
\end{tabular}
\end{table}

\section{Preregistration and sealed protocol}\label{sec:prereg}
\subsection{Lock}
The lock record of the main preregistration stores the hashes of \LockFiles{} files, the enforced environment and the byte inventory of both sealed sets.
\begin{itemize}
\item Preregistration SHA-256: {\footnotesize\texttt{\PreregSha}}
\item Lock SHA-256: {\footnotesize\texttt{\LockSha}}
\end{itemize}
The preregistration hash stored in the lock \LockMatchesPrereg{} the file.
The setting is transductive: PriMuS scores each image relative to the other unlabeled images of its batch.
Single-image deployment is not covered.
The single-image fallback is the prior $B$, which is reported as a method of its own.

\subsection{Sealed sets and their handling}
Table~\ref{tab:sealedsets} describes the two sealed sets.
No sealed image or mask was decoded or viewed before the lock.
Before a method is run on a sealed set, the runner re-hashes the extracted files and refuses to run on any difference from the inventory stored in the lock.
The inventory was computed before the lock from the raw file bytes, without decoding any image (disclosure item H21 in Section~\ref{sec:disclosure}).
\begin{table}[!htbp]
\centering
\caption[Sealed sets]{\textbf{Sealed sets.} Image counts come from the metrics files of the completed runs. The byte inventory (files, size, content hash) is the one stored in the lock. Files: images and masks of the manifest.}\label{tab:sealedsets}
\footnotesize
\begin{tabular}{@{}>{\raggedright\arraybackslash}p{0.25\linewidth}>{\raggedright\arraybackslash}p{0.34\linewidth}>{\raggedright\arraybackslash}p{0.34\linewidth}@{}}
\toprule
 & MVTec AD~2 & Real-IAD \\
\midrule
Split & TEST\_pub, all lighting variants (regular, overexposed, underexposed, shift\_1 to shift\_4) & Official single-view C1 test split, images of the official 1024-pixel release \\
Categories & 8 & 30 \\
Images & 1084 & 19802 \\
Anomalous images & 705 (65\,\%) & 9415 (48\,\%) \\
Images per category & 80--162 & 543--759 \\
Files & 1789 & 29217 \\
Size (GiB) & 4.09 & 7.46 \\
Content SHA-256 (prefix) & \texttt{2fda3022f55d56f2\ldots} & \texttt{4e33f5f11d87a9e9\ldots} \\
\bottomrule
\end{tabular}
\end{table}

\subsection{Harness integrity}
Each (method, dataset) pair can be started only once.
After a crash, a run may only be continued through the recovery path with identical code and environment, and a completed run can never be started again.
Before the sealed runs, the run guards were exercised on development data: every method was deliberately interrupted and restarted on a second machine built from the same recipe.
The test checked \RefusalSteps{} expected exit statuses.
The comparison across the two machines covers \CrossVmMethods{} methods and found every stored array \CrossVmOk, and the guard self-test passed \GuardOk{} of its \GuardCases{} cases.
The outputs of the interrupted and recovered runs were bit-identical to those of the uninterrupted runs.

\subsection{Deviations and incidents}\label{sec:deviations}
The append-only incident log has \NIncidents{} entries.
Table~\ref{tab:incidents} keeps the six that affected a result, the start order or the interpretation; the full log is available from the corresponding author on reasonable request.
\begin{itemize}
\item \textbf{Failed closed: \FailClosed.} All 8 categories were predicted and their maps committed.
The locked evaluator then stopped while computing a \emph{secondary} metric: AU-PRO on a per-lighting-variant subset of the first category did not reach an FPR of 0.05.
By the fail-closed rule (Section~4.3 of the main text), no metric is reported for the whole run.
The run was neither retried nor recovered and is shown as \fc\ in all tables.
WinCLIP is a descriptive baseline and is not part of the primary decision.
\CrashNote
\item \textbf{Overlap and start order.} On Real-IAD some runs started while the previous one was still being evaluated, so their inference times were measured under CPU contention.
MuSc-V2 started before MuSc.
Each pair still has exactly one start (Table~\ref{tab:incidents}).
\end{itemize}
\begin{table}[!htbp]
\centering
\caption[Incidents of the sealed run]{\textbf{Incidents of the sealed run that affected a result, the start order or the interpretation.} Six of the 24 entries of the append-only incident log. The remaining entries are transport or setup events without effect on any prediction: a failed clone, stalled uploads, and archives refused by the integrity check before anything was extracted. The full log, with infrastructure identifiers neutralized, is available on request.}\label{tab:incidents}
\footnotesize
\begin{tabular}{@{}>{\raggedright\arraybackslash}p{0.55\linewidth}>{\raggedright\arraybackslash}p{0.41\linewidth}@{}}
\toprule
Incident & Effect on the results \\
\midrule
WinCLIP on MVTec AD~2: the locked evaluator raised the fail-closed error (threshold grid does not reach FPR 0.05 for a per-variant subset) & No metric is reported for the whole run, including threshold-free metrics (fail-closed rule); not retried, not recovered; descriptive baseline only. \\\addlinespace
MVTec AD~2: two pairs that had not started (B, RADIO-768) were moved to the other VM & Start times changed; each pair still had exactly one start; all MVTec AD~2 pairs ran before Real-IAD. \\\addlinespace
Real-IAD: the locked evaluator is slow; the next pair could start while the previous one only evaluated, and long jobs moved to fresh VMs built by the same frozen recipe & Inference times of overlapped runs were measured under CPU contention (cost figures are indicative). \\\addlinespace
PriMuS on Real-IAD: all categories predicted and committed, then the process was killed by the out-of-memory killer during the locked evaluation & Continued through the preregistered recovery path (attempt 2) on a fresh VM under identical code and environment hashes; no prediction recomputed with other code. \\\addlinespace
Overlap stopped: from then on one task at a time per VM & The PriMuS recovery and the runs started afterwards (WinCLIP, MuSc-V2, MuSc on Real-IAD) ran one task at a time per VM; AnomalyCLIP ran alone on its VM. \\\addlinespace
Real-IAD start order: MuSc-V2 started before MuSc (declared: MuSc before MuSc-V2), resource-driven; MuSc-V2 ran on a separate VM built from the same frozen recipe, with identical code and environment hashes & Each pair still has exactly one start; realized order: PriMuS, B, RADIO-768, AnomalyCLIP, WinCLIP, MuSc-V2, MuSc. \\
\bottomrule
\end{tabular}
\end{table}
\WinclipPosthoc

\section{Evaluation details}\label{sec:eval}\label{sec:unc}
The metrics, the paired cluster bootstrap (\BootReps{} replicates, seed \BootSeed) with its fixed-map estimand and the decision rule are defined in Sections~4.3 to 4.5 of the main text.
Ground-truth regions are 8-connected.
On MVTec AD~2, one resampling unit is a physical object with its 4 to 7 lighting variants.
The reported intervals come from the final bootstrap of each set with all declared methods that have a result.\BootInterim{}
The multi-seed analysis (Section~\ref{sec:seed}) varies only the reference-pool seed.
The batch-composition experiment (Section~\ref{sec:batchsplit}) re-runs the locked implementation on random disjoint sub-batches of the DEV categories.
Neither is a held-out estimate or a coverage check of the sealed intervals.

\section{Full results}\label{sec:results}
\subsection{Sealed MVTec AD~2}
On MVTec AD~2 the macro AU-PRO@0.05 is \ResMvPgms{} for PriMuS and \ResMvB{} for the prior alone.
The observed paired difference PriMuS $-$ $B$ is \DiffMv{} (95\,\% interval \DiffCiMv, Bonferroni 97.5\,\% interval \DiffBonfMv), so \DecMv.
These are fixed-map intervals (Section~\ref{sec:unc}).
PriMuS is below $B$ in \BelowMv.
The transductive baselines reach \ResMvMusc{} (MuSc) and \ResMvMuscv{} (MuSc-V2); from the final bootstrap, \TransCompMv.
The category macros of all methods are in Table~6 of the main text, and Tables~\ref{tab:mv_percat} and \ref{tab:mv_percat_other} give the per-category values.
The image AUROC of PriMuS equals that of $B$ by construction, because both use the same head score.

\begin{table}[!htbp]
\centering
\caption[Sealed MVTec AD~2: per-category AU-PRO@0.05]{\textbf{Sealed MVTec AD~2: per-category AU-PRO@0.05 at original resolution.} \fc: failed closed, no metric reported (Section~\ref{sec:deviations}).}\label{tab:mv_percat}
\footnotesize
\setlength{\tabcolsep}{4pt}
\begin{tabular}{@{}lrrrrrrrrr@{}}
\toprule
Method & can & fabric & fruit\_jelly & rice & sheet\_metal & vial & wallplugs & walnuts & \textbf{Macro} \\
\midrule
\textbf{PriMuS} & 0.214 & 0.467 & 0.326 & 0.699 & 0.390 & 0.666 & 0.584 & 0.654 & 0.500 \\
PriMuS-var & 0.225 & 0.474 & 0.325 & 0.745 & 0.403 & 0.701 & 0.603 & 0.655 & 0.516 \\
$B$ (prior) & 0.213 & 0.337 & 0.233 & 0.666 & 0.332 & 0.548 & 0.502 & 0.543 & 0.422 \\
RADIO-768 & 0.230 & 0.120 & 0.109 & 0.460 & 0.149 & 0.484 & 0.136 & 0.375 & 0.258 \\
MuSc & 0.076 & 0.198 & 0.368 & 0.443 & 0.080 & 0.614 & 0.176 & 0.389 & 0.293 \\
MuSc-V2 & 0.053 & 0.139 & 0.411 & 0.282 & 0.105 & 0.676 & 0.117 & 0.489 & 0.284 \\
AnomalyCLIP & 0.032 & 0.174 & 0.401 & 0.359 & 0.141 & 0.427 & 0.131 & 0.411 & 0.259 \\
WinCLIP & \fc & \fc & \fc & \fc & \fc & \fc & \fc & \fc & \fc \\
\midrule
$N$ / anomalous & 162/90 & 156/90 & 80/60 & 132/90 & 114/90 & 140/105 & 150/90 & 150/90 & 1084 \\
\bottomrule
\end{tabular}
\end{table}
\begin{table}[!htbp]
\centering
\caption[Sealed MVTec AD~2: per-category secondary metrics]{\textbf{Sealed MVTec AD~2: per-category secondary metrics.} Maps at long side 512. P-AP values below 0.001 are written in scientific notation. The P-AP of can lies between $10^{-5}$ and $10^{-3}$ for every method because its defects are tiny (few anomalous pixels), so it carries almost no weight in a comparison. \fc: failed closed, no metric reported (Section~\ref{sec:deviations}).}\label{tab:mv_percat_other}
\footnotesize
\setlength{\tabcolsep}{4pt}
\begin{tabular}{@{}lrrrrrrrrr@{}}
\toprule
Method & can & fabric & fruit\_jelly & rice & sheet\_metal & vial & wallplugs & walnuts & \textbf{Macro} \\
\midrule
\multicolumn{10}{@{}l}{\textit{AU-PRO@0.05 (512)}} \\
\textbf{PriMuS} & 0.246 & 0.554 & 0.264 & 0.705 & 0.425 & 0.667 & 0.584 & 0.433 & 0.485 \\
PriMuS-var & 0.251 & 0.564 & 0.256 & 0.748 & 0.444 & 0.700 & 0.603 & 0.437 & 0.500 \\
$B$ (prior) & 0.184 & 0.521 & 0.110 & 0.669 & 0.362 & 0.552 & 0.502 & 0.360 & 0.408 \\
RADIO-768 & 0.197 & 0.128 & 0.044 & 0.466 & 0.209 & 0.484 & 0.136 & 0.228 & 0.237 \\
MuSc & 0.081 & 0.152 & 0.273 & 0.492 & 0.061 & 0.618 & 0.177 & 0.248 & 0.263 \\
MuSc-V2 & 0.103 & 0.147 & 0.329 & 0.299 & 0.058 & 0.671 & 0.117 & 0.318 & 0.255 \\
AnomalyCLIP & 0.038 & 0.152 & 0.416 & 0.407 & 0.156 & 0.421 & 0.132 & 0.252 & 0.247 \\
WinCLIP & \fc & \fc & \fc & \fc & \fc & \fc & \fc & \fc & \fc \\
\midrule
\multicolumn{10}{@{}l}{\textit{AU-PRO@0.30 (512)}} \\
\textbf{PriMuS} & 0.534 & 0.730 & 0.688 & 0.823 & 0.639 & 0.912 & 0.795 & 0.681 & 0.725 \\
PriMuS-var & 0.544 & 0.730 & 0.688 & 0.850 & 0.655 & 0.920 & 0.810 & 0.694 & 0.737 \\
$B$ (prior) & 0.513 & 0.704 & 0.619 & 0.815 & 0.609 & 0.847 & 0.721 & 0.618 & 0.681 \\
RADIO-768 & 0.462 & 0.319 & 0.513 & 0.620 & 0.387 & 0.815 & 0.403 & 0.525 & 0.506 \\
MuSc & 0.444 & 0.360 & 0.621 & 0.614 & 0.231 & 0.910 & 0.473 & 0.608 & 0.533 \\
MuSc-V2 & 0.263 & 0.373 & 0.632 & 0.584 & 0.206 & 0.917 & 0.405 & 0.627 & 0.501 \\
AnomalyCLIP & 0.310 & 0.298 & 0.610 & 0.602 & 0.298 & 0.729 & 0.394 & 0.500 & 0.468 \\
WinCLIP & \fc & \fc & \fc & \fc & \fc & \fc & \fc & \fc & \fc \\
\midrule
\multicolumn{10}{@{}l}{\textit{I-AUROC}} \\
\textbf{PriMuS} & 0.649 & 0.443 & 0.514 & 0.878 & 0.916 & 0.730 & 0.524 & 0.874 & 0.691 \\
PriMuS-var & 0.649 & 0.443 & 0.514 & 0.878 & 0.916 & 0.730 & 0.524 & 0.874 & 0.691 \\
$B$ (prior) & 0.649 & 0.443 & 0.514 & 0.878 & 0.916 & 0.730 & 0.524 & 0.874 & 0.691 \\
RADIO-768 & 0.662 & 0.399 & 0.551 & 0.858 & 0.858 & 0.741 & 0.488 & 0.857 & 0.677 \\
MuSc & 0.542 & 0.385 & 0.710 & 0.759 & 0.665 & 0.878 & 0.417 & 0.692 & 0.631 \\
MuSc-V2 & 0.493 & 0.593 & 0.800 & 0.621 & 0.696 & 0.736 & 0.407 & 0.855 & 0.650 \\
AnomalyCLIP & 0.553 & 0.750 & 0.675 & 0.733 & 0.557 & 0.575 & 0.384 & 0.419 & 0.581 \\
WinCLIP & \fc & \fc & \fc & \fc & \fc & \fc & \fc & \fc & \fc \\
\midrule
\multicolumn{10}{@{}l}{\textit{P-AUROC (512)}} \\
\textbf{PriMuS} & 0.880 & 0.903 & 0.924 & 0.978 & 0.886 & 0.929 & 0.924 & 0.958 & 0.923 \\
PriMuS-var & 0.886 & 0.905 & 0.925 & 0.982 & 0.877 & 0.931 & 0.924 & 0.959 & 0.924 \\
$B$ (prior) & 0.864 & 0.805 & 0.866 & 0.968 & 0.798 & 0.863 & 0.874 & 0.935 & 0.872 \\
RADIO-768 & 0.828 & 0.960 & 0.873 & 0.913 & 0.803 & 0.875 & 0.816 & 0.922 & 0.874 \\
MuSc & 0.856 & 0.793 & 0.946 & 0.919 & 0.776 & 0.944 & 0.847 & 0.945 & 0.878 \\
MuSc-V2 & 0.736 & 0.732 & 0.940 & 0.877 & 0.859 & 0.941 & 0.808 & 0.956 & 0.856 \\
AnomalyCLIP & 0.637 & 0.723 & 0.849 & 0.887 & 0.736 & 0.886 & 0.831 & 0.904 & 0.807 \\
WinCLIP & \fc & \fc & \fc & \fc & \fc & \fc & \fc & \fc & \fc \\
\midrule
\multicolumn{10}{@{}l}{\textit{P-AP (512)}} \\
\textbf{PriMuS} & $3.49\times10^{-4}$ & 0.174 & 0.199 & 0.676 & 0.208 & 0.282 & 0.097 & 0.584 & 0.277 \\
PriMuS-var & $3.79\times10^{-4}$ & 0.181 & 0.202 & 0.692 & 0.212 & 0.290 & 0.115 & 0.590 & 0.285 \\
$B$ (prior) & $2.75\times10^{-4}$ & 0.025 & 0.177 & 0.583 & 0.127 & 0.231 & 0.015 & 0.391 & 0.194 \\
RADIO-768 & $2.28\times10^{-4}$ & 0.099 & 0.121 & 0.265 & 0.052 & 0.202 & 0.007 & 0.415 & 0.145 \\
MuSc & $1.80\times10^{-4}$ & 0.088 & 0.358 & 0.311 & 0.172 & 0.282 & 0.012 & 0.563 & 0.223 \\
MuSc-V2 & $9.65\times10^{-5}$ & 0.049 & 0.350 & 0.128 & 0.236 & 0.321 & 0.006 & 0.592 & 0.210 \\
AnomalyCLIP & $9.11\times10^{-5}$ & 0.020 & 0.084 & 0.171 & 0.081 & 0.146 & 0.010 & 0.295 & 0.101 \\
WinCLIP & \fc & \fc & \fc & \fc & \fc & \fc & \fc & \fc & \fc \\
\bottomrule
\end{tabular}
\end{table}

\subsection{Sealed Real-IAD}
On Real-IAD the macro AU-PRO@0.05 is \ResRiPgms{} for PriMuS and \ResRiB{} for the prior alone.
The observed paired difference PriMuS $-$ $B$ is \DiffRi{} (95\,\% interval \DiffCiRi, Bonferroni 97.5\,\% interval \DiffBonfRi), so \DecRi.
PriMuS is below $B$ in \BelowRi.
The transductive baselines reach \ResRiMusc{} (MuSc) and \ResRiMuscv{} (MuSc-V2); from the final bootstrap, \TransCompRi.
\BootBMuscRi{}
Tables~\ref{tab:ri_percat} and \ref{tab:ri_percat_pap} give the per-category values.
The image AUROC of PriMuS again equals that of $B$.
\begin{table}[!htbp]
\centering
\caption[Sealed Real-IAD: per-category AU-PRO@0.05]{\textbf{Sealed Real-IAD: per-category AU-PRO@0.05 at original resolution.} $N$/an.: test images / anomalous images of the category.}\label{tab:ri_percat}
\footnotesize
\setlength{\tabcolsep}{5pt}
\begin{tabular}{@{}llrrrrrrr@{}}
\toprule
Category & $N$/an. & \textbf{PriMuS} & $B$ (prior) & RADIO-768 & MuSc & MuSc-V2 & AnomalyCLIP & WinCLIP \\
\midrule
audiojack & 611/213 & 0.904 & 0.778 & 0.629 & 0.754 & 0.777 & 0.613 & 0.056 \\
bottle\_cap & 633/264 & 0.894 & 0.775 & 0.567 & 0.863 & 0.786 & 0.593 & 0.250 \\
button\_battery & 708/417 & 0.788 & 0.682 & 0.554 & 0.644 & 0.723 & 0.627 & 0.200 \\
end\_cap & 713/424 & 0.889 & 0.748 & 0.628 & 0.727 & 0.697 & 0.395 & 0.065 \\
eraser & 624/235 & 0.962 & 0.935 & 0.801 & 0.910 & 0.855 & 0.827 & 0.473 \\
fire\_hood & 587/169 & 0.957 & 0.946 & 0.878 & 0.853 & 0.795 & 0.909 & 0.436 \\
mint & 755/450 & 0.748 & 0.550 & 0.381 & 0.445 & 0.514 & 0.662 & 0.150 \\
mounts & 625/240 & 0.978 & 0.970 & 0.912 & 0.946 & 0.908 & 0.894 & 0.325 \\
pcb & 723/445 & 0.913 & 0.697 & 0.504 & 0.866 & 0.846 & 0.342 & 0.088 \\
phone\_battery & 650/301 & 0.967 & 0.829 & 0.698 & 0.888 & 0.851 & 0.841 & 0.233 \\
plastic\_nut & 560/118 & 0.968 & 0.811 & 0.713 & 0.874 & 0.789 & 0.542 & 0.312 \\
plastic\_plug & 630/262 & 0.971 & 0.923 & 0.699 & 0.889 & 0.921 & 0.920 & 0.411 \\
porcelain\_doll & 598/196 & 0.979 & 0.927 & 0.726 & 0.938 & 0.887 & 0.948 & 0.377 \\
regulator & 543/66 & 0.966 & 0.906 & 0.628 & 0.691 & 0.505 & 0.590 & 0.152 \\
rolled\_strip\_base & 759/509 & 0.981 & 0.956 & 0.903 & 0.952 & 0.960 & 0.913 & 0.257 \\
sim\_card\_set & 701/396 & 0.972 & 0.960 & 0.814 & 0.901 & 0.902 & 0.907 & 0.399 \\
switch & 743/477 & 0.789 & 0.505 & 0.321 & 0.836 & 0.805 & 0.503 & 0.223 \\
tape & 622/225 & 0.990 & 0.982 & 0.935 & 0.975 & 0.971 & 0.946 & 0.487 \\
terminalblock & 701/393 & 0.959 & 0.874 & 0.805 & 0.914 & 0.954 & 0.842 & 0.210 \\
toothbrush & 728/456 & 0.874 & 0.795 & 0.698 & 0.759 & 0.698 & 0.536 & 0.397 \\
toy & 754/504 & 0.686 & 0.592 & 0.414 & 0.595 & 0.670 & 0.445 & 0.146 \\
toy\_brick & 631/261 & 0.789 & 0.798 & 0.612 & 0.606 & 0.561 & 0.750 & 0.252 \\
transistor1 & 734/469 & 0.793 & 0.720 & 0.520 & 0.573 & 0.646 & 0.400 & 0.201 \\
u\_block & 562/126 & 0.986 & 0.964 & 0.787 & 0.945 & 0.878 & 0.874 & 0.386 \\
usb & 656/303 & 0.946 & 0.632 & 0.547 & 0.946 & 0.926 & 0.767 & 0.188 \\
usb\_adaptor & 641/280 & 0.954 & 0.714 & 0.424 & 0.806 & 0.701 & 0.576 & 0.139 \\
vcpill & 606/208 & 0.880 & 0.890 & 0.805 & 0.798 & 0.764 & 0.659 & 0.430 \\
wooden\_beads & 696/392 & 0.703 & 0.549 & 0.329 & 0.681 & 0.654 & 0.705 & 0.274 \\
woodstick & 558/116 & 0.961 & 0.963 & 0.870 & 0.752 & 0.745 & 0.821 & 0.343 \\
zipper & 750/500 & 0.921 & 0.836 & 0.814 & 0.822 & 0.897 & 0.583 & 0.560 \\
\midrule
\textbf{Macro} & 19802 & 0.902 & 0.807 & 0.664 & 0.805 & 0.786 & 0.698 & 0.281 \\
\bottomrule
\end{tabular}
\end{table}
\begin{table}[!htbp]
\centering
\caption[Sealed Real-IAD: per-category pixel AP]{\textbf{Sealed Real-IAD: per-category pixel AP at long side 512.} $N$/an.: test images / anomalous images of the category.}\label{tab:ri_percat_pap}
\footnotesize
\setlength{\tabcolsep}{5pt}
\begin{tabular}{@{}llrrrrrrr@{}}
\toprule
Category & $N$/an. & \textbf{PriMuS} & $B$ (prior) & RADIO-768 & MuSc & MuSc-V2 & AnomalyCLIP & WinCLIP \\
\midrule
audiojack & 611/213 & 0.524 & 0.337 & 0.303 & 0.434 & 0.564 & 0.161 & 0.003 \\
bottle\_cap & 633/264 & 0.401 & 0.358 & 0.192 & 0.279 & 0.282 & 0.242 & 0.019 \\
button\_battery & 708/417 & 0.507 & 0.414 & 0.470 & 0.728 & 0.670 & 0.551 & 0.123 \\
end\_cap & 713/424 & 0.286 & 0.230 & 0.121 & 0.082 & 0.095 & 0.033 & 0.002 \\
eraser & 624/235 & 0.686 & 0.670 & 0.451 & 0.423 & 0.492 & 0.344 & 0.079 \\
fire\_hood & 587/169 & 0.461 & 0.443 & 0.337 & 0.361 & 0.410 & 0.304 & 0.111 \\
mint & 755/450 & 0.576 & 0.523 & 0.469 & 0.343 & 0.388 & 0.290 & 0.055 \\
mounts & 625/240 & 0.717 & 0.743 & 0.611 & 0.519 & 0.521 & 0.487 & 0.070 \\
pcb & 723/445 & 0.558 & 0.371 & 0.212 & 0.545 & 0.546 & 0.057 & 0.004 \\
phone\_battery & 650/301 & 0.793 & 0.702 & 0.573 & 0.562 & 0.531 & 0.448 & 0.024 \\
plastic\_nut & 560/118 & 0.577 & 0.573 & 0.379 & 0.320 & 0.349 & 0.233 & 0.021 \\
plastic\_plug & 630/262 & 0.461 & 0.393 & 0.175 & 0.302 & 0.351 & 0.286 & 0.024 \\
porcelain\_doll & 598/196 & 0.527 & 0.506 & 0.300 & 0.325 & 0.275 & 0.382 & 0.025 \\
regulator & 543/66 & 0.558 & 0.480 & 0.264 & 0.165 & 0.053 & 0.472 & 0.002 \\
rolled\_strip\_base & 759/509 & 0.649 & 0.633 & 0.405 & 0.398 & 0.558 & 0.454 & 0.009 \\
sim\_card\_set & 701/396 & 0.821 & 0.798 & 0.653 & 0.651 & 0.666 & 0.513 & 0.092 \\
switch & 743/477 & 0.308 & 0.144 & 0.148 & 0.536 & 0.538 & 0.133 & 0.023 \\
tape & 622/225 & 0.674 & 0.639 & 0.476 & 0.505 & 0.416 & 0.502 & 0.078 \\
terminalblock & 701/393 & 0.609 & 0.536 & 0.378 & 0.493 & 0.551 & 0.420 & 0.022 \\
toothbrush & 728/456 & 0.365 & 0.260 & 0.252 & 0.489 & 0.477 & 0.144 & 0.035 \\
toy & 754/504 & 0.205 & 0.165 & 0.068 & 0.117 & 0.160 & 0.105 & 0.003 \\
toy\_brick & 631/261 & 0.518 & 0.513 & 0.360 & 0.405 & 0.358 & 0.286 & 0.051 \\
transistor1 & 734/469 & 0.384 & 0.323 & 0.222 & 0.225 & 0.285 & 0.145 & 0.094 \\
u\_block & 562/126 & 0.689 & 0.639 & 0.435 & 0.418 & 0.373 & 0.448 & 0.021 \\
usb & 656/303 & 0.538 & 0.340 & 0.325 & 0.482 & 0.527 & 0.247 & 0.012 \\
usb\_adaptor & 641/280 & 0.393 & 0.337 & 0.215 & 0.250 & 0.238 & 0.137 & 0.022 \\
vcpill & 606/208 & 0.728 & 0.695 & 0.738 & 0.725 & 0.727 & 0.473 & 0.212 \\
wooden\_beads & 696/392 & 0.429 & 0.347 & 0.266 & 0.427 & 0.483 & 0.314 & 0.028 \\
woodstick & 558/116 & 0.754 & 0.739 & 0.620 & 0.553 & 0.532 & 0.326 & 0.131 \\
zipper & 750/500 & 0.440 & 0.277 & 0.246 & 0.407 & 0.605 & 0.149 & 0.149 \\
\midrule
\textbf{Macro} & 19802 & 0.538 & 0.471 & 0.355 & 0.416 & 0.434 & 0.303 & 0.052 \\
\bottomrule
\end{tabular}
\end{table}

\subsection{Development sets: all methods}\label{sec:devres_supp}
Tables~\ref{tab:dev_aupro05} to \ref{tab:dev_percat} compare all methods on the four DEV sets.
Every method is scored on the same manifests with the same evaluator, on maps resized to a long side of 512 pixels.
Each baseline runs its official code with default settings and released weights where available (Section~\ref{sec:impl}), and the learned baselines follow the cross-dataset protocol of their official code.
PriMuS was designed on these sets with their test labels and the baselines were not, so the comparison is descriptive.
It also mixes transductive and single-image settings (Section~5.2 of the main text).
The row PriMuS (locked) is the locked implementation (pool of $K=\HpK$ references, pool seed 0, full category batch).
It is the seed-0 run of the multi-seed analysis and the same run as the locked rows of the follow-up tables.
The development prototype, which uses all other images of the category as references, gave slightly different values (Table~\ref{tab:h_depth}).
\begin{table}[!htbp]
\centering
\caption[DEV sets: category-macro AU-PRO@0.05 of all methods]{\textbf{DEV sets: category-macro AU-PRO@0.05 of all methods.} Same manifests and evaluator for every method; maps at long side 512. Set columns give the number of categories in parentheses; 33 cat.: macro over all 33 DEV categories. Type: T, transductive; S, single image; S+aux, single image trained on an auxiliary dataset. PriMuS (locked): the locked implementation with a pool of $K=64$ references, pool seed 0 and the full category batch (Section~\ref{sec:devres_supp}); the development prototype ($K$ = all) gave slightly different values (Table~\ref{tab:h_depth}). Methods: $B$ and RADIO-768 (released AnomalyVFM-RADIO model)~\cite{anomalyvfm}, MuSc~\cite{musc}, MuSc-V2~\cite{muscv2}, AnomalyDINO-b~\cite{anomalydino}, WinCLIP~\cite{winclip}, APRIL-GAN~\cite{aprilgan}, AnomalyCLIP~\cite{anomalyclip}, AdaCLIP~\cite{adaclip}, VCP-CLIP~\cite{vcpclip}, AA-CLIP~\cite{aaclip}. DEV, not held out: the DEV sets were used to design PriMuS.}\label{tab:dev_aupro05}
\footnotesize
\begin{tabular}{@{}llrrrrr@{}}
\toprule
Method & Type & mvtec12 (12) & visa (12) & mpdd (6) & mvtec\_ad (3) & 33 cat. \\
\midrule
\textbf{PriMuS (locked)} & T & 0.838 & 0.853 & 0.803 & 0.918 & 0.845 \\
$B$ (prior) & S & 0.738 & 0.735 & 0.730 & 0.885 & 0.749 \\
RADIO-768 & S & 0.685 & 0.664 & 0.647 & 0.851 & 0.685 \\
MuSc & T & 0.790 & 0.722 & 0.694 & 0.828 & 0.751 \\
MuSc-V2 & T & 0.730 & 0.609 & 0.612 & 0.831 & 0.674 \\
AnomalyDINO-b & T & 0.646 & 0.744 & 0.595 & 0.799 & 0.687 \\
WinCLIP & S & 0.257 & 0.256 & 0.180 & 0.368 & 0.252 \\
APRIL-GAN & S+aux & 0.629 & 0.618 & 0.586 & 0.738 & 0.627 \\
AnomalyCLIP & S+aux & 0.613 & 0.616 & 0.621 & 0.704 & 0.624 \\
AdaCLIP & S+aux & 0.600 & 0.682 & 0.580 & 0.760 & 0.641 \\
VCP-CLIP & S+aux & 0.661 & 0.678 & 0.595 & 0.800 & 0.668 \\
AA-CLIP & S+aux & 0.657 & 0.496 & 0.455 & 0.765 & 0.572 \\
\bottomrule
\end{tabular}
\end{table}
\begin{table}[!htbp]
\centering
\caption[DEV sets: category-macro AU-PRO@0.30 of all methods]{\textbf{DEV sets: category-macro AU-PRO@0.30 of all methods.} Same methods, sets and evaluation as Table~\ref{tab:dev_aupro05}. DEV, not held out.}\label{tab:dev_aupro30}
\footnotesize
\begin{tabular}{@{}llrrrrr@{}}
\toprule
Method & Type & mvtec12 (12) & visa (12) & mpdd (6) & mvtec\_ad (3) & 33 cat. \\
\midrule
\textbf{PriMuS (locked)} & T & 0.944 & 0.959 & 0.959 & 0.983 & 0.956 \\
$B$ (prior) & S & 0.889 & 0.923 & 0.928 & 0.960 & 0.915 \\
RADIO-768 & S & 0.869 & 0.895 & 0.909 & 0.951 & 0.893 \\
MuSc & T & 0.935 & 0.924 & 0.936 & 0.961 & 0.934 \\
MuSc-V2 & T & 0.904 & 0.839 & 0.904 & 0.963 & 0.886 \\
AnomalyDINO-b & T & 0.871 & 0.916 & 0.887 & 0.948 & 0.898 \\
WinCLIP & S & 0.603 & 0.514 & 0.436 & 0.692 & 0.548 \\
APRIL-GAN & S+aux & 0.838 & 0.867 & 0.853 & 0.900 & 0.857 \\
AnomalyCLIP & S+aux & 0.841 & 0.868 & 0.877 & 0.900 & 0.863 \\
AdaCLIP & S+aux & 0.829 & 0.904 & 0.889 & 0.917 & 0.875 \\
VCP-CLIP & S+aux & 0.861 & 0.901 & 0.904 & 0.934 & 0.890 \\
AA-CLIP & S+aux & 0.863 & 0.820 & 0.853 & 0.930 & 0.852 \\
\bottomrule
\end{tabular}
\end{table}
\begin{table}[!htbp]
\centering
\caption[DEV sets: category-macro pixel AP of all methods]{\textbf{DEV sets: category-macro pixel AP of all methods.} Same methods, sets and evaluation as Table~\ref{tab:dev_aupro05}. DEV, not held out.}\label{tab:dev_pap}
\footnotesize
\begin{tabular}{@{}llrrrrr@{}}
\toprule
Method & Type & mvtec12 (12) & visa (12) & mpdd (6) & mvtec\_ad (3) & 33 cat. \\
\midrule
\textbf{PriMuS (locked)} & T & 0.597 & 0.466 & 0.479 & 0.780 & 0.545 \\
$B$ (prior) & S & 0.468 & 0.320 & 0.427 & 0.723 & 0.430 \\
RADIO-768 & S & 0.451 & 0.266 & 0.354 & 0.685 & 0.387 \\
MuSc & T & 0.638 & 0.442 & 0.312 & 0.665 & 0.510 \\
MuSc-V2 & T & 0.602 & 0.393 & 0.321 & 0.676 & 0.482 \\
AnomalyDINO-b & T & 0.468 & 0.365 & 0.231 & 0.517 & 0.392 \\
WinCLIP & S & 0.159 & 0.054 & 0.139 & 0.269 & 0.127 \\
APRIL-GAN & S+aux & 0.377 & 0.256 & 0.267 & 0.510 & 0.325 \\
AnomalyCLIP & S+aux & 0.315 & 0.213 & 0.281 & 0.464 & 0.285 \\
AdaCLIP & S+aux & 0.380 & 0.314 & 0.298 & 0.560 & 0.358 \\
VCP-CLIP & S+aux & 0.453 & 0.298 & 0.278 & 0.641 & 0.382 \\
AA-CLIP & S+aux & 0.418 & 0.246 & 0.231 & 0.595 & 0.338 \\
\bottomrule
\end{tabular}
\end{table}
\begin{table}[!htbp]
\centering
\caption[DEV sets: category-macro image AUROC of all methods]{\textbf{DEV sets: category-macro image AUROC of all methods.} Same methods, sets and evaluation as Table~\ref{tab:dev_aupro05}. PriMuS and $B$ share the image score (head score of the prior); their DEV rows come from two separate runs (follow-up run and comparison run), whose set macros differ by at most $2.04\times10^{-4}$. DEV, not held out.}\label{tab:dev_iauroc}
\footnotesize
\begin{tabular}{@{}llrrrrr@{}}
\toprule
Method & Type & mvtec12 (12) & visa (12) & mpdd (6) & mvtec\_ad (3) & 33 cat. \\
\midrule
\textbf{PriMuS (locked)} & T & 0.955 & 0.937 & 0.856 & 0.984 & 0.933 \\
$B$ (prior) & S & 0.955 & 0.936 & 0.856 & 0.984 & 0.933 \\
RADIO-768 & S & 0.959 & 0.929 & 0.857 & 0.988 & 0.932 \\
MuSc & T & 0.986 & 0.925 & 0.693 & 0.940 & 0.906 \\
MuSc-V2 & T & 0.962 & 0.882 & 0.659 & 0.934 & 0.875 \\
AnomalyDINO-b & T & 0.928 & 0.897 & 0.643 & 0.937 & 0.866 \\
WinCLIP & S & 0.904 & 0.755 & 0.618 & 0.900 & 0.798 \\
APRIL-GAN & S+aux & 0.847 & 0.776 & 0.766 & 0.922 & 0.813 \\
AnomalyCLIP & S+aux & 0.919 & 0.820 & 0.737 & 0.902 & 0.848 \\
AdaCLIP & S+aux & 0.888 & 0.863 & 0.679 & 0.951 & 0.847 \\
VCP-CLIP & S+aux & 0.886 & 0.838 & 0.693 & 0.948 & 0.839 \\
AA-CLIP & S+aux & 0.897 & 0.745 & 0.610 & 0.937 & 0.793 \\
\bottomrule
\end{tabular}
\end{table}
\begin{table}[!htbp]
\centering
\caption[DEV sets: category-macro pixel AUROC of all methods]{\textbf{DEV sets: category-macro pixel AUROC of all methods.} Same methods, sets and evaluation as Table~\ref{tab:dev_aupro05}. DEV, not held out.}\label{tab:dev_pauroc}
\footnotesize
\begin{tabular}{@{}llrrrrr@{}}
\toprule
Method & Type & mvtec12 (12) & visa (12) & mpdd (6) & mvtec\_ad (3) & 33 cat. \\
\midrule
\textbf{PriMuS (locked)} & T & 0.961 & 0.984 & 0.983 & 0.993 & 0.976 \\
$B$ (prior) & S & 0.905 & 0.957 & 0.970 & 0.974 & 0.942 \\
RADIO-768 & S & 0.906 & 0.956 & 0.969 & 0.980 & 0.942 \\
MuSc & T & 0.967 & 0.988 & 0.974 & 0.989 & 0.978 \\
MuSc-V2 & T & 0.953 & 0.981 & 0.970 & 0.990 & 0.970 \\
AnomalyDINO-b & T & 0.935 & 0.977 & 0.954 & 0.985 & 0.958 \\
WinCLIP & S & 0.805 & 0.730 & 0.717 & 0.892 & 0.769 \\
APRIL-GAN & S+aux & 0.860 & 0.942 & 0.943 & 0.931 & 0.911 \\
AnomalyCLIP & S+aux & 0.899 & 0.955 & 0.962 & 0.956 & 0.936 \\
AdaCLIP & S+aux & 0.883 & 0.957 & 0.961 & 0.960 & 0.931 \\
VCP-CLIP & S+aux & 0.908 & 0.957 & 0.968 & 0.974 & 0.943 \\
AA-CLIP & S+aux & 0.903 & 0.947 & 0.957 & 0.969 & 0.935 \\
\bottomrule
\end{tabular}
\end{table}
\begin{table}[!htbp]
\centering
\caption[DEV sets: per-category AU-PRO@0.05 of all methods]{\textbf{DEV sets: per-category AU-PRO@0.05 of all methods.} Same methods and evaluation as Table~\ref{tab:dev_aupro05}. DEV, not held out.}\label{tab:dev_percat}
\scriptsize
\setlength{\tabcolsep}{3pt}
\begin{tabular}{@{}lrrrrrrrrrrrr@{}}
\toprule
Category & \hd{\textbf{PriMuS}}{(locked)} & \hd{$B$}{(prior)} & RADIO-768 & MuSc & MuSc-V2 & \hd{Anomaly-}{DINO-b} & WinCLIP & APRIL-GAN & \hd{Anomaly-}{CLIP} & AdaCLIP & VCP-CLIP & AA-CLIP \\
\midrule
\multicolumn{13}{@{}l}{\textit{mvtec12}} \\
\quad cable & 0.710 & 0.233 & 0.196 & 0.691 & 0.707 & 0.646 & 0.133 & 0.284 & 0.314 & 0.368 & 0.314 & 0.378 \\
\quad capsule & 0.887 & 0.836 & 0.794 & 0.857 & 0.752 & 0.835 & 0.241 & 0.737 & 0.682 & 0.763 & 0.756 & 0.747 \\
\quad grid & 0.895 & 0.854 & 0.751 & 0.798 & 0.831 & 0.679 & 0.233 & 0.715 & 0.639 & 0.693 & 0.754 & 0.721 \\
\quad hazelnut & 0.878 & 0.815 & 0.717 & 0.814 & 0.645 & 0.430 & 0.398 & 0.573 & 0.721 & 0.379 & 0.536 & 0.649 \\
\quad leather & 0.980 & 0.973 & 0.944 & 0.926 & 0.897 & 0.787 & 0.554 & 0.937 & 0.815 & 0.929 & 0.956 & 0.946 \\
\quad metal\_nut & 0.764 & 0.680 & 0.720 & 0.759 & 0.730 & 0.716 & 0.132 & 0.535 & 0.525 & 0.467 & 0.559 & 0.568 \\
\quad pill & 0.902 & 0.829 & 0.708 & 0.900 & 0.874 & 0.864 & 0.318 & 0.768 & 0.719 & 0.741 & 0.776 & 0.750 \\
\quad tile & 0.819 & 0.765 & 0.748 & 0.813 & 0.781 & 0.476 & 0.189 & 0.695 & 0.631 & 0.624 & 0.777 & 0.715 \\
\quad toothbrush & 0.894 & 0.735 & 0.708 & 0.775 & 0.807 & 0.807 & 0.177 & 0.632 & 0.640 & 0.574 & 0.543 & 0.645 \\
\quad transistor & 0.520 & 0.404 & 0.404 & 0.619 & 0.609 & 0.513 & 0.169 & 0.336 & 0.425 & 0.335 & 0.377 & 0.333 \\
\quad wood & 0.925 & 0.901 & 0.764 & 0.747 & 0.598 & 0.463 & 0.221 & 0.784 & 0.708 & 0.647 & 0.815 & 0.809 \\
\quad zipper & 0.885 & 0.831 & 0.766 & 0.787 & 0.531 & 0.541 & 0.315 & 0.558 & 0.538 & 0.685 & 0.768 & 0.624 \\
\midrule
\multicolumn{13}{@{}l}{\textit{visa}} \\
\quad candle & 0.928 & 0.846 & 0.865 & 0.928 & 0.810 & 0.866 & 0.774 & 0.839 & 0.908 & 0.898 & 0.892 & 0.782 \\
\quad capsules & 0.920 & 0.906 & 0.854 & 0.646 & 0.524 & 0.881 & 0.091 & 0.705 & 0.607 & 0.750 & 0.761 & 0.418 \\
\quad cashew & 0.892 & 0.757 & 0.545 & 0.756 & 0.663 & 0.806 & 0.430 & 0.721 & 0.708 & 0.689 & 0.779 & 0.342 \\
\quad chewinggum & 0.837 & 0.775 & 0.683 & 0.698 & 0.494 & 0.780 & 0.362 & 0.625 & 0.793 & 0.770 & 0.698 & 0.521 \\
\quad fryum & 0.796 & 0.644 & 0.586 & 0.766 & 0.624 & 0.789 & 0.290 & 0.688 & 0.571 & 0.698 & 0.678 & 0.499 \\
\quad macaroni1 & 0.897 & 0.624 & 0.646 & 0.792 & 0.530 & 0.844 & 0.046 & 0.674 & 0.485 & 0.732 & 0.880 & 0.555 \\
\quad macaroni2 & 0.878 & 0.595 & 0.460 & 0.471 & 0.489 & 0.787 & 0.004 & 0.435 & 0.382 & 0.553 & 0.537 & 0.443 \\
\quad pcb1 & 0.892 & 0.765 & 0.684 & 0.793 & 0.652 & 0.692 & 0.040 & 0.582 & 0.565 & 0.592 & 0.577 & 0.475 \\
\quad pcb2 & 0.813 & 0.723 & 0.692 & 0.636 & 0.610 & 0.603 & 0.046 & 0.457 & 0.449 & 0.518 & 0.466 & 0.398 \\
\quad pcb3 & 0.737 & 0.556 & 0.382 & 0.662 & 0.564 & 0.630 & 0.141 & 0.413 & 0.420 & 0.461 & 0.386 & 0.285 \\
\quad pcb4 & 0.713 & 0.731 & 0.720 & 0.645 & 0.520 & 0.416 & 0.485 & 0.543 & 0.621 & 0.674 & 0.631 & 0.473 \\
\quad pipe\_fryum & 0.933 & 0.896 & 0.846 & 0.874 & 0.827 & 0.840 & 0.358 & 0.735 & 0.883 & 0.849 & 0.847 & 0.764 \\
\midrule
\multicolumn{13}{@{}l}{\textit{mpdd}} \\
\quad bracket\_black & 0.930 & 0.906 & 0.775 & 0.733 & 0.581 & 0.717 & 0.022 & 0.685 & 0.713 & 0.463 & 0.565 & 0.363 \\
\quad bracket\_brown & 0.681 & 0.551 & 0.392 & 0.497 & 0.617 & 0.561 & 0.020 & 0.337 & 0.214 & 0.412 & 0.418 & 0.371 \\
\quad bracket\_white & 0.874 & 0.813 & 0.608 & 0.720 & 0.299 & 0.519 & 0.301 & 0.734 & 0.934 & 0.571 & 0.787 & 0.445 \\
\quad connector & 0.731 & 0.664 & 0.709 & 0.648 & 0.599 & 0.616 & 0.135 & 0.469 & 0.447 & 0.690 & 0.506 & 0.345 \\
\quad metal\_plate & 0.642 & 0.481 & 0.468 & 0.701 & 0.738 & 0.435 & 0.440 & 0.429 & 0.659 & 0.438 & 0.455 & 0.587 \\
\quad tubes & 0.961 & 0.963 & 0.932 & 0.863 & 0.838 & 0.723 & 0.160 & 0.862 & 0.757 & 0.903 & 0.840 & 0.621 \\
\midrule
\multicolumn{13}{@{}l}{\textit{mvtec\_ad}} \\
\quad bottle & 0.875 & 0.786 & 0.788 & 0.832 & 0.870 & 0.797 & 0.440 & 0.635 & 0.622 & 0.693 & 0.715 & 0.692 \\
\quad carpet & 0.961 & 0.957 & 0.923 & 0.898 & 0.872 & 0.819 & 0.353 & 0.895 & 0.837 & 0.884 & 0.929 & 0.892 \\
\quad screw & 0.917 & 0.911 & 0.843 & 0.752 & 0.750 & 0.782 & 0.312 & 0.685 & 0.652 & 0.704 & 0.757 & 0.712 \\
\bottomrule
\end{tabular}
\end{table}

\subsection{Mutual map alone on the sealed sets (exploratory, post hoc)}\label{sec:m4alone_supp}
Table~\ref{tab:m4percat} gives per-category values of the mutual map alone, $z(M_4)$, derived after unsealing from the saved maps of the sealed PriMuS run (Section~7.2 of the main text; macro values in Table~12 of the main text).
On MVTec AD~2 the table lists all eight categories.
On Real-IAD, where $z(M_4)$ alone is ahead of PriMuS in 17 of the 30 categories, it lists the six categories in which $z(M_4)$ alone is below $B$ and the five in which it is furthest above PriMuS.
This analysis was defined after the sealed results were seen and has no role in any decision.
\begin{table}[!htbp]
\centering
\caption[Mutual map alone on the sealed sets, per category (post hoc)]{\textbf{Mutual map alone on the sealed sets, per category (exploratory, post hoc).} AU-PRO@0.05 at original resolution of $z(M_4)$ alone, derived after unsealing from the saved PriMuS maps, with the sealed PriMuS and $B$ values. MVTec AD~2: all categories. Real-IAD: the six categories in which $z(M_4)$ alone is below $B$ and the five in which it is furthest above PriMuS; it is above PriMuS in 17 of the 30 categories. No role in any decision.}\label{tab:m4percat}
\footnotesize
\begin{tabular*}{\linewidth}{@{\extracolsep{\fill}}llrrrrr@{}}
\toprule
Set & Category & $z(M_4)$ alone & PriMuS & $B$ & $z(M_4)$ $-$ $B$ & PriMuS $-$ $z(M_4)$ \\
\midrule
MVTec AD~2 & can & 0.2042 & 0.2139 & 0.2130 & $-$0.0088 & +0.0097 \\
 & fabric & 0.3915 & 0.4668 & 0.3375 & +0.0541 & +0.0752 \\
 & fruit\_jelly & 0.4771 & 0.3257 & 0.2332 & +0.2439 & $-$0.1514 \\
 & rice & 0.5725 & 0.6992 & 0.6662 & $-$0.0936 & +0.1267 \\
 & sheet\_metal & 0.3130 & 0.3904 & 0.3321 & $-$0.0190 & +0.0774 \\
 & vial & 0.6939 & 0.6665 & 0.5481 & +0.1458 & $-$0.0274 \\
 & wallplugs & 0.4973 & 0.5844 & 0.5017 & $-$0.0043 & +0.0871 \\
 & walnuts & 0.5851 & 0.6543 & 0.5433 & +0.0418 & +0.0691 \\
\midrule
Real-IAD & fire\_hood & 0.9189 & 0.9567 & 0.9456 & $-$0.0267 & +0.0378 \\
 & mounts & 0.9515 & 0.9775 & 0.9702 & $-$0.0187 & +0.0261 \\
 & sim\_card\_set & 0.9599 & 0.9718 & 0.9601 & $-$0.0002 & +0.0119 \\
 & toy\_brick & 0.6133 & 0.7888 & 0.7979 & $-$0.1846 & +0.1756 \\
 & vcpill & 0.8341 & 0.8800 & 0.8897 & $-$0.0556 & +0.0458 \\
 & woodstick & 0.8065 & 0.9615 & 0.9635 & $-$0.1570 & +0.1550 \\
\cmidrule(l){2-7}
 & switch & 0.9331 & 0.7892 & 0.5049 & +0.4282 & $-$0.1439 \\
 & wooden\_beads & 0.8219 & 0.7033 & 0.5493 & +0.2727 & $-$0.1187 \\
 & button\_battery & 0.8702 & 0.7885 & 0.6820 & +0.1882 & $-$0.0817 \\
 & bottle\_cap & 0.9633 & 0.8942 & 0.7747 & +0.1887 & $-$0.0691 \\
 & toy & 0.7528 & 0.6864 & 0.5918 & +0.1610 & $-$0.0664 \\
\bottomrule
\end{tabular*}
\end{table}

\section{Paired bootstrap results on the sealed sets}\label{sec:boot}
Tables~\ref{tab:boot_mv} and \ref{tab:boot_ri} give all pairwise differences on the two sealed sets; the macros with their intervals are in Table~8 of the main text.
Only PriMuS $-$ $B$ on the two sealed sets is confirmatory.
The Bonferroni adjustment covers only this family of two comparisons, and all other intervals are descriptive.
As a descriptive check on DEV data, a source test of the locked code through the sealed harness gave PriMuS $-$ $B$ $=$ \DiffSrc{} with a Bonferroni-width interval \DiffBonfSrc.
\begin{table}[!htbp]
\centering
\caption[Sealed MVTec AD~2: paired cluster bootstrap of all pairwise differences]{\textbf{Sealed MVTec AD~2: paired cluster bootstrap of all pairwise differences.} Category-macro AU-PRO@0.05 at original resolution; final preregistered bootstrap with 10000 replicates and seed 17. Only PriMuS $-$ $B$ is confirmatory. The Bonferroni 97.5\,\% interval and the last column (Bonferroni interval excludes 0) correct only for the family of the two primary comparisons, PriMuS $-$ $B$ on sealed MVTec AD~2 and on sealed Real-IAD; for every other row they are descriptive and carry no multiplicity-adjusted claim. WinCLIP failed closed and has no result.}\label{tab:boot_mv}
\footnotesize
\begin{tabular}{@{}lrllc@{}}
\toprule
Difference & Point & 95\,\% interval & Bonferroni 97.5\,\% interval & Excludes 0 \\
\midrule
\textbf{PriMuS} $-$ $B$ (prior) & +0.0783 & \mbox{[0.0421, 0.1184]} & \mbox{[0.0372, 0.1238]} & yes \\
\textbf{PriMuS} $-$ PriMuS-var & $-$0.0163 & \mbox{[$-$0.0236, $-$0.0101]} & \mbox{[$-$0.0248, $-$0.0092]} & yes \\
\textbf{PriMuS} $-$ RADIO-768 & +0.2422 & \mbox{[0.1909, 0.2969]} & \mbox{[0.1839, 0.3043]} & yes \\
\textbf{PriMuS} $-$ MuSc & +0.2070 & \mbox{[0.1558, 0.2514]} & \mbox{[0.1496, 0.2585]} & yes \\
\textbf{PriMuS} $-$ MuSc-V2 & +0.2160 & \mbox{[0.1681, 0.2602]} & \mbox{[0.1616, 0.2668]} & yes \\
\textbf{PriMuS} $-$ AnomalyCLIP & +0.2407 & \mbox{[0.1869, 0.2916]} & \mbox{[0.1800, 0.2993]} & yes \\
$B$ (prior) $-$ PriMuS-var & $-$0.0946 & \mbox{[$-$0.1372, $-$0.0568]} & \mbox{[$-$0.1426, $-$0.0516]} & yes \\
$B$ (prior) $-$ RADIO-768 & +0.1639 & \mbox{[0.1231, 0.2096]} & \mbox{[0.1180, 0.2168]} & yes \\
$B$ (prior) $-$ MuSc & +0.1288 & \mbox{[0.0648, 0.1824]} & \mbox{[0.0571, 0.1909]} & yes \\
$B$ (prior) $-$ MuSc-V2 & +0.1378 & \mbox{[0.0768, 0.1934]} & \mbox{[0.0690, 0.2023]} & yes \\
$B$ (prior) $-$ AnomalyCLIP & +0.1625 & \mbox{[0.0992, 0.2219]} & \mbox{[0.0902, 0.2308]} & yes \\
PriMuS-var $-$ RADIO-768 & +0.2585 & \mbox{[0.2058, 0.3154]} & \mbox{[0.1989, 0.3231]} & yes \\
PriMuS-var $-$ MuSc & +0.2233 & \mbox{[0.1715, 0.2692]} & \mbox{[0.1653, 0.2763]} & yes \\
PriMuS-var $-$ MuSc-V2 & +0.2324 & \mbox{[0.1846, 0.2777]} & \mbox{[0.1778, 0.2839]} & yes \\
PriMuS-var $-$ AnomalyCLIP & +0.2570 & \mbox{[0.2027, 0.3091]} & \mbox{[0.1953, 0.3162]} & yes \\
RADIO-768 $-$ MuSc & $-$0.0352 & \mbox{[$-$0.0928, 0.0114]} & \mbox{[$-$0.0999, 0.0191]} & no \\
RADIO-768 $-$ MuSc-V2 & $-$0.0261 & \mbox{[$-$0.0820, 0.0226]} & \mbox{[$-$0.0890, 0.0302]} & no \\
RADIO-768 $-$ AnomalyCLIP & $-$0.0015 & \mbox{[$-$0.0595, 0.0512]} & \mbox{[$-$0.0666, 0.0588]} & no \\
MuSc $-$ MuSc-V2 & +0.0090 & \mbox{[$-$0.0263, 0.0510]} & \mbox{[$-$0.0315, 0.0559]} & no \\
MuSc $-$ AnomalyCLIP & +0.0337 & \mbox{[$-$0.0098, 0.0830]} & \mbox{[$-$0.0155, 0.0903]} & no \\
MuSc-V2 $-$ AnomalyCLIP & +0.0247 & \mbox{[$-$0.0249, 0.0729]} & \mbox{[$-$0.0318, 0.0807]} & no \\
\bottomrule
\end{tabular}
\end{table}
\begin{table}[!htbp]
\centering
\caption[Sealed Real-IAD: paired cluster bootstrap of all pairwise differences]{\textbf{Sealed Real-IAD: paired cluster bootstrap of all pairwise differences.} Category-macro AU-PRO@0.05 at original resolution; final preregistered bootstrap with 10000 replicates and seed 17. Only PriMuS $-$ $B$ is confirmatory. The Bonferroni 97.5\,\% interval and the last column (Bonferroni interval excludes 0) correct only for the family of the two primary comparisons, PriMuS $-$ $B$ on sealed MVTec AD~2 and on sealed Real-IAD; for every other row they are descriptive and carry no multiplicity-adjusted claim. PriMuS-var was not declared for this set.}\label{tab:boot_ri}
\footnotesize
\begin{tabular}{@{}lrllc@{}}
\toprule
Difference & Point & 95\,\% interval & Bonferroni 97.5\,\% interval & Excludes 0 \\
\midrule
\textbf{PriMuS} $-$ $B$ (prior) & +0.0954 & \mbox{[0.0914, 0.0996]} & \mbox{[0.0909, 0.1002]} & yes \\
\textbf{PriMuS} $-$ RADIO-768 & +0.2383 & \mbox{[0.2315, 0.2454]} & \mbox{[0.2305, 0.2464]} & yes \\
\textbf{PriMuS} $-$ MuSc & +0.0973 & \mbox{[0.0925, 0.1021]} & \mbox{[0.0918, 0.1028]} & yes \\
\textbf{PriMuS} $-$ MuSc-V2 & +0.1160 & \mbox{[0.1105, 0.1216]} & \mbox{[0.1097, 0.1224]} & yes \\
\textbf{PriMuS} $-$ AnomalyCLIP & +0.2047 & \mbox{[0.1980, 0.2117]} & \mbox{[0.1971, 0.2127]} & yes \\
\textbf{PriMuS} $-$ WinCLIP & +0.6217 & \mbox{[0.6141, 0.6289]} & \mbox{[0.6130, 0.6298]} & yes \\
$B$ (prior) $-$ RADIO-768 & +0.1429 & \mbox{[0.1374, 0.1485]} & \mbox{[0.1367, 0.1493]} & yes \\
$B$ (prior) $-$ MuSc & +0.0019 & \mbox{[$-$0.0039, 0.0075]} & \mbox{[$-$0.0047, 0.0082]} & no \\
$B$ (prior) $-$ MuSc-V2 & +0.0206 & \mbox{[0.0143, 0.0267]} & \mbox{[0.0134, 0.0275]} & yes \\
$B$ (prior) $-$ AnomalyCLIP & +0.1093 & \mbox{[0.1023, 0.1165]} & \mbox{[0.1013, 0.1176]} & yes \\
$B$ (prior) $-$ WinCLIP & +0.5263 & \mbox{[0.5177, 0.5342]} & \mbox{[0.5166, 0.5356]} & yes \\
RADIO-768 $-$ MuSc & $-$0.1411 & \mbox{[$-$0.1479, $-$0.1344]} & \mbox{[$-$0.1489, $-$0.1335]} & yes \\
RADIO-768 $-$ MuSc-V2 & $-$0.1224 & \mbox{[$-$0.1297, $-$0.1153]} & \mbox{[$-$0.1307, $-$0.1144]} & yes \\
RADIO-768 $-$ AnomalyCLIP & $-$0.0336 & \mbox{[$-$0.0411, $-$0.0260]} & \mbox{[$-$0.0421, $-$0.0249]} & yes \\
RADIO-768 $-$ WinCLIP & +0.3834 & \mbox{[0.3741, 0.3924]} & \mbox{[0.3729, 0.3938]} & yes \\
MuSc $-$ MuSc-V2 & +0.0187 & \mbox{[0.0133, 0.0241]} & \mbox{[0.0126, 0.0249]} & yes \\
MuSc $-$ AnomalyCLIP & +0.1074 & \mbox{[0.1013, 0.1140]} & \mbox{[0.1004, 0.1149]} & yes \\
MuSc $-$ WinCLIP & +0.5244 & \mbox{[0.5159, 0.5328]} & \mbox{[0.5145, 0.5343]} & yes \\
MuSc-V2 $-$ AnomalyCLIP & +0.0887 & \mbox{[0.0813, 0.0967]} & \mbox{[0.0802, 0.0978]} & yes \\
MuSc-V2 $-$ WinCLIP & +0.5057 & \mbox{[0.4969, 0.5143]} & \mbox{[0.4956, 0.5156]} & yes \\
AnomalyCLIP $-$ WinCLIP & +0.4170 & \mbox{[0.4076, 0.4256]} & \mbox{[0.4063, 0.4270]} & yes \\
\bottomrule
\end{tabular}
\end{table}

\section{Development history and negative results}\label{sec:history}
All tables of this section come from the records of the method search and concern DEV data only (category-macro AU-PRO@0.05 unless stated).
Their transductive rows come from the development prototype, which uses all other images of the category as references ($K$ = all).
They do not come from the locked implementation ($K=\HpK$ pool, seed 0; Section~\ref{sec:followup}).
Further rejected variants and the selection budget are listed in Section~\ref{sec:disclosure}.
\subsection{Where the headroom is}
Scale selection is a dead end (Table~\ref{tab:h_scale}): even label-based oracles over the blend weight gain little over the fixed blend $B$.
Cross-image references recover most of the oracle headroom without any selector (Table~\ref{tab:h_oracle}).
\begin{table}[!htbp]
\centering
\caption[Scale-variant headroom of the prior (prototype)]{\textbf{Scale-variant headroom of the prior (development prototype).} Category-macro AU-PRO@0.05 on the DEV sets. r768: the released detector at its default input of 768 pixels. G: global pass at 1024 pixels (r1024). T: tiles only. $B=0.5\,G+0.5\,T$, the prior of PriMuS. B1280, geo and mean3: further label-free scale variants and combinations from the method search. Oracles use the test labels and are upper bounds: per category over the blend weight $a$ or over all cached scale variants, and per image or per pixel between G and T. DEV, not held out.}\label{tab:h_scale}
\footnotesize
\setlength{\tabcolsep}{3pt}
\begin{tabular}{@{}lrrrrrrrrrrr@{}}
\toprule
 & \multicolumn{7}{c}{Label-free} & \multicolumn{4}{c}{Oracles (upper bounds)} \\
\cmidrule(lr){2-8}\cmidrule(l){9-12}
Set & r768 & G & T & $B$ & B1280 & geo & mean3 & \hd{Category}{$a$} & \hd{Category}{all} & \hd{Image}{G/T} & \hd{Pixel}{G/T} \\
\midrule
mvtec12 & 0.685 & 0.717 & 0.695 & 0.738 & 0.746 & 0.739 & 0.734 & 0.750 & 0.753 & 0.753 & 0.841 \\
visa & 0.663 & 0.691 & 0.707 & 0.735 & 0.740 & 0.736 & 0.729 & 0.749 & 0.754 & 0.743 & 0.848 \\
mpdd & 0.647 & 0.677 & 0.697 & 0.730 & 0.729 & 0.727 & 0.727 & 0.745 & 0.749 & 0.735 & 0.861 \\
mvtec\_ad & 0.851 & 0.872 & 0.829 & 0.885 & 0.895 & 0.883 & 0.889 & 0.891 & 0.898 & 0.889 & 0.958 \\
\bottomrule
\end{tabular}
\end{table}
\begin{table}[!htbp]
\centering
\caption[Reference-based headroom (prototype)]{\textbf{Reference-based headroom (development prototype).} Category-macro AU-PRO@0.05 on the DEV sets: plain cross-image mutual scoring against label-purified oracles, with last-layer tokens and fusion weight $w=1$. GT: ground truth. DEV, not held out.}\label{tab:h_oracle}
\footnotesize
\begin{tabular}{@{}lrrrr@{}}
\toprule
Configuration & mvtec12 & visa & mpdd & mvtec\_ad \\
\midrule
$B$ (prior alone) & 0.738 & 0.735 & 0.730 & 0.885 \\
$B$ + cross-image $M$, plain references & 0.827 & 0.828 & 0.782 & 0.911 \\
$B$ + cross-image $M$, GT-purified reference tokens (oracle) & 0.838 & 0.838 & 0.831 & 0.915 \\
$B$ + cross-image $M$, GT-normal reference images only (oracle) & 0.826 & 0.832 & 0.837 & 0.906 \\
\bottomrule
\end{tabular}
\end{table}
\subsection{Design choices}
Table~\ref{tab:h_depth} gives the grid of multi-depth mutual scoring, and Table~\ref{tab:h_logo} the retrospective leave-one-group-out selection of a configuration from this grid.
\begin{table}[!htbp]
\centering
\caption[Multi-depth mutual scoring inside AnomalyVFM-RADIO (prototype)]{\textbf{Multi-depth mutual scoring inside AnomalyVFM-RADIO (development prototype).} Category-macro AU-PRO@0.05 on the DEV sets. Blocks: the transformer blocks (of 24) whose tokens are matched; the maps of several blocks are averaged after standardization. $r$: size of the local token aggregation of MuSc~\cite{musc} ($r=1$: raw tokens; 1, 3: both sizes). $w$: fusion weight. Asterisk: the configuration that was locked. DEV, not held out.}\label{tab:h_depth}
\footnotesize
\begin{tabular}{@{}lllrrrr@{}}
\toprule
Blocks & $r$ & $w$ & mvtec12 & visa & mpdd & mvtec\_ad \\
\midrule
\multicolumn{3}{@{}l}{$B$ (prior alone)} & 0.7381 & 0.7348 & 0.7297 & 0.8846 \\
\midrule
\multicolumn{7}{@{}l}{\textit{Mutual map alone, $z(M)$}} \\
\quad 6 & 1 & -- & 0.7579 & 0.6775 & 0.6866 & 0.8025 \\
\quad 6 & 3 & -- & 0.8102 & 0.5222 & 0.5680 & 0.7408 \\
\quad 12 & 1 & -- & 0.8069 & 0.7735 & 0.7134 & 0.8804 \\
\quad 12 & 3 & -- & 0.7976 & 0.6506 & 0.6863 & 0.8699 \\
\quad 18 & 1 & -- & 0.7787 & 0.8019 & 0.7089 & 0.8311 \\
\quad 18 & 3 & -- & 0.7501 & 0.7320 & 0.7275 & 0.8243 \\
\quad 24 & 1 & -- & 0.6248 & 0.7105 & 0.6493 & 0.6778 \\
\quad 24 & 3 & -- & 0.6253 & 0.6438 & 0.6641 & 0.6691 \\
\quad 18, 24 & 1 & -- & 0.7229 & 0.7718 & 0.7026 & 0.7662 \\
\quad 12, 18, 24 & 1 & -- & 0.7863 & 0.7913 & 0.7333 & 0.8472 \\
\quad 12, 18, 24 & 1, 3 & -- & 0.7850 & 0.7601 & 0.7463 & 0.8601 \\
\quad 6, 12, 18, 24 & 1 & -- & 0.8267 & 0.8075 & 0.7638 & 0.8766 \\
\quad 6, 12, 18, 24 & 1, 3 & -- & 0.8369 & 0.7786 & 0.7709 & 0.8903 \\
\midrule
\multicolumn{7}{@{}l}{\textit{Fusion with the prior, $z(B)+w\,z(M)$}} \\
\quad 12 & 1 & 1 & 0.7957 & 0.8451 & 0.7807 & 0.9107 \\
\quad 12 & 1 & 2 & 0.8215 & 0.8514 & 0.7950 & 0.9163 \\
\quad 18 & 1 & 1 & 0.8040 & 0.8467 & 0.7740 & 0.9107 \\
\quad 18 & 1 & 2 & 0.8296 & 0.8500 & 0.7849 & 0.9158 \\
\quad 24 & 1 & 1 & 0.8266 & 0.8275 & 0.7817 & 0.9106 \\
\quad 24 & 1 & 2 & 0.8389 & 0.8150 & 0.7877 & 0.9088 \\
\quad 18, 24 & 1 & 1 & 0.8225 & 0.8415 & 0.7806 & 0.9119 \\
\quad 18, 24 & 1 & 2 & 0.8424 & 0.8373 & 0.7903 & 0.9154 \\
\quad 12, 18, 24 & 1 & 1 & 0.8179 & 0.8479 & 0.7829 & 0.9126 \\
\quad 12, 18, 24 & 1 & 2 & 0.8433 & 0.8482 & 0.7962 & 0.9180 \\
\quad 12, 18, 24 & 1, 3 & 1 & 0.8265 & 0.8326 & 0.7863 & 0.9157 \\
\quad 12, 18, 24 & 1, 3 & 2 & 0.8476 & 0.8266 & 0.8012 & 0.9202 \\
\quad 6, 12, 18, 24 & 1 & 1 & 0.8114 & 0.8501 & 0.7879 & 0.9112 \\
\quad 6, 12, 18, 24$^{*}$ & 1 & 2 & 0.8399 & 0.8540 & 0.8037 & 0.9170 \\
\quad 6, 12, 18, 24 & 1, 3 & 1 & 0.8232 & 0.8343 & 0.7877 & 0.9161 \\
\quad 6, 12, 18, 24 & 1, 3 & 2 & 0.8494 & 0.8332 & 0.8048 & 0.9218 \\
\bottomrule
\end{tabular}
\end{table}
\begin{table}[!htbp]
\centering
\caption[Retrospective leave-one-group-out configuration selection]{\textbf{Retrospective leave-one-group-out configuration selection on the DEV sets.} The configuration is selected on two groups among the 16 fusion configurations of Table~\ref{tab:h_depth} and scored on the third. Configuration: blocks; $r$; $w$. MVTec: all 15 MVTec AD categories (mvtec12 and mvtec\_ad). Gains in points over $B$. This is not an independent validation (item H10 in Section~\ref{sec:disclosure}).}\label{tab:h_logo}
\footnotesize
\begin{tabular}{@{}lllrrrl@{}}
\toprule
Held-out group & Selected on & Selected configuration & Held-out & $B$ & Gain & Gain range over the grid \\
\midrule
MVTec & VisA, MPDD & 6, 12, 18, 24; $r=1$; $w=2$ & 0.8553 & 0.7674 & +8.79 & +5.1 to +9.6 \\
VisA & MVTec, MPDD & 6, 12, 18, 24; $r=1, 3$; $w=2$ & 0.8332 & 0.7348 & +9.84 & +8.0 to +11.9 \\
MPDD & MVTec, VisA & 6, 12, 18, 24; $r=1$; $w=2$ & 0.8037 & 0.7297 & +7.39 & +4.4 to +7.5 \\
\bottomrule
\end{tabular}
\end{table}
\subsection{Robustness and the failed contamination-robust variants}
PriMuS degrades when the reference pool is dominated by anomalous images (Table~\ref{tab:h_robust}).
Table~\ref{tab:h_robust} comes from the prototype, which has no small-batch fallback.
With batches of 8 images (7 references), the locked PriMuS returns the prior alone, so the batch-8 row is \emph{not} evidence that the locked PriMuS works at a batch size of 8.
Two predeclared variants were tested against predeclared criteria: V1 (soft reference weighting by the prior) and V2 (V1 plus a trimmed aggregation).
Both \textbf{failed} (Tables~\ref{tab:h_v_macro} to \ref{tab:h_v_criteria}).
As predeclared, no further variant was tried, and neither variant was evaluated on the sealed sets.
\begin{table}[!htbp]
\centering
\caption[Robustness of the prototype to batch size and reference contamination]{\textbf{Robustness of the prototype to batch size and reference contamination.} Fusion of $B$ and the 4-depth mutual map with $w=2$; fast AU-PRO formula; mvtec12 and mpdd. Disjoint random batches: references and statistics are taken inside the batch; mean $\pm$ sd over 3 partitions; in parentheses the number of categories with enough images, followed by the full-batch value and the value of $B$ on these categories. \textbf{The prototype has no small-batch fallback.} A batch of 8 gives 7 references, for which the locked PriMuS falls back to the prior alone ($S=z(B)$ below 8 references), so the batch-8 row is not evidence that the locked PriMuS improves on $B$ at a batch size of 8. DEV, not held out.}\label{tab:h_robust}
\footnotesize
\begin{tabular}{@{}lll@{}}
\toprule
Condition & mvtec12 & mpdd \\
\midrule
$B$ (prior alone) & 0.7381 & 0.7297 \\
Full batch (all test images) & 0.8399 & 0.8037 \\
\midrule
\multicolumn{3}{@{}l}{\textit{Disjoint random batches}} \\
\quad 32 images & 0.8303 $\pm$ 0.0027 (11; 0.8349; 0.7384) & 0.8021 $\pm$ 0.0030 (4; 0.8042; 0.7254) \\
\quad 16 images & 0.8294 $\pm$ 0.0050 (12; 0.8399; 0.7381) & 0.7868 $\pm$ 0.0122 (6; 0.8037; 0.7297) \\
\quad 8 images & 0.8206 $\pm$ 0.0088 (12; 0.8399; 0.7381) & 0.7743 $\pm$ 0.0134 (6; 0.8037; 0.7297) \\
\midrule
\multicolumn{3}{@{}l}{\textit{Reference pool of 12 images}} \\
\quad 0\,\% anomalous & 0.8408$^{a}$ & 0.8595 \\
\quad 25\,\% anomalous & 0.8396 & 0.8383 \\
\quad 50\,\% anomalous & 0.8350 & 0.8043 \\
\quad 75\,\% anomalous & 0.8301 & 0.7697 \\
\quad 100\,\% anomalous & 0.8258 & 0.7244 \\
\quad Same defect label as the query & 0.8051 & 0.7364 \\
\bottomrule
\end{tabular}
\tabnote{$^{a}$\,In one category there were not enough normal images to fill the pool with normal images only.}
\end{table}
\begin{table}[!htbp]
\centering
\caption[Predeclared contamination-robust variants V1 and V2]{\textbf{Predeclared contamination-robust variants V1 and V2: exact AU-PRO@0.05.} Category macro on the DEV sets. Natural batch: the full category batch. Anomalous only: all references are anomalous images. Repeated defect: all references are anomalous images with the defect label of the query; on VisA, which has a single defect label, the two stress conditions coincide. PriMuS (prototype): the fused map of the development prototype. DEV, not held out.}\label{tab:h_v_macro}
\footnotesize
\begin{tabular}{@{}llrrrr@{}}
\toprule
Condition & Method & mvtec12 & visa & mpdd & mvtec\_ad \\
\midrule
-- & $B$ (prior alone) & 0.7381 & 0.7348 & 0.7297 & 0.8846 \\
\midrule
Natural batch & PriMuS (prototype) & 0.8399 & 0.8540 & 0.8037 & 0.9170 \\
 & V1: soft reference weighting & 0.8149 & 0.8428 & 0.7956 & 0.9156 \\
 & V2: V1 + trimmed band & 0.8146 & 0.8386 & 0.7998 & 0.9135 \\
\midrule
Anomalous only & PriMuS (prototype) & 0.8281 & 0.8325 & 0.7315 & 0.9157 \\
 & V1: soft reference weighting & 0.8076 & 0.8266 & 0.7449 & 0.9148 \\
 & V2: V1 + trimmed band & 0.8072 & 0.8250 & 0.7554 & 0.9129 \\
\midrule
Repeated defect & PriMuS (prototype) & 0.8339 & 0.8325 & 0.7782 & 0.9183 \\
 & V1: soft reference weighting & 0.8144 & 0.8266 & 0.7897 & 0.9166 \\
 & V2: V1 + trimmed band & 0.8109 & 0.8250 & 0.7956 & 0.9146 \\
\bottomrule
\end{tabular}
\end{table}
\begin{table}[!htbp]
\centering
\caption[V1 and V2 minus the prototype PriMuS]{\textbf{V1 and V2 minus the prototype PriMuS, in points.} Exact AU-PRO@0.05, category macro on the DEV sets: point estimate with the paired bootstrap 95\,\% interval in brackets. Conditions as in Table~\ref{tab:h_v_macro}. DEV, not held out.}\label{tab:h_v_diff}
\footnotesize
\setlength{\tabcolsep}{4pt}
\begin{tabular}{@{}llllll@{}}
\toprule
Condition & Variant & mvtec12 & visa & mpdd & mvtec\_ad \\
\midrule
Natural batch & V1 & $-$2.50 [$-$2.91, $-$2.09] & $-$1.11 [$-$1.70, $-$0.59] & $-$0.81 [$-$1.06, $-$0.57] & $-$0.14 [$-$0.22, $-$0.06] \\
 & V2 & $-$2.52 [$-$2.98, $-$2.09] & $-$1.53 [$-$2.16, $-$0.99] & $-$0.39 [$-$0.76, $-$0.00] & $-$0.35 [$-$0.54, $-$0.21] \\
\midrule
Anomalous only & V1 & $-$2.05 [$-$2.51, $-$1.62] & $-$0.59 [$-$1.31, $-$0.01] & +1.35 [+0.86, +1.87] & $-$0.09 [$-$0.18, $-$0.01] \\
 & V2 & $-$2.09 [$-$2.58, $-$1.64] & $-$0.75 [$-$1.48, $-$0.14] & +2.39 [+1.74, +3.12] & $-$0.28 [$-$0.47, $-$0.14] \\
\midrule
Repeated defect & V1 & $-$1.95 [$-$2.37, $-$1.55] & $-$0.59 [$-$1.31, $-$0.01] & +1.15 [+0.59, +1.67] & $-$0.17 [$-$0.28, $-$0.07] \\
 & V2 & $-$2.30 [$-$2.78, $-$1.83] & $-$0.75 [$-$1.48, $-$0.14] & +1.74 [+1.00, +2.43] & $-$0.38 [$-$0.54, $-$0.23] \\
\bottomrule
\end{tabular}
\end{table}
\begin{table}[!htbp]
\centering
\caption[Contamination curve on the DEV sets]{\textbf{Contamination curve on the DEV sets.} Pool of 12 references with a controlled share of anomalous references; fast approximation of AU-PRO@0.05. $B$: prior alone. PriMuS (prototype): fused map of the pre-lock prototype. V1, V2: contamination-robust variants (Table~\ref{tab:h_v_macro}). DEV, not held out.}\label{tab:h_v_curve}
\footnotesize
\begin{tabular}{@{}llrrrrr@{}}
\toprule
 & & \multicolumn{5}{c}{Share of anomalous references} \\
\cmidrule(l){3-7}
Set & Method & 0\,\% & 25\,\% & 50\,\% & 75\,\% & 100\,\% \\
\midrule
mvtec12 & $B$ & 0.7381 & 0.7381 & 0.7381 & 0.7381 & 0.7381 \\
 & PriMuS (prototype) & 0.8408 & 0.8396 & 0.8350 & 0.8301 & 0.8258 \\
 & V1 & 0.8193 & 0.8155 & 0.8112 & 0.8095 & 0.8055 \\
 & V2 & 0.8159 & 0.8136 & 0.8112 & 0.8085 & 0.8053 \\
\midrule
visa & $B$ & 0.7348 & 0.7348 & 0.7348 & 0.7348 & 0.7348 \\
 & PriMuS (prototype) & 0.8516 & 0.8531 & 0.8494 & 0.8403 & 0.8263 \\
 & V1 & 0.8392 & 0.8407 & 0.8379 & 0.8320 & 0.8220 \\
 & V2 & 0.8353 & 0.8371 & 0.8350 & 0.8293 & 0.8219 \\
\midrule
mpdd & $B$ & 0.7297 & 0.7297 & 0.7297 & 0.7297 & 0.7297 \\
 & PriMuS (prototype) & 0.8595 & 0.8382 & 0.8043 & 0.7697 & 0.7244 \\
 & V1 & 0.8418 & 0.8243 & 0.7992 & 0.7727 & 0.7395 \\
 & V2 & 0.8336 & 0.8265 & 0.8056 & 0.7824 & 0.7497 \\
\midrule
mvtec\_ad & $B$ & 0.8846 & 0.8846 & 0.8846 & 0.8846 & 0.8846 \\
 & PriMuS (prototype) & 0.9165 & 0.9152 & 0.9173 & 0.9171 & 0.9134 \\
 & V1 & 0.9147 & 0.9135 & 0.9155 & 0.9161 & 0.9129 \\
 & V2 & 0.9126 & 0.9117 & 0.9143 & 0.9145 & 0.9118 \\
\bottomrule
\end{tabular}
\end{table}
\begin{table}[!htbp]
\centering
\caption[Predeclared criteria for V1 and V2 and their outcome]{\textbf{Predeclared criteria for V1 and V2 and their outcome.} Values in parentheses are differences in points to the prototype PriMuS or, for the criterion ``at least $B$'', to $B$, in the order mvtec12, visa, mpdd, mvtec\_ad. The mean-gain criteria use the mean over mvtec12 and mpdd. Interval: paired bootstrap 95\,\% interval of the gain over PriMuS (Table~\ref{tab:h_v_diff}).}\label{tab:h_v_criteria}
\footnotesize
\begin{tabular}{@{}>{\raggedright\arraybackslash}p{0.36\linewidth}>{\raggedright\arraybackslash}p{0.29\linewidth}>{\raggedright\arraybackslash}p{0.29\linewidth}@{}}
\toprule
Criterion & V1 & V2 \\
\midrule
\multicolumn{3}{@{}l}{\textit{Natural batch}} \\
(a) At least PriMuS $-$ 0.5 points on every set & Not met ($-$2.50, $-$1.11, $-$0.81, $-$0.14) & Not met ($-$2.52, $-$1.53, $-$0.39, $-$0.35) \\
\midrule
\multicolumn{3}{@{}l}{\textit{Anomalous only}} \\
(b) Mean gain at least +2 points & Not met ($-$0.35) & Not met (+0.15) \\
(b) At least $B$ on every set & Met (+6.94, +9.17, +1.52, +3.02) & Met (+6.91, +9.01, +2.56, +2.83) \\
(c) Interval of the gain above 0 on at least 2 of mvtec12, visa and mpdd & Not met (1 of 3) & Not met (1 of 3) \\
\midrule
\multicolumn{3}{@{}l}{\textit{Repeated defect}} \\
(b) Mean gain at least +2 points & Not met ($-$0.40) & Not met ($-$0.28) \\
(b) At least $B$ on every set & Met (+7.63, +9.17, +6.00, +3.20) & Met (+7.28, +9.01, +6.59, +3.00) \\
(c) Interval of the gain above 0 on at least 2 of mvtec12, visa and mpdd & Not met (1 of 3) & Not met (1 of 3) \\
\midrule
All criteria & Not met & Not met \\
\bottomrule
\end{tabular}
\end{table}
\subsection{History disclosure}\label{sec:disclosure}
The main preregistration lists \NHistory{} disclosure items that must accompany the paper: rejected variants, the learned clean-reference selector, oracle headroom, the selection budget on DEV labels, the spent MPDD set, metric re-computation and checkpoint provenance.
Items H1 to H\NHistory{} below are edited for readability.
Internal process names are replaced by their roles (for example ``independent methodological review'' and ``study coordinator''), and working labels (draft versions, review rounds, iteration and experiment numbers, file paths) are removed.
The content and every number are unchanged.
Bracketed notes marked ``Note added in this supplement'' are not part of the locked text.
The DEV numbers of these items come from the development prototype ($K$ = all) unless stated.
The verbatim locked text is part of the main preregistration (SHA-256 \texttt{\PreregShaShort}\ldots), which is available on request.
\begin{enumerate}[label=H\arabic*.,leftmargin=2.6em]\footnotesize\setlength{\itemsep}{1pt}
\item The variant of $B$ (a global pass at 1024 pixels and $3\times3$ tiles on a 2048-pixel canvas) was chosen on the source development split (MVTec AD and VisA, images with index $i \bmod 3 = 1$).
Flip test-time augmentation and multi-resolution ensembles were tried on the same split and rejected.
\item A learned clean-reference selector (CSR) was developed.
On the MPDD outer test it gained +1.57\,pp (pass, single seed), but the 5-seed source ensemble failed (VisA +0.28, below the criterion; pcb4 $-$2.9), and the selector was excluded.
\item An independent methodological review recommended stopping the selector branch.
The authors continued it, and its later failure confirmed the recommendation.
\item A DINOv2 cleanliness probe (no-go) and a query-conditioned cross-backbone verification (failed on all rules) were tested on the source split only.
\item Oracle clean-reference gains with \emph{intra}-image references (+9.2\,pp MVTec AD, +5.6\,pp VisA, +9.2\,pp MPDD) showed headroom that no tested label-free selector captured.
\item An earlier draft of the preregistration ($B$ against RADIO-768, $B$ only) was source-tested but never locked, and no sealed run was made under it.
The main preregistration replaced the primary method after the method search; $B$ against RADIO-768 is now descriptive.
\item Method-search diagnostics (DEV): scale selection is a dead end.
The per-category oracle over the blend weight gains +0.7 to +1.5\,pp and the oracle over all cached scale variants +1.3 to +2.0\,pp, and parameter-free pixel rules stay within 0.4\,pp of $B$.
AnomalyCLIP and AnomalyVFM-DINOv2 maps are not complementary to $B$ ($-$3.8 to +2.1\,pp).
\item Cross-image against intra-image references: all earlier reference and self-reference experiments matched tokens within one image, where the nearest references of a defect token lie in the same defect.
Cross-image mutual scoring over the unlabeled test batch had not been tried before the method search.
Without any selector it recovers most of the oracle headroom (remaining oracle gap about 1\,pp on MVTec AD and VisA and about 5\,pp on MPDD).
\item DEV results of the locked configuration (exact evaluator, macro AU-PRO@0.05): mvtec12 0.840, visa 0.854, mpdd 0.804 and mvtec\_ad 0.917, against $B$ 0.738 / 0.735 / 0.730 / 0.885.
Paired bootstrap PriMuS $-$ $B$: +10.2 [9.1, 11.3], +11.9 [10.4, 13.6], +7.4 [6.0, 9.0] and +3.2 [2.4, 4.2]\,pp.
These DEV numbers were obtained with development test labels and are not held-out estimates.
[Note added in this supplement: these values were computed with the development prototype, with all other images of the category as references ($K$ = all).
The locked implementation ($K=64$ pool, seed 0) gives 0.8383 / 0.8531 / 0.8031 / 0.9176 (Table~\ref{tab:fu_ablation}).]
\item The leave-one-group-out numbers (+8.8 / +9.8 / +7.4\,pp) come from a \emph{retrospective} leave-one-group-out configuration selection on DEV.
The method and both grids were designed after inspecting all groups, and the ``untuned default'' followed a first comparison on mvtec12.
This is not an independent held-out validation; the only clean test is the sealed evaluation.
\item The 4-depth mutual map alone (no prior) scores 0.827 / 0.808 / 0.764 / 0.877: the transductive branch carries most of the gain, and the prior adds +1.3 to +4.6\,pp.
The DoRA-fine-tuned last layer is the worst depth for matching.
[Note added in this supplement: prototype values ($K$ = all); with the locked implementation, $M_4$ alone gives 0.8243 / 0.8047 / 0.7617 / 0.8763 (Table~\ref{tab:fu_ablation}, group Branches).]
\item The predeclared contamination-robust variants V1 (soft reference weighting by the prior) and V2 (V1 plus trimmed aggregation) failed all predeclared DEV criteria (natural batch $-$0.1 to $-$2.5\,pp; stress gain only on MPDD).
As predeclared, no further variant was tried.
PriMuS has no contamination-robust mechanism.
With a 12-image pool on MPDD it falls from 0.860 (clean) to 0.724 (100\,\% anomalous references), below $B$ at 0.730, while mvtec12, visa and mvtec\_ad lose at most about 2.5\,pp.
[Note added in this supplement: both variants met the criterion ``at least $B$ on every set'' under both stress conditions and failed the other criteria, so the combined criterion failed (Table~\ref{tab:h_v_criteria}).]
\item Other negative results on DEV: hard masking of reference tokens by the prior, score-space debiasing, prior-guided reference-image selection (helps MPDD, hurts VisA and MVTec AD), $r=3$ local aggregation on last-layer tokens, image-score rank fusion (hurts MPDD) and token purification (+0.1 to +0.7\,pp, not adopted).
\item Selection budget on DEV test labels: about 20 inference variants of $B$ and, for the transductive method, more than 100 configurations (44-configuration last-layer grid, 16-configuration multi-depth grid, about 35 ablation and robustness rows, single-depth rows, pool sizes $K$ = 16, 32, 64 and all, and the two predeclared robust variants), plus scale and complementarity oracles.
The sets mvtec12, visa, mvtec\_ad (bottle, carpet, screw) and mpdd are all DEV.
\item MPDD is spent: it was the outer test of the selector branch and was inspected during the method search (the head-selection idea was first seen to help there).
It is DEV only and not part of any held-out claim.
\item An early fast AU-PRO formula was found to be non-equivalent to the reference implementation under ties (counterexample from the independent review).
All headline DEV numbers were recomputed with the exact reference evaluator (maximum category difference $2.2\times10^{-5}$, no change at the fourth decimal).
\item Official transductive baselines on DEV under our manifests and evaluator (macro AU-PRO@0.05; mvtec12 / visa / mpdd / mvtec\_ad): MuSc-V2, RGB only (DINO ViT-B/8, 224), 0.730 / 0.609 / 0.612 / 0.831; MuSc (CLIP ViT-L/14-336, 518), 0.7905 / 0.722 / 0.694 / 0.828.
An unofficial MuSc-style re-implementation used during the search gave 0.801 / 0.708 / 0.701 / 0.817.
\item Implementation changes between the prototype and the locked code, all decided on DEV: a seeded 64-reference pool for $N>65$; median/IQR over all pixels instead of strided pixels; a prior-only fallback below 8 references; and a GPU-memory gate (tokens above 1.5\,GB per depth stay on the CPU; identical arithmetic).
The first PriMuS source test ran on pre-final code (before PriMuS-var and the memory gate) and was repeated with the final files.
\item PriMuS needs one extra forward pass for the tokens (image squashed to $768\times768$ pixels) in addition to the 10 forward passes of the prior: it uses one backbone, not one forward pass.
\item Sealed-set file names and the official split file were read, including per-category image counts and anomalous fractions, and for the integrity inventory also file sizes and modification times.
No image or mask was decoded or viewed before the lock.
\item Before the lock (approved by the study coordinator before execution), the sealed image and mask files listed in the manifest were read once as raw bytes on the development machine, to compute per-file SHA-256 values and to build byte-copy tar archives for the transfer to the run machine.
Nothing was decoded, no pixel statistic was computed, and no sealed file left the development machine before the lock.
The only sealed-derived quantities known before the lock remain file names, counts, sizes and modification times, and these hashes.
\item PriMuS and $B$ use the released AnomalyVFM-RADIO checkpoint, whose training data are as stated by its authors (synthetic).
An overlap with the sealed sets is not excluded by us and is disclosed.
\item Baselines use their official preprocessing and released weights; hardware, run time and peak memory are reported per method.
\end{enumerate}

\subsection{Evidence for the evaluation-practice problem}\label{sec:mv_evidence}
The introduction and Section~8.5 of the main text motivate the preregistered protocol with evidence from other fields.
The development of PriMuS itself produced two direct examples.
\begin{itemize}
\item \textbf{Reversed sign.} An earlier candidate method, a learned head on frozen DINOv2 features, was ahead of its strongest comparator by 0.069 in mean AU-PRO@0.05 on the two development folds on which it had been designed (0.622 against 0.553).
In a locked confirmation on 12 MVTec AD categories that had not been used, it was behind the same comparator by 0.056 (0.597 against 0.652; 95\,\% bootstrap interval of the difference $[-0.1105, +0.0041]$).
The predeclared outcome was ``no confirmed advantage''.
\item \textbf{Systematic optimism.} In the retrospective leave-one-group-out selection on the DEV sets, the configuration chosen on the other groups was 0.1 to 2.1 points below the best configuration of the held-out group itself (Table~\ref{tab:h_logo}).
Choosing on the reported set would have overstated the result by that amount.
\end{itemize}
Both examples support evaluating a locked method once on data that played no role in its design, as was done for PriMuS.

\section{Follow-up experiments on the development sets (locked implementation)}\label{sec:followup}
All experiments of this section run the unchanged locked implementation on the four DEV sets; the sealed sets are not run again.
Because the DEV sets were used to design PriMuS, these numbers are not held-out estimates.

\subsection{Multi-seed analysis}\label{sec:seed}
PriMuS trains no weights, and its only source of randomness is the seeded reference pool, which is used when $N-1>\HpK$ (\MsNdep{} of the 33 DEV categories).
The locked method was run again with pool seeds 0 to 4 (seed 0 is the locked configuration) on full category batches (Table~\ref{tab:fu_multiseed}).
The sample standard deviation of the macro AU-PRO@0.05 over the seeds is at most \MsSdMax{} on a DEV set (range at most \MsRangeMax), and \MsMeanAll{} $\pm$ \MsSdAll{} over all 33 categories.
The largest per-category standard deviation is \MsCatSdMax{} (\MsCatSdMaxName).
Image AUROC does not depend on the seed, because it is the head score of the prior.
The analysis varies only the pool seed, not the batch; Section~\ref{sec:batchsplit} varies the batch.
\begin{table}[!htbp]
\centering
\caption[Multi-seed analysis of the locked PriMuS on the DEV sets]{\textbf{Multi-seed analysis of the locked PriMuS on the DEV sets.} Reference-pool seeds 0 to 4 (seed 0 is the locked configuration), full category batches. Upper block: category-macro AU-PRO@0.05 per seed; all (33): macro over all 33 DEV categories. Middle block: secondary metrics, mean $\pm$ sample sd over the 5 seeds. Seed-dependent categories are those with $N-1>64$ test images (seeded random pool); the others use all other images and do not depend on the seed. DEV, not held out.}\label{tab:fu_multiseed}
\footnotesize
\setlength{\tabcolsep}{4pt}
\begin{tabular}{@{}lrrrrr@{}}
\toprule
 & mvtec12 & visa & mpdd & mvtec\_ad & all (33) \\
\midrule
Seed 0 (locked) & 0.8383 & 0.8531 & 0.8031 & 0.9176 & 0.8445 \\
Seed 1 & 0.8397 & 0.8532 & 0.8037 & 0.9166 & 0.8451 \\
Seed 2 & 0.8399 & 0.8530 & 0.8038 & 0.9160 & 0.8450 \\
Seed 3 & 0.8392 & 0.8531 & 0.8039 & 0.9164 & 0.8448 \\
Seed 4 & 0.8395 & 0.8533 & 0.8034 & 0.9181 & 0.8451 \\
\midrule
Mean & 0.8393 & 0.8531 & 0.8036 & 0.9169 & 0.8449 \\
Sample sd & 0.0006 & 0.0001 & 0.0003 & 0.0009 & 0.0002 \\
Max $-$ min & 0.0016 & 0.0002 & 0.0007 & 0.0020 & 0.0006 \\
\midrule
AU-PRO@0.30, mean $\pm$ sd & 0.9446 $\pm$ 0.0003 & 0.9590 $\pm$ 0.0002 & 0.9594 $\pm$ 0.0001 & 0.9829 $\pm$ 0.0002 & 0.9560 $\pm$ 0.0001 \\
P-AP, mean $\pm$ sd & 0.5985 $\pm$ 0.0011 & 0.4679 $\pm$ 0.0013 & 0.4791 $\pm$ 0.0005 & 0.7805 $\pm$ 0.0008 & 0.5458 $\pm$ 0.0008 \\
P-AUROC, mean $\pm$ sd & 0.9615 $\pm$ 0.0004 & 0.9841 $\pm$ 0.0002 & 0.9832 $\pm$ 0.0001 & 0.9927 $\pm$ 0.0000 & 0.9765 $\pm$ 0.0002 \\
I-AUROC, mean $\pm$ sd & 0.9547 $\pm$ 0.0000 & 0.9365 $\pm$ 0.0000 & 0.8559 $\pm$ 0.0000 & 0.9841 $\pm$ 0.0000 & 0.9328 $\pm$ 0.0000 \\
\midrule
Seed-dependent categories & 11/12 & 12/12 & 4/6 & 3/3 & 30/33 \\
Largest category sd & 0.0064 (cable) & 0.0047 (pcb4) & 0.0020 (bracket\_brown) & 0.0024 (screw) &  \\
\bottomrule
\end{tabular}
\end{table}

\subsection{Ablation}\label{sec:abl}
Each factor is varied around the locked configuration, one at a time (pool seed 0, full category batches).
Early stopping does not apply because nothing is trained.
Tables~\ref{tab:fu_ablation} (AU-PRO@0.05) and \ref{tab:fu_ablation_pap} (pixel AP) give all settings.
Relative to the locked configuration, the AU-PRO@0.05 changes by the following ranges over the four DEV sets, in points:
\begin{itemize}
\item branches: $B$ alone \AblBRng, $M_4$ alone \AblMRng;
\item fusion weight: $w=0.5$ \AblWhalfRng, $w=1$ \AblWoneRng, $w=4$ \AblWfourRng;
\item hooked blocks: block 24 alone \AblLastRng, blocks \{12, 18, 24\} \AblThreeRng;
\item lowest fraction: $x=0.1$ \AblXloRng, $x=0.5$ \AblXhiRng;
\item pool size: $K=16$ \AblKsixteenRng, all other images \AblKallRng;
\item standardization: mean/std \AblMeanstdRng;
\item prior: r1024 global prior instead of $B$ in the fusion \AblGlobalRng;
\item token resolution: 512 \AblTokLoRng, 1024 \AblTokHiRng.
\end{itemize}
Some settings are higher than the locked configuration on some sets (for example $w=4$ and mean/std standardization on mvtec12).
The locked values were fixed before these runs and are not changed.
In pixel AP, $M_4$ alone is above the fusion on mvtec12 (Table~\ref{tab:fu_ablation_pap}).
Earlier prototype ablations are in Section~\ref{sec:history}.

\begin{table}[!htbp]
\centering
\caption[Ablation of the locked PriMuS on the DEV sets: AU-PRO@0.05]{\textbf{Ablation of the locked PriMuS on the DEV sets: category-macro AU-PRO@0.05.} One factor is changed at a time. In parentheses: difference to the locked configuration in points (bold: locked configuration, reference-pool seed 0, full category batch). The rows are computed from all-pairs token-similarity tensors with the method's own pool, upsampling and standardization functions. The locked row reproduces the output of the locked fusion function: the maximum absolute difference of the float16 maps over all categories is 0.03125, one float16 unit in the last place for $32\le|S|<64$ (maps are stored in float16). The image score (prior head score) is the same for every setting. DEV, not held out.}\label{tab:fu_ablation}
\footnotesize
\setlength{\tabcolsep}{5pt}
\begin{tabular}{@{}lrrrr@{}}
\toprule
Setting & mvtec12 & visa & mpdd & mvtec\_ad \\
\midrule
\multicolumn{5}{@{}l}{\textit{Branches}} \\
\quad $B$ only (prior, per image) & 0.7381 ($-$10.0) & 0.7348 ($-$11.8) & 0.7298 ($-$7.3) & 0.8846 ($-$3.3) \\
\quad $M_4$ only (mutual, 4 depths) & 0.8243 ($-$1.4) & 0.8047 ($-$4.8) & 0.7617 ($-$4.1) & 0.8763 ($-$4.1) \\
\quad $z(B)+2\,z(M_4)$ \textit{(locked)} & \textbf{0.8383} & \textbf{0.8531} & \textbf{0.8031} & \textbf{0.9176} \\
\multicolumn{5}{@{}l}{\textit{Fusion weight $w$}} \\
\quad $w=0.5$ & 0.7806 ($-$5.8) & 0.8256 ($-$2.8) & 0.7685 ($-$3.5) & 0.9029 ($-$1.5) \\
\quad $w=1$ & 0.8105 ($-$2.8) & 0.8495 ($-$0.4) & 0.7876 ($-$1.6) & 0.9117 ($-$0.6) \\
\quad $w=2$ \textit{(locked)} & \textbf{0.8383} & \textbf{0.8531} & \textbf{0.8031} & \textbf{0.9176} \\
\quad $w=4$ & 0.8535 (+1.5) & 0.8436 ($-$1.0) & 0.8085 (+0.5) & 0.9183 (+0.1) \\
\multicolumn{5}{@{}l}{\textit{Hooked blocks}} \\
\quad \{24\} & 0.8376 ($-$0.1) & 0.8132 ($-$4.0) & 0.7871 ($-$1.6) & 0.9091 ($-$0.9) \\
\quad \{18, 24\} & 0.8412 (+0.3) & 0.8361 ($-$1.7) & 0.7897 ($-$1.3) & 0.9157 ($-$0.2) \\
\quad \{12, 18, 24\} & 0.8419 (+0.4) & 0.8472 ($-$0.6) & 0.7955 ($-$0.8) & 0.9185 (+0.1) \\
\quad \{6, 12, 18, 24\} \textit{(locked)} & \textbf{0.8383} & \textbf{0.8531} & \textbf{0.8031} & \textbf{0.9176} \\
\multicolumn{5}{@{}l}{\textit{Lowest fraction $x$}} \\
\quad $x=0.1$ & 0.8316 ($-$0.7) & 0.8524 ($-$0.1) & 0.7849 ($-$1.8) & 0.9200 (+0.2) \\
\quad $x=0.3$ \textit{(locked)} & \textbf{0.8383} & \textbf{0.8531} & \textbf{0.8031} & \textbf{0.9176} \\
\quad $x=0.5$ & 0.8364 ($-$0.2) & 0.8520 ($-$0.1) & 0.8119 (+0.9) & 0.9155 ($-$0.2) \\
\multicolumn{5}{@{}l}{\textit{Reference-pool size $K$ (seed 0)}} \\
\quad $K=16$ & 0.8353 ($-$0.3) & 0.8509 ($-$0.2) & 0.7945 ($-$0.9) & 0.9162 ($-$0.1) \\
\quad $K=32$ & 0.8378 ($-$0.1) & 0.8532 (+0.0) & 0.8020 ($-$0.1) & 0.9147 ($-$0.3) \\
\quad $K=64$ \textit{(locked)} & \textbf{0.8383} & \textbf{0.8531} & \textbf{0.8031} & \textbf{0.9176} \\
\quad all other images & 0.8399 (+0.2) & 0.8540 (+0.1) & 0.8037 (+0.1) & 0.9170 ($-$0.1) \\
\multicolumn{5}{@{}l}{\textit{Standardization}} \\
\quad median / IQR \textit{(locked)} & \textbf{0.8383} & \textbf{0.8531} & \textbf{0.8031} & \textbf{0.9176} \\
\quad mean / std & 0.8509 (+1.3) & 0.8573 (+0.4) & 0.8119 (+0.9) & 0.9174 ($-$0.0) \\
\multicolumn{5}{@{}l}{\textit{Prior}} \\
\quad r1024 global only, alone & 0.7166 ($-$12.2) & 0.6911 ($-$16.2) & 0.6770 ($-$12.6) & 0.8724 ($-$4.5) \\
\quad $B$ (global + tiles), alone & 0.7381 ($-$10.0) & 0.7348 ($-$11.8) & 0.7298 ($-$7.3) & 0.8846 ($-$3.3) \\
\quad $z(\mathrm{r1024\ global})+2\,z(M_4)$ & 0.8284 ($-$1.0) & 0.8531 ($-$0.0) & 0.7834 ($-$2.0) & 0.9131 ($-$0.5) \\
\quad $z(B)+2\,z(M_4)$ \textit{(locked)} & \textbf{0.8383} & \textbf{0.8531} & \textbf{0.8031} & \textbf{0.9176} \\
\multicolumn{5}{@{}l}{\textit{Token input resolution of the mutual branch}} \\
\quad 512 ($32\times32$ tokens) & 0.8345 ($-$0.4) & 0.8196 ($-$3.4) & 0.7849 ($-$1.8) & 0.9155 ($-$0.2) \\
\quad 768 ($48\times48$) \textit{(locked)} & \textbf{0.8383} & \textbf{0.8531} & \textbf{0.8031} & \textbf{0.9176} \\
\quad 1024 ($64\times64$) & 0.8398 (+0.2) & 0.8684 (+1.5) & 0.8061 (+0.3) & 0.9174 ($-$0.0) \\
\bottomrule
\end{tabular}
\end{table}
\begin{table}[!htbp]
\centering
\caption[Ablation of the locked PriMuS on the DEV sets: pixel AP]{\textbf{Ablation of the locked PriMuS on the DEV sets: category-macro pixel AP.} Same settings and notation as Table~\ref{tab:fu_ablation}. DEV, not held out.}\label{tab:fu_ablation_pap}
\footnotesize
\setlength{\tabcolsep}{5pt}
\begin{tabular}{@{}lrrrr@{}}
\toprule
Setting & mvtec12 & visa & mpdd & mvtec\_ad \\
\midrule
\multicolumn{5}{@{}l}{\textit{Branches}} \\
\quad $B$ only (prior, per image) & 0.4676 ($-$12.9) & 0.3199 ($-$14.6) & 0.4271 ($-$5.2) & 0.7229 ($-$5.8) \\
\quad $M_4$ only (mutual, 4 depths) & 0.6380 (+4.1) & 0.3685 ($-$9.8) & 0.3402 ($-$13.9) & 0.6363 ($-$14.4) \\
\quad $z(B)+2\,z(M_4)$ \textit{(locked)} & \textbf{0.5971} & \textbf{0.4661} & \textbf{0.4790} & \textbf{0.7805} \\
\multicolumn{5}{@{}l}{\textit{Fusion weight $w$}} \\
\quad $w=0.5$ & 0.5164 ($-$8.1) & 0.4021 ($-$6.4) & 0.4536 ($-$2.5) & 0.7546 ($-$2.6) \\
\quad $w=1$ & 0.5518 ($-$4.5) & 0.4463 ($-$2.0) & 0.4683 ($-$1.1) & 0.7697 ($-$1.1) \\
\quad $w=2$ \textit{(locked)} & \textbf{0.5971} & \textbf{0.4661} & \textbf{0.4790} & \textbf{0.7805} \\
\quad $w=4$ & 0.6374 (+4.0) & 0.4486 ($-$1.7) & 0.4640 ($-$1.5) & 0.7809 (+0.0) \\
\multicolumn{5}{@{}l}{\textit{Hooked blocks}} \\
\quad \{24\} & 0.6123 (+1.5) & 0.3977 ($-$6.8) & 0.4610 ($-$1.8) & 0.7623 ($-$1.8) \\
\quad \{18, 24\} & 0.6062 (+0.9) & 0.4355 ($-$3.1) & 0.4690 ($-$1.0) & 0.7729 ($-$0.8) \\
\quad \{12, 18, 24\} & 0.6040 (+0.7) & 0.4562 ($-$1.0) & 0.4754 ($-$0.4) & 0.7788 ($-$0.2) \\
\quad \{6, 12, 18, 24\} \textit{(locked)} & \textbf{0.5971} & \textbf{0.4661} & \textbf{0.4790} & \textbf{0.7805} \\
\multicolumn{5}{@{}l}{\textit{Lowest fraction $x$}} \\
\quad $x=0.1$ & 0.5845 ($-$1.3) & 0.4779 (+1.2) & 0.4388 ($-$4.0) & 0.7813 (+0.1) \\
\quad $x=0.3$ \textit{(locked)} & \textbf{0.5971} & \textbf{0.4661} & \textbf{0.4790} & \textbf{0.7805} \\
\quad $x=0.5$ & 0.5953 ($-$0.2) & 0.4572 ($-$0.9) & 0.4888 (+1.0) & 0.7792 ($-$0.1) \\
\multicolumn{5}{@{}l}{\textit{Reference-pool size $K$ (seed 0)}} \\
\quad $K=16$ & 0.5938 ($-$0.3) & 0.4540 ($-$1.2) & 0.4617 ($-$1.7) & 0.7789 ($-$0.2) \\
\quad $K=32$ & 0.5961 ($-$0.1) & 0.4626 ($-$0.3) & 0.4754 ($-$0.4) & 0.7798 ($-$0.1) \\
\quad $K=64$ \textit{(locked)} & \textbf{0.5971} & \textbf{0.4661} & \textbf{0.4790} & \textbf{0.7805} \\
\quad all other images & 0.5985 (+0.1) & 0.4702 (+0.4) & 0.4791 (+0.0) & 0.7811 (+0.1) \\
\multicolumn{5}{@{}l}{\textit{Standardization}} \\
\quad median / IQR \textit{(locked)} & \textbf{0.5971} & \textbf{0.4661} & \textbf{0.4790} & \textbf{0.7805} \\
\quad mean / std & 0.6365 (+3.9) & 0.4604 ($-$0.6) & 0.4785 ($-$0.0) & 0.7740 ($-$0.6) \\
\multicolumn{5}{@{}l}{\textit{Prior}} \\
\quad r1024 global only, alone & 0.4636 ($-$13.3) & 0.2921 ($-$17.4) & 0.3764 ($-$10.3) & 0.7097 ($-$7.1) \\
\quad $B$ (global + tiles), alone & 0.4676 ($-$12.9) & 0.3199 ($-$14.6) & 0.4271 ($-$5.2) & 0.7229 ($-$5.8) \\
\quad $z(\mathrm{r1024\ global})+2\,z(M_4)$ & 0.6002 (+0.3) & 0.4486 ($-$1.7) & 0.4403 ($-$3.9) & 0.7638 ($-$1.7) \\
\quad $z(B)+2\,z(M_4)$ \textit{(locked)} & \textbf{0.5971} & \textbf{0.4661} & \textbf{0.4790} & \textbf{0.7805} \\
\multicolumn{5}{@{}l}{\textit{Token input resolution of the mutual branch}} \\
\quad 512 ($32\times32$ tokens) & 0.5961 ($-$0.1) & 0.4510 ($-$1.5) & 0.4712 ($-$0.8) & 0.7765 ($-$0.4) \\
\quad 768 ($48\times48$) \textit{(locked)} & \textbf{0.5971} & \textbf{0.4661} & \textbf{0.4790} & \textbf{0.7805} \\
\quad 1024 ($64\times64$) & 0.5990 (+0.2) & 0.4729 (+0.7) & 0.4797 (+0.1) & 0.7815 (+0.1) \\
\bottomrule
\end{tabular}
\end{table}

\subsection{Batch composition}\label{sec:batchsplit}
Each DEV category is split into random disjoint sub-batches of target size $b\in\{16,32,64\}$ with three partition seeds.
Every sub-batch is scored by the unchanged locked fusion with its own reference pool, statistics and fallback, and the maps of all sub-batches of a category are evaluated together (Table~\ref{tab:fu_batchsplit}).
With $b\ge32$ the macro AU-PRO@0.05 is at most \BsGeMaxDrop{} points below the full category batch on every DEV set (P-AP at most \BsGeMaxDropPap{} points).
The AU-PRO@0.05 drops by more than 0.01 in \BsCatsThirtyTwo{} categories with $b=32$ and in \BsCatsSixtyFour{} with $b=64$.
With $b=16$ the drop is larger: \BsSixteenLo{} to \BsSixteenHi{} points in AU-PRO@0.05 and \BsSixteenPapLo{} to \BsSixteenPapHi{} points in P-AP, with \BsCatsSixteen{} categories dropping by more than 0.01.
At this size some sub-batches have only 8 images and fall back to the prior alone (\BsFallback{} sub-batches).
These results describe the DEV categories and the tested sizes only.
They are not held out, they do not test batches with a different anomaly share or with recurring defects (Section~\ref{sec:mv_streams}), and they do not establish stability in deployment.
\begin{table}[!htbp]
\centering
\caption[Batch composition on the DEV sets (locked implementation)]{\textbf{Batch composition on the DEV sets (locked implementation).} Each category is split into random disjoint sub-batches of target size $b$ (partition seeds 0, 1 and 2; a last sub-batch smaller than $b/2$ is merged into the previous one). Every sub-batch is scored by the unchanged locked fusion with its own reference pool, its own median/IQR statistics and the prior-only fallback below 8 references, and the maps of all sub-batches of a category are evaluated together. Category macro, mean $\pm$ sample sd over the partition seeds; in parentheses the difference to the full category batch (the locked run, pool seed 0) in points. Image AUROC (prior head score) does not depend on the batch. DEV, not held out.}\label{tab:fu_batchsplit}
\footnotesize
\setlength{\tabcolsep}{3.5pt}
\begin{tabular}{@{}lrrrr@{}}
\toprule
Batch & mvtec12 & visa & mpdd & mvtec\_ad \\
\midrule
\multicolumn{5}{@{}l}{\textit{AU-PRO@0.05}} \\
\quad Full category batch \textit{(locked)} & \textbf{0.8383} & \textbf{0.8531} & \textbf{0.8031} & \textbf{0.9176} \\
\quad $b=16$ & 0.8323 $\pm$ 0.0058 ($-$0.6) & 0.8431 $\pm$ 0.0022 ($-$1.0) & 0.7894 $\pm$ 0.0025 ($-$1.4) & 0.9145 $\pm$ 0.0022 ($-$0.3) \\
\quad $b=32$ & 0.8373 $\pm$ 0.0011 ($-$0.1) & 0.8526 $\pm$ 0.0004 ($-$0.1) & 0.7979 $\pm$ 0.0016 ($-$0.5) & 0.9147 $\pm$ 0.0016 ($-$0.3) \\
\quad $b=64$ & 0.8384 $\pm$ 0.0006 (+0.0) & 0.8526 $\pm$ 0.0007 ($-$0.1) & 0.8030 $\pm$ 0.0006 ($-$0.0) & 0.9173 $\pm$ 0.0011 ($-$0.0) \\
\midrule
\multicolumn{5}{@{}l}{\textit{P-AP}} \\
\quad Full category batch \textit{(locked)} & \textbf{0.5971} & \textbf{0.4661} & \textbf{0.4790} & \textbf{0.7805} \\
\quad $b=16$ & 0.5823 $\pm$ 0.0110 ($-$1.5) & 0.4442 $\pm$ 0.0032 ($-$2.2) & 0.4588 $\pm$ 0.0071 ($-$2.0) & 0.7776 $\pm$ 0.0022 ($-$0.3) \\
\quad $b=32$ & 0.5943 $\pm$ 0.0018 ($-$0.3) & 0.4601 $\pm$ 0.0042 ($-$0.6) & 0.4737 $\pm$ 0.0029 ($-$0.5) & 0.7775 $\pm$ 0.0025 ($-$0.3) \\
\quad $b=64$ & 0.5965 $\pm$ 0.0017 ($-$0.1) & 0.4685 $\pm$ 0.0014 (+0.2) & 0.4783 $\pm$ 0.0011 ($-$0.1) & 0.7799 $\pm$ 0.0011 ($-$0.1) \\
\midrule
\multicolumn{5}{@{}l}{\textit{Categories whose seed-mean AU-PRO@0.05 drops by more than 0.01 (gains by more than 0.01)}} \\
\quad $b=16$ & 2/12 (0) & 4/12 (0) & 3/6 (0) & 0/3 (0) \\
\quad $b=32$ & 0/12 (0) & 0/12 (0) & 1/6 (0) & 0/3 (0) \\
\quad $b=64$ & 0/12 (0) & 0/12 (0) & 0/6 (0) & 0/3 (0) \\
\midrule
\multicolumn{5}{@{}l}{\textit{Sub-batches with the prior-only fallback / all sub-batches (3 seeds); mean sub-batch size}} \\
\quad $b=16$ & 0/252; 16.2 & 15/411; 15.8 & 0/87; 15.8 & 0/66; 16.4 \\
\quad $b=32$ & 0/126; 32.5 & 0/201; 32.3 & 0/39; 35.2 & 0/36; 30.0 \\
\quad $b=64$ & 0/66; 62.0 & 0/96; 67.6 & 0/24; 57.2 & 0/18; 60.0 \\
\bottomrule
\end{tabular}
\end{table}

\section{Further experiments on the development sets (defined after unsealing)}\label{sec:revision}
The experiments of this section were defined after the sealed results of the main preregistration were known.
They run the locked PriMuS implementation on the DEV sets only, so they are not held out.
The main text describes their design.
\subsection{Cost and quality of the two branches}\label{sec:rev_cost}
Table~\ref{tab:rev_costq} compares the cost and quality of the mutual map alone, PriMuS-global and PriMuS on the same batches (Section~7.6 of the main text).
\begin{table}[!htbp]
\centering
\caption[Cost and quality of the two branches per DEV set]{\textbf{Cost and quality of the two branches per DEV set.} One NVIDIA L4, same batches. Total time per image = per-image backbone passes + batch step (mutual scoring and fusion). PriMuS-global uses the r1024 global pass as its prior. Peak: allocated GPU memory. DEV, not held out.}\label{tab:rev_costq}
\footnotesize
\begin{tabular}{@{}llrrrrrr@{}}
\toprule
 & & \multicolumn{2}{c}{Quality} & \multicolumn{3}{c}{Time (s/img)} & Peak GPU \\
\cmidrule(lr){3-4}\cmidrule(lr){5-7}
Configuration & Set & AU-PRO@0.05 & P-AP & Total & Passes & Batch step & memory (MB) \\
\midrule
Mutual map alone & mvtec12 & 0.8243 & 0.6380 & 0.197 & 0.073 & 0.124 & 1932 \\
 & visa & 0.8047 & 0.3685 & 0.198 & 0.076 & 0.123 & 2084 \\
 & mpdd & 0.7617 & 0.3402 & 0.198 & 0.073 & 0.125 & 1634 \\
 & mvtec\_ad & 0.8763 & 0.6363 & 0.201 & 0.074 & 0.127 & 1900 \\
 & all (33) & 0.8105 & 0.4857 & 0.198 & 0.074 & 0.124 & 2084 \\
\midrule
PriMuS-global & mvtec12 & 0.8284 & 0.6002 & 0.334 & 0.209 & 0.125 & 1932 \\
 & visa & 0.8531 & 0.4486 & 0.341 & 0.220 & 0.122 & 2084 \\
 & mpdd & 0.7834 & 0.4403 & 0.333 & 0.206 & 0.127 & 1634 \\
 & mvtec\_ad & 0.9131 & 0.7638 & 0.336 & 0.208 & 0.128 & 1900 \\
 & all (33) & 0.8369 & 0.5308 & 0.338 & 0.214 & 0.124 & 2084 \\
\midrule
PriMuS & mvtec12 & 0.8383 & 0.5971 & 1.543 & 1.419 & 0.123 & 1932 \\
 & visa & 0.8531 & 0.4661 & 1.553 & 1.431 & 0.122 & 2084 \\
 & mpdd & 0.8031 & 0.4790 & 1.542 & 1.416 & 0.126 & 1634 \\
 & mvtec\_ad & 0.9176 & 0.7805 & 1.546 & 1.418 & 0.128 & 1900 \\
 & all (33) & 0.8445 & 0.5446 & 1.548 & 1.425 & 0.123 & 2084 \\
\bottomrule
\end{tabular}
\end{table}
\subsection{Simulated production batches and recurring defects}\label{sec:mv_streams}
The prototype pool experiment of Section~\ref{sec:history} uses pools of 12 images.
To quantify the risk for the locked method under conditions closer to a production line, every DEV category was turned into batches of 32 images.
Each batch combines normal images (test normals and the held-back normal images of the category) with anomalous images in one of two scenarios.
In the \emph{mixed} scenario, defects are drawn at random over all defect types, with an anomalous share of 12.5, 25 or 50\,\%.
In the \emph{recurring} scenario, all defects are of one type, as after a tool failure, with a share of 12.5, 25, 50 or 75\,\%.
Each setting has five random draws.
Labels are used only to build the batches and to score them, and VisA, which has a single defect label, enters the mixed scenario only.
Table~\ref{tab:streams} reports the batch-wise AU-PRO@0.05 of the prior alone and of PriMuS.

PriMuS is above the prior on average in every setting.
With mixed defects, its margin is 0.105 to 0.137, and it falls below the prior in 6 to 8\,\% of the batches.
With a recurring defect, the margin shrinks from 0.126 (one defect type at 12.5\,\%) to 0.038 and 0.039 (50 and 75\,\%), and PriMuS falls below the prior in 16 and 20\,\% of those batches.
Averaged per category, the gain of PriMuS over the prior stays above zero in every setting (category-cluster bootstrap, 10000 replicates; smallest: $+0.041$, 95\,\% interval $[0.016, 0.068]$, with one defect type at 50\,\%, 15 categories).
The risk named in the pool experiment is therefore real, but it concerns batches in which one defect type is frequent, and even there the average effect of the fusion stays positive.

Two label-free statistics were recorded per batch to test whether a monitor could switch to the prior-only mode.
They are the share of images that the prior flags (head score above 0.5) and the rank correlation between the image scores of the prior and of the mutual map.
Neither separates the batches in which PriMuS falls below the prior from the others.
Over 1625 batches (136 with PriMuS below the prior), the area under the ROC curve is 0.50 for the rank correlation and 0.45 for the flagged share, that is, chance level or worse.
A label-free monitor of this kind would not protect against recurring defects.

\begin{table}[!htbp]
\centering
\caption[Simulated production batches]{\textbf{Simulated production batches (DEV, locked PriMuS, batches of 32).} Mean batch-wise AU-PRO@0.05. Last column: share of batches in which PriMuS is below the prior alone. The recurring-defect settings use only defect types with enough images (75\,\%: 50 batches). DEV, not held out.}\label{tab:streams}
\footnotesize
\begin{tabular*}{\linewidth}{@{\extracolsep{\fill}}llcccc@{}}
\toprule
Scenario & Anomalous share & Batches & Prior alone & PriMuS & PriMuS below prior \\
\midrule
Mixed defects & 12.5\,\% & 165 & 0.773 & \textbf{0.910} & 7.9\,\% \\
 & 25\,\% & 165 & 0.768 & \textbf{0.895} & 6.1\,\% \\
 & 50\,\% & 160 & 0.759 & \textbf{0.864} & 5.6\,\% \\
\midrule
Recurring defect & 12.5\,\% & 405 & 0.769 & \textbf{0.895} & 5.4\,\% \\
 & 25\,\% & 405 & 0.760 & \textbf{0.860} & 6.7\,\% \\
 & 50\,\% & 275 & 0.843 & \textbf{0.881} & 16.4\,\% \\
 & 75\,\% & 50 & 0.850 & \textbf{0.889} & 20.0\,\% \\
\bottomrule
\end{tabular*}
\end{table}
\subsection{Fusion with other per-image priors}\label{sec:rev_fusion}
Table~\ref{tab:rev_generality} gives the per-set values and Table~\ref{tab:generality} the 33-category macros.
The fusion uses the rule and weight of PriMuS, and the priors are the saved maps of the official models (Section~7.7 of the main text).
\begin{table}[!htbp]
\centering
\caption[Fusion of the locked mutual map with other priors, per DEV set]{\textbf{Fusion of the locked mutual map with other per-image priors, per DEV set.} AU-PRO@0.05 and pixel AP of the prior alone and fused. Improved: categories in which the fusion improves AU-PRO@0.05. DEV, not held out.}\label{tab:rev_generality}
\footnotesize
\begin{tabular}{@{}llrrrrr@{}}
\toprule
 & & \multicolumn{2}{c}{AU-PRO@0.05} & \multicolumn{2}{c}{P-AP} & \\
\cmidrule(lr){3-4}\cmidrule(lr){5-6}
Prior & Set & Alone & Fused & Alone & Fused & Improved \\
\midrule
RADIO-768 & mvtec12 & 0.6850 & 0.8213 & 0.4513 & 0.6033 & 12/12 \\
 & visa & 0.6635 & 0.8509 & 0.2656 & 0.4444 & 12/12 \\
 & mpdd & 0.6475 & 0.7775 & 0.3539 & 0.4219 & 6/6 \\
 & mvtec\_ad & 0.8513 & 0.9079 & 0.6847 & 0.7565 & 3/3 \\
 & all (33) & 0.6855 & 0.8320 & 0.3873 & 0.5265 & 33/33 \\
\midrule
VCP-CLIP & mvtec12 & 0.6609 & 0.8555 & 0.4526 & 0.6652 & 12/12 \\
 & visa & 0.6776 & 0.8558 & 0.2982 & 0.4603 & 12/12 \\
 & mpdd & 0.5951 & 0.7434 & 0.2784 & 0.3782 & 6/6 \\
 & mvtec\_ad & 0.8003 & 0.8930 & 0.6413 & 0.7296 & 3/3 \\
 & all (33) & 0.6677 & 0.8386 & 0.3820 & 0.5444 & 33/33 \\
\midrule
WinCLIP & mvtec12 & 0.2566 & 0.8219 & 0.1587 & 0.6279 & 12/12 \\
 & visa & 0.2556 & 0.8130 & 0.0541 & 0.3690 & 12/12 \\
 & mpdd & 0.1799 & 0.7778 & 0.1394 & 0.3482 & 6/6 \\
 & mvtec\_ad & 0.3682 & 0.8668 & 0.2687 & 0.6476 & 3/3 \\
 & all (33) & 0.2524 & 0.8147 & 0.1271 & 0.4847 & 33/33 \\
\midrule
AnomalyCLIP & mvtec12 & 0.6129 & 0.6962 & 0.3155 & 0.3953 & 12/12 \\
 & visa & 0.6161 & 0.7840 & 0.2128 & 0.3241 & 12/12 \\
 & mpdd & 0.6209 & 0.7141 & 0.2812 & 0.3159 & 6/6 \\
 & mvtec\_ad & 0.7039 & 0.7720 & 0.4641 & 0.5147 & 3/3 \\
 & all (33) & 0.6238 & 0.7383 & 0.2854 & 0.3658 & 33/33 \\
\midrule
APRIL-GAN & mvtec12 & 0.6294 & 0.6639 & 0.3773 & 0.4256 & 11/12 \\
 & visa & 0.6180 & 0.7808 & 0.2561 & 0.4082 & 12/12 \\
 & mpdd & 0.5859 & 0.7177 & 0.2665 & 0.3525 & 6/6 \\
 & mvtec\_ad & 0.7383 & 0.7472 & 0.5101 & 0.5539 & 3/3 \\
 & all (33) & 0.6273 & 0.7237 & 0.3252 & 0.4176 & 32/33 \\
\midrule
AdaCLIP & mvtec12 & 0.6004 & 0.6522 & 0.3798 & 0.4311 & 12/12 \\
 & visa & 0.6820 & 0.6872 & 0.3144 & 0.3172 & 12/12 \\
 & mpdd & 0.5796 & 0.5834 & 0.2980 & 0.3012 & 6/6 \\
 & mvtec\_ad & 0.7603 & 0.7819 & 0.5601 & 0.5948 & 3/3 \\
 & all (33) & 0.6408 & 0.6642 & 0.3575 & 0.3810 & 33/33 \\
\midrule
Mutual map alone & all (33) & -- & 0.8105 & -- & 0.4857 & -- \\
\bottomrule
\end{tabular}
\end{table}
\begin{table}[!htbp]
\centering
\caption[Fusion of the locked mutual map with other priors: 33-category macros]{\textbf{Fusion of the locked mutual map with other per-image priors: 33-category macros.} Same fusion rule and weight as PriMuS; the priors are the saved maps of the official models. Mutual map alone: 0.811 (AU-PRO@0.05) and 0.486 (pixel AP). DEV, not held out.}\label{tab:generality}
\footnotesize
\begin{tabular*}{\linewidth}{@{\extracolsep{\fill}}lccccc@{}}
\toprule
 & \multicolumn{2}{c}{AU-PRO@0.05} & \multicolumn{2}{c}{Pixel AP} & Categories \\
\cmidrule(lr){2-3}\cmidrule(lr){4-5}
Prior $P$ & Alone & Fused & Alone & Fused & improved \\
\midrule
RADIO-768~\cite{anomalyvfm} & 0.685 & \textbf{0.832} & 0.387 & \textbf{0.527} & 33/33 \\
VCP-CLIP~\cite{vcpclip} & 0.668 & \textbf{0.839} & 0.382 & \textbf{0.544} & 33/33 \\
WinCLIP~\cite{winclip} & 0.252 & \textbf{0.815} & 0.127 & \textbf{0.485} & 33/33 \\
AnomalyCLIP~\cite{anomalyclip} & 0.624 & \textbf{0.738} & 0.285 & \textbf{0.366} & 33/33 \\
APRIL-GAN~\cite{aprilgan} & 0.627 & \textbf{0.724} & 0.325 & \textbf{0.418} & 32/33 \\
AdaCLIP~\cite{adaclip} & 0.641 & \textbf{0.664} & 0.358 & \textbf{0.381} & 33/33 \\
\bottomrule
\end{tabular*}
\end{table}
\subsection{Causal (no-wait) variant}\label{sec:rev_causal}
The causal variant scores each image at its arrival against the most recent 64 previous images of its category, and uses the prior alone while fewer than 8 are available.
The median and IQR are taken over the current window, and all other components and the weight are those of the locked PriMuS (Section~7.9 of the main text).
Table~\ref{tab:rev_causal} gives the results for three arrival orders.
\begin{table}[!htbp]
\centering
\caption[Causal (no-wait) variant per DEV set]{\textbf{Causal (no-wait) variant per DEV set.} Macro AU-PRO@0.05 for three arrival orders, against batch PriMuS and the prior alone. DEV, not held out.}\label{tab:rev_causal}
\footnotesize
\begin{tabular}{@{}lrrrrrr@{}}
\toprule
 & & \multicolumn{3}{c}{Causal, arrival order} & & \\
\cmidrule(lr){3-5}
Set & Categories & 0 & 1 & 2 & PriMuS (batch) & Prior alone \\
\midrule
mvtec12 & 12 & 0.8138 & 0.8213 & 0.8163 & 0.8383 & 0.7381 \\
visa & 12 & 0.8436 & 0.8353 & 0.8404 & 0.8531 & 0.7348 \\
mpdd & 6 & 0.7575 & 0.7667 & 0.7755 & 0.8031 & 0.7298 \\
mvtec\_ad & 3 & 0.9066 & 0.9110 & 0.9027 & 0.9176 & 0.8846 \\
all (33) & 33 & 0.8228 & 0.8246 & 0.8255 & 0.8445 & 0.7487 \\
\bottomrule
\end{tabular}
\end{table}
\subsection{Uncertainty of the follow-up quantities}\label{sec:rev_unc}
Table~\ref{tab:rev_ci} gives category-cluster bootstrap intervals for the follow-up quantities of Sections~\ref{sec:mv_streams} to \ref{sec:rev_causal}.
\begin{table}[!htbp]
\centering
\caption[Bootstrap intervals of the DEV follow-up quantities]{\textbf{Category-cluster bootstrap 95\,\% intervals of the DEV follow-up quantities.} 10000 replicates, seed 17. DEV, not held out.}\label{tab:rev_ci}
\footnotesize
\begin{tabular}{@{}lrlr@{}}
\toprule
Quantity & Value & 95\,\% interval & Categories \\
\midrule
\multicolumn{4}{@{}l}{\textit{Causal variant (Section~\ref{sec:rev_causal})}} \\
\quad Causal $-$ prior & 0.0756 & [0.0451, 0.1122] & 33 \\
\quad Batch $-$ causal & 0.0202 & [0.0126, 0.0298] & 33 \\
\quad Share of the batch gain kept by the causal variant & 0.7894 & [0.6496, 0.8796] & 33 \\
\midrule
\multicolumn{4}{@{}l}{\textit{Fusion with other per-image priors (Section~\ref{sec:rev_fusion})}} \\
\quad RADIO-768: fused $-$ prior alone & 0.1465 & [0.1083, 0.1905] & 33 \\
\quad RADIO-768: fused $-$ mutual map alone & 0.0215 & [0.0044, 0.0409] & 33 \\
\quad VCP-CLIP: fused $-$ prior alone & 0.1710 & [0.1333, 0.2116] & 33 \\
\quad VCP-CLIP: fused $-$ mutual map alone & 0.0281 & [0.0099, 0.0472] & 33 \\
\quad WinCLIP: fused $-$ prior alone & 0.5623 & [0.5043, 0.6177] & 33 \\
\quad WinCLIP: fused $-$ mutual map alone & 0.0042 & [$-$0.0061, 0.0149] & 33 \\
\quad AnomalyCLIP: fused $-$ prior alone & 0.1145 & [0.0783, 0.1529] & 33 \\
\quad AnomalyCLIP: fused $-$ mutual map alone & $-$0.0722 & [$-$0.1040, $-$0.0387] & 33 \\
\quad APRIL-GAN: fused $-$ prior alone & 0.0965 & [0.0652, 0.1301] & 33 \\
\quad APRIL-GAN: fused $-$ mutual map alone & $-$0.0868 & [$-$0.1366, $-$0.0400] & 33 \\
\quad AdaCLIP: fused $-$ prior alone & 0.0234 & [0.0118, 0.0368] & 33 \\
\quad AdaCLIP: fused $-$ mutual map alone & $-$0.1463 & [$-$0.1957, $-$0.0985] & 33 \\
\midrule
\multicolumn{4}{@{}l}{\textit{Simulated production batches of 32 (Section~\ref{sec:mv_streams})}} \\
\quad Mixed defects, 12.5\,\%: PriMuS $-$ prior & 0.1367 & [0.0928, 0.1871] & 33 \\
\quad Mixed defects, 25\,\%: PriMuS $-$ prior & 0.1277 & [0.0903, 0.1703] & 33 \\
\quad Mixed defects, 50\,\%: PriMuS $-$ prior & 0.1051 & [0.0735, 0.1433] & 32 \\
\quad Recurring defect, 12.5\,\%: PriMuS $-$ prior & 0.1252 & [0.0641, 0.2029] & 18 \\
\quad Recurring defect, 25\,\%: PriMuS $-$ prior & 0.0976 & [0.0531, 0.1517] & 18 \\
\quad Recurring defect, 50\,\%: PriMuS $-$ prior & 0.0410 & [0.0162, 0.0684] & 15 \\
\quad Recurring defect, 75\,\%: PriMuS $-$ prior & 0.0521 & [0.0107, 0.0930] & 6 \\
\bottomrule
\end{tabular}
\end{table}

\section{Preregistered replication on Real-IAD camera C2}\label{sec:c2supp}
This section documents the replication preregistration on camera C2 of Real-IAD (Sections~4.7 and 6.5 of the main text).
Tables and numbers come from the stored results of the three runs and of the derived mutual map.

\paragraph{Lock and data}
After the results of the main preregistration were known, a single-use replication of its primary comparison was preregistered on camera view C2 of Real-IAD, taken from the official multi-view test split (30 categories, \CtwoImages{} images, \CtwoAnom{} anomalous).
The SHA-256 of the lock record of the replication preregistration is \texttt{\CtwoLockSha}.
Only the official metadata (file names, splits and labels) was read before the lock.
The images were downloaded afterwards from the pinned revision of the dataset release, verified by checksum, and decoded only by the locked runs.
The 19 code files of the locked method and harness are byte-identical to those of the main preregistration.
The three runs share the code fingerprint \texttt{\CtwoCode} and the environment fingerprint \texttt{\CtwoEnv}.
C2 shows the same 30 categories as the single-view C1 split from another viewpoint.
It therefore tests the result under a change of viewpoint and image content, not on new categories.

\paragraph{Result}
PriMuS reached \CtwoPgms{} and $B$ \CtwoB{} (Table~9 of the main text).
The paired difference is \CtwoDiff{} with 95\,\% interval \CtwoCi{} (\CtwoReps{} replicates, seed \CtwoSeed).
Its 2.5\,\% quantile, \CtwoQ, is above zero, and the observed difference is above 0.010.
Preregistered outcome: \emph{\CtwoWording}.
PriMuS is above $B$ in \CtwoAbove{} of the 30 categories (Table~\ref{tab:c2_percat}).
PriMuS-global reached \CtwoGlobal{} and is above $B$ in \CtwoGlobalAbove{} categories.
It keeps \CtwoGlobalShare\,\% of the AU-PRO@0.05 gain and \CtwoGlobalShareAp\,\% of the pixel-AP gain of PriMuS over $B$, at \CtwoTimeRatio{} times the inference time of PriMuS.
The mutual map alone reached \CtwoMfour{}, slightly above PriMuS, but its pixel AP is below that of $B$.
This is the pattern of Real-IAD C1 (Section~\ref{sec:m4alone_supp}): region coverage comes from mutual scoring, and the prior adds pixel precision.

\paragraph{Recoveries}
The \CtwoRecovered{} runs each lost their machine once during inference, through a network outage of the run host.
They were resumed under the same lock by the preregistered recovery path, which reuses the committed categories and records the interrupted attempt.
No prediction was recomputed with other code.
\begin{table}[!htbp]
\centering
\caption[Real-IAD C2: per-category AU-PRO@0.05]{\textbf{Real-IAD C2: per-category AU-PRO@0.05 at original resolution.} $N$/an.: test images / anomalous images of the category. Bold: best of the four maps in the row (rounded ties share it). Last column: PriMuS $-$ $B$. Per-category values are descriptive; only the macro difference is confirmatory.}\label{tab:c2_percat}
\footnotesize
\begin{tabular*}{\linewidth}{@{\extracolsep{\fill}}lrrrrrr@{}}
\toprule
Category & $N$/an. & $B$ (prior) & PriMuS & PriMuS-global & $z(M_4)$ alone & PriMuS $-$ $B$ \\
\midrule
audiojack & 763/286 & 0.681 & 0.895 & 0.826 & \textbf{0.939} & +0.2137 \\
bottle\_cap & 757/323 & 0.939 & \textbf{0.981} & 0.978 & \textbf{0.981} & +0.0415 \\
button\_battery & 758/433 & 0.671 & 0.823 & 0.784 & \textbf{0.845} & +0.1522 \\
end\_cap & 761/444 & 0.641 & 0.866 & 0.844 & \textbf{0.930} & +0.2247 \\
eraser & 767/303 & 0.939 & \textbf{0.970} & 0.959 & 0.965 & +0.0309 \\
fire\_hood & 754/274 & 0.918 & \textbf{0.947} & 0.923 & 0.944 & +0.0294 \\
mint & 894/450 & 0.749 & \textbf{0.830} & 0.818 & 0.791 & +0.0806 \\
mounts & 760/317 & 0.920 & \textbf{0.949} & 0.919 & 0.896 & +0.0285 \\
pcb & 755/459 & 0.679 & 0.917 & 0.919 & \textbf{0.922} & +0.2377 \\
phone\_battery & 758/322 & 0.776 & \textbf{0.957} & 0.953 & 0.950 & +0.1816 \\
plastic\_nut & 751/249 & 0.828 & 0.964 & 0.959 & \textbf{0.967} & +0.1358 \\
plastic\_plug & 756/280 & 0.723 & \textbf{0.944} & 0.937 & 0.925 & +0.2210 \\
porcelain\_doll & 758/206 & 0.854 & \textbf{0.927} & 0.902 & 0.923 & +0.0732 \\
regulator & 771/236 & 0.748 & 0.894 & 0.867 & \textbf{0.908} & +0.1462 \\
rolled\_strip\_base & 761/506 & 0.867 & 0.968 & 0.949 & \textbf{0.970} & +0.1008 \\
sim\_card\_set & 757/404 & 0.959 & \textbf{0.971} & 0.961 & 0.951 & +0.0115 \\
switch & 764/367 & 0.466 & 0.740 & 0.747 & \textbf{0.961} & +0.2740 \\
tape & 770/222 & 0.952 & \textbf{0.978} & 0.975 & 0.975 & +0.0258 \\
terminalblock & 766/409 & 0.807 & \textbf{0.976} & 0.974 & 0.967 & +0.1689 \\
toothbrush & 756/461 & 0.667 & 0.699 & \textbf{0.704} & 0.620 & +0.0320 \\
toy & 755/415 & 0.573 & 0.809 & 0.800 & \textbf{0.852} & +0.2360 \\
toy\_brick & 754/308 & 0.763 & \textbf{0.767} & 0.699 & 0.670 & +0.0043 \\
transistor1 & 751/445 & 0.511 & 0.743 & 0.766 & \textbf{0.862} & +0.2317 \\
u\_block & 748/257 & 0.905 & \textbf{0.948} & 0.925 & 0.928 & +0.0429 \\
usb & 764/361 & 0.584 & 0.927 & 0.939 & \textbf{0.944} & +0.3432 \\
usb\_adaptor & 772/369 & 0.852 & \textbf{0.972} & 0.971 & 0.968 & +0.1204 \\
vcpill & 753/255 & 0.858 & \textbf{0.905} & 0.893 & 0.893 & +0.0471 \\
wooden\_beads & 783/224 & 0.705 & 0.792 & 0.730 & \textbf{0.875} & +0.0873 \\
woodstick & 750/141 & 0.899 & \textbf{0.914} & 0.894 & 0.864 & +0.0148 \\
zipper & 750/437 & 0.873 & 0.936 & \textbf{0.938} & 0.928 & +0.0629 \\
\midrule
\textbf{Macro} & 22917/10163 & 0.777 & 0.897 & 0.882 & 0.904 & +0.1200 \\
\bottomrule
\end{tabular*}
\end{table}

\section{Four further baselines on the sealed sets (baseline-extension preregistration)}\label{sec:v6supp}
AdaCLIP~\cite{adaclip}, VCP-CLIP~\cite{vcpclip}, AA-CLIP~\cite{aaclip} and AnomalyDINO-b~\cite{anomalydino} had been evaluated on the development sets only.
They were added to the sealed comparison under the baseline-extension preregistration (SHA-256 of the lock record beginning with \texttt{07ea91425daf}).
This analysis is descriptive.
PriMuS and $B$ were not run again: their stored maps and bootstrap statistics enter the paired comparisons, and no decision of the main or the replication preregistration changes.
Each method runs in its official configuration, with one start per method and set and recovery only under an identical run identity.
A configuration that does not fit the hardware is reported as not run, without a code change.
AdaCLIP was not declared for Real-IAD C2.
Tables~\ref{tab:v6_macro} and \ref{tab:v6_boot} give all metrics and the paired fixed-map comparisons.

\paragraph{Per category and per lighting variant}
Per category (Tables~\ref{tab:v6_mv_percat} to \ref{tab:v6_c2_percat}), AnomalyDINO-b is above PriMuS in four categories of each Real-IAD view: bottle\_cap, switch, toy and wooden\_beads on C1, and switch, toy, wooden\_beads and woodstick on C2.
The mutual map alone also exceeds PriMuS in all four categories on C1 and in three of the four on C2, all but woodstick (Tables~\ref{tab:m4percat} and \ref{tab:c2_percat}).
Among the vision--language methods, only VCP-CLIP on vial of MVTec AD~2 is above PriMuS (0.667 against 0.666).
On the four lighting variants present in all eight categories of MVTec AD~2, the three vision--language methods stay between 0.238 and 0.271 (Table~\ref{tab:v6_variants}), far below PriMuS and $B$.
As for the earlier methods, the variants present in fewer categories are not comparable.

\begin{table}[!htbp]
\centering
\caption[Four further baselines on the three sealed sets]{\textbf{Four further baselines on the three sealed sets (baseline-extension preregistration, descriptive).} Category macro of all metrics; AU-PRO@0.05 at original mask resolution, all other pixel metrics at long side 512. PriMuS, $B$ and MuSc: earlier sealed runs (main and replication preregistrations), repeated for reference. Type: T, transductive; S, single image; S+aux, single image trained on an auxiliary dataset. \textit{n.r.}: not run (the official configuration of AnomalyDINO-b exceeds the 22\,GB of the inference GPU on MVTec AD~2); \textit{n.d.}: not declared for this set. Bold: best of each column within a set (rounded ties share it).}\label{tab:v6_macro}
\footnotesize
\setlength{\tabcolsep}{4.5pt}
\begin{tabular}{@{}lllrrrrr@{}}
\toprule
Set & Method & Type & \hd{AU-PRO@0.05}{(orig.)} & \hd{AU-PRO@0.30}{(512)} & I-AUROC & \hd{P-AUROC}{(512)} & \hd{P-AP}{(512)} \\
\midrule
MVTec AD~2 & \textbf{PriMuS} & T & \textbf{0.5001} & \textbf{0.7251} & \textbf{0.6912} & \textbf{0.9225} & \textbf{0.2773} \\
 & $B$ (prior) & S & 0.4219 & 0.6810 & \textbf{0.6912} & 0.8716 & 0.1935 \\
 & MuSc & T & 0.2931 & 0.5327 & 0.6310 & 0.8781 & 0.2233 \\
\cmidrule(l){2-8}
 & AnomalyDINO-b & T & \textit{n.r.} & \textit{n.r.} & \textit{n.r.} & \textit{n.r.} & \textit{n.r.} \\
 & AdaCLIP & S+aux & 0.2701 & 0.5174 & 0.5538 & 0.7746 & 0.1118 \\
 & VCP-CLIP & S+aux & 0.2600 & 0.4761 & 0.5948 & 0.8146 & 0.1458 \\
 & AA-CLIP & S+aux & 0.2483 & 0.4420 & 0.6123 & 0.8056 & 0.1292 \\
\midrule
Real-IAD C1 & \textbf{PriMuS} & T & \textbf{0.9023} & \textbf{0.9750} & \textbf{0.8880} & \textbf{0.9912} & \textbf{0.5379} \\
 & $B$ (prior) & S & 0.8069 & 0.9423 & \textbf{0.8880} & 0.9778 & 0.4709 \\
 & MuSc & T & 0.8050 & 0.9374 & 0.8674 & 0.9861 & 0.4156 \\
\cmidrule(l){2-8}
 & AnomalyDINO-b & T & 0.8476 & 0.9484 & 0.8629 & 0.9829 & 0.3352 \\
 & AdaCLIP & S+aux & 0.7064 & 0.8913 & 0.7915 & 0.9708 & 0.4105 \\
 & VCP-CLIP & S+aux & 0.6785 & 0.8848 & 0.7728 & 0.9708 & 0.3713 \\
 & AA-CLIP & S+aux & 0.4768 & 0.7528 & 0.7103 & 0.9473 & 0.2701 \\
\midrule
Real-IAD C2 & \textbf{PriMuS} & T & \textbf{0.8969} & \textbf{0.9739} & \textbf{0.8700} & \textbf{0.9921} & \textbf{0.4890} \\
 & $B$ (prior) & S & 0.7769 & 0.9323 & \textbf{0.8700} & 0.9809 & 0.4177 \\
 & MuSc & T & \textit{n.d.} & \textit{n.d.} & \textit{n.d.} & \textit{n.d.} & \textit{n.d.} \\
\cmidrule(l){2-8}
 & AnomalyDINO-b & T & 0.8417 & 0.9454 & 0.8401 & 0.9829 & 0.3106 \\
 & AdaCLIP & S+aux & \textit{n.d.} & \textit{n.d.} & \textit{n.d.} & \textit{n.d.} & \textit{n.d.} \\
 & VCP-CLIP & S+aux & 0.6660 & 0.8831 & 0.7562 & 0.9697 & 0.3362 \\
 & AA-CLIP & S+aux & 0.4013 & 0.7258 & 0.6873 & 0.9392 & 0.2034 \\
\bottomrule
\end{tabular}
\end{table}

\begin{table}[!htbp]
\centering
\caption[Paired fixed-map bootstrap of the four further baselines]{\textbf{Paired fixed-map bootstrap of the four further baselines (baseline-extension preregistration, descriptive).} Macro AU-PRO@0.05 at original resolution; 10000 replicates, seed 17, the same resamples as the earlier sealed bootstraps of each set, strata by category and label. The maps and bootstrap statistics of PriMuS and $B$ are those of the main preregistration (MVTec AD~2, Real-IAD C1) and of the replication preregistration (Real-IAD C2). 95\,\% intervals without multiplicity adjustment; no row enters a decision.}\label{tab:v6_boot}
\footnotesize
\setlength{\tabcolsep}{4pt}
\begin{tabular}{@{}llrlrlrl@{}}
\toprule
Set & Method $X$ & \multicolumn{2}{c}{Macro of $X$, 95\,\% interval} & \multicolumn{2}{c}{PriMuS $-$ $X$, 95\,\% interval} & \multicolumn{2}{c}{$B$ $-$ $X$, 95\,\% interval} \\
\midrule
MVTec AD~2 & AnomalyDINO-b & \multicolumn{6}{l}{\textit{n.r.}} \\
 & AdaCLIP & 0.2701 & \mbox{[0.2328, 0.3153]} & +0.2301 & \mbox{[0.1850, 0.2732]} & +0.1518 & \mbox{[0.0958, 0.2029]} \\
 & VCP-CLIP & 0.2600 & \mbox{[0.2217, 0.3064]} & +0.2402 & \mbox{[0.1895, 0.2911]} & +0.1619 & \mbox{[0.1022, 0.2197]} \\
 & AA-CLIP & 0.2483 & \mbox{[0.2074, 0.2940]} & +0.2518 & \mbox{[0.1996, 0.3040]} & +0.1736 & \mbox{[0.1126, 0.2338]} \\
\midrule
Real-IAD C1 & AnomalyDINO-b & 0.8476 & \mbox{[0.8430, 0.8522]} & +0.0548 & \mbox{[0.0511, 0.0585]} & $-$0.0407 & \mbox{[$-$0.0464, $-$0.0350]} \\
 & AdaCLIP & 0.7064 & \mbox{[0.6990, 0.7140]} & +0.1959 & \mbox{[0.1894, 0.2022]} & +0.1005 & \mbox{[0.0944, 0.1065]} \\
 & VCP-CLIP & 0.6785 & \mbox{[0.6710, 0.6859]} & +0.2238 & \mbox{[0.2175, 0.2303]} & +0.1284 & \mbox{[0.1228, 0.1341]} \\
 & AA-CLIP & 0.4768 & \mbox{[0.4687, 0.4848]} & +0.4255 & \mbox{[0.4180, 0.4331]} & +0.3301 & \mbox{[0.3224, 0.3378]} \\
\midrule
Real-IAD C2 & AnomalyDINO-b & 0.8417 & \mbox{[0.8370, 0.8463]} & +0.0552 & \mbox{[0.0519, 0.0585]} & $-$0.0648 & \mbox{[$-$0.0700, $-$0.0595]} \\
 & AdaCLIP & \multicolumn{6}{l}{\textit{n.d.}} \\
 & VCP-CLIP & 0.6660 & \mbox{[0.6595, 0.6725]} & +0.2309 & \mbox{[0.2255, 0.2364]} & +0.1109 & \mbox{[0.1056, 0.1163]} \\
 & AA-CLIP & 0.4013 & \mbox{[0.3938, 0.4088]} & +0.4956 & \mbox{[0.4882, 0.5030]} & +0.3755 & \mbox{[0.3678, 0.3835]} \\
\bottomrule
\end{tabular}
\end{table}

\begin{table}[!htbp]
\centering
\caption[Sealed MVTec AD~2, four further baselines: per-category AU-PRO@0.05]{\textbf{Sealed MVTec AD~2, four further baselines: per-category AU-PRO@0.05 at original resolution.} Baseline-extension preregistration, descriptive. PriMuS and $B$: main preregistration, for reference (Table~\ref{tab:mv_percat}). \textit{n.r.}: not run (memory). Bold: best of each column (rounded ties share it).}\label{tab:v6_mv_percat}
\footnotesize
\setlength{\tabcolsep}{4pt}
\begin{tabular}{@{}lrrrrrrrrr@{}}
\toprule
Method & can & fabric & fruit\_jelly & rice & sheet\_metal & vial & wallplugs & walnuts & \textbf{Macro} \\
\midrule
\textbf{PriMuS} & \textbf{0.214} & \textbf{0.467} & \textbf{0.326} & \textbf{0.699} & \textbf{0.390} & 0.666 & \textbf{0.584} & \textbf{0.654} & \textbf{0.500} \\
$B$ (prior) & 0.213 & 0.337 & 0.233 & 0.666 & 0.332 & 0.548 & 0.502 & 0.543 & 0.422 \\
\midrule
AnomalyDINO-b & \textit{n.r.} & \textit{n.r.} & \textit{n.r.} & \textit{n.r.} & \textit{n.r.} & \textit{n.r.} & \textit{n.r.} & \textit{n.r.} & \textit{n.r.} \\
AdaCLIP & 0.000 & 0.290 & 0.215 & 0.467 & 0.094 & 0.598 & 0.131 & 0.366 & 0.270 \\
VCP-CLIP & 0.000 & 0.206 & 0.130 & 0.433 & 0.121 & \textbf{0.667} & 0.107 & 0.416 & 0.260 \\
AA-CLIP & 0.000 & 0.189 & 0.268 & 0.325 & 0.120 & 0.656 & 0.043 & 0.386 & 0.248 \\
\midrule
$N$ / anomalous & 162/90 & 156/90 & 80/60 & 132/90 & 114/90 & 140/105 & 150/90 & 150/90 & 1084 \\
\bottomrule
\end{tabular}
\end{table}

\begin{table}[!htbp]
\centering
\caption[Sealed Real-IAD C1, four further baselines: per-category AU-PRO@0.05]{\textbf{Sealed Real-IAD C1, four further baselines: per-category AU-PRO@0.05 at original resolution.} Baseline-extension preregistration, descriptive. PriMuS and $B$: main preregistration, for reference (Table~\ref{tab:ri_percat}). $N$/an.: test images / anomalous images of the category. Bold: best of each row (rounded ties share it).}\label{tab:v6_ri_percat}
\footnotesize
\setlength{\tabcolsep}{5pt}
\begin{tabular}{@{}llrrrrrr@{}}
\toprule
Category & $N$/an. & \textbf{PriMuS} & $B$ (prior) & AnomalyDINO-b & AdaCLIP & VCP-CLIP & AA-CLIP \\
\midrule
audiojack & 611/213 & \textbf{0.904} & 0.778 & 0.863 & 0.663 & 0.576 & 0.356 \\
bottle\_cap & 633/264 & 0.894 & 0.775 & \textbf{0.915} & 0.751 & 0.596 & 0.391 \\
button\_battery & 708/417 & \textbf{0.788} & 0.682 & 0.767 & 0.494 & 0.519 & 0.341 \\
end\_cap & 713/424 & \textbf{0.889} & 0.748 & 0.762 & 0.451 & 0.341 & 0.126 \\
eraser & 624/235 & \textbf{0.962} & 0.935 & 0.909 & 0.884 & 0.873 & 0.769 \\
fire\_hood & 587/169 & \textbf{0.957} & 0.946 & 0.899 & 0.930 & 0.883 & 0.734 \\
mint & 755/450 & \textbf{0.748} & 0.550 & 0.642 & 0.433 & 0.366 & 0.206 \\
mounts & 625/240 & \textbf{0.978} & 0.970 & 0.931 & 0.964 & 0.938 & 0.840 \\
pcb & 723/445 & \textbf{0.913} & 0.697 & 0.821 & 0.626 & 0.465 & 0.311 \\
phone\_battery & 650/301 & \textbf{0.967} & 0.829 & 0.939 & 0.767 & 0.766 & 0.597 \\
plastic\_nut & 560/118 & \textbf{0.968} & 0.811 & 0.951 & 0.698 & 0.692 & 0.517 \\
plastic\_plug & 630/262 & \textbf{0.971} & 0.923 & 0.911 & 0.794 & 0.691 & 0.522 \\
porcelain\_doll & 598/196 & \textbf{0.979} & 0.927 & 0.923 & 0.899 & 0.919 & 0.620 \\
regulator & 543/66 & \textbf{0.966} & 0.906 & 0.952 & 0.420 & 0.473 & 0.063 \\
rolled\_strip\_base & 759/509 & \textbf{0.981} & 0.956 & 0.947 & 0.920 & 0.868 & 0.651 \\
sim\_card\_set & 701/396 & \textbf{0.972} & 0.960 & 0.915 & 0.925 & 0.938 & 0.634 \\
switch & 743/477 & 0.789 & 0.505 & \textbf{0.861} & 0.579 & 0.452 & 0.275 \\
tape & 622/225 & \textbf{0.990} & 0.982 & 0.971 & 0.958 & 0.967 & 0.877 \\
terminalblock & 701/393 & \textbf{0.959} & 0.874 & 0.936 & 0.777 & 0.744 & 0.678 \\
toothbrush & 728/456 & \textbf{0.874} & 0.795 & 0.722 & 0.673 & 0.709 & 0.352 \\
toy & 754/504 & 0.686 & 0.592 & \textbf{0.747} & 0.561 & 0.574 & 0.317 \\
toy\_brick & 631/261 & 0.789 & \textbf{0.798} & 0.633 & 0.684 & 0.723 & 0.503 \\
transistor1 & 734/469 & \textbf{0.793} & 0.720 & 0.591 & 0.423 & 0.439 & 0.231 \\
u\_block & 562/126 & \textbf{0.986} & 0.964 & 0.963 & 0.871 & 0.852 & 0.451 \\
usb & 656/303 & \textbf{0.946} & 0.632 & 0.892 & 0.700 & 0.628 & 0.322 \\
usb\_adaptor & 641/280 & \textbf{0.954} & 0.714 & 0.897 & 0.674 & 0.501 & 0.268 \\
vcpill & 606/208 & 0.880 & \textbf{0.890} & 0.816 & 0.541 & 0.729 & 0.613 \\
wooden\_beads & 696/392 & 0.703 & 0.549 & \textbf{0.854} & 0.428 & 0.413 & 0.165 \\
woodstick & 558/116 & 0.961 & \textbf{0.963} & 0.871 & 0.912 & 0.923 & 0.823 \\
zipper & 750/500 & \textbf{0.921} & 0.836 & 0.626 & 0.793 & 0.797 & 0.750 \\
\midrule
\textbf{Macro} & 19802 & \textbf{0.902} & 0.807 & 0.848 & 0.706 & 0.679 & 0.477 \\
\bottomrule
\end{tabular}
\end{table}

\begin{table}[!htbp]
\centering
\caption[Sealed Real-IAD C2, four further baselines: per-category AU-PRO@0.05]{\textbf{Sealed Real-IAD C2, four further baselines: per-category AU-PRO@0.05 at original resolution.} Baseline-extension preregistration, descriptive. PriMuS and $B$: replication preregistration, for reference (Table~\ref{tab:c2_percat}). AdaCLIP was not declared for this set. $N$/an.: test images / anomalous images of the category. Bold: best of each row (rounded ties share it).}\label{tab:v6_c2_percat}
\footnotesize
\setlength{\tabcolsep}{5pt}
\begin{tabular}{@{}llrrrrr@{}}
\toprule
Category & $N$/an. & \textbf{PriMuS} & $B$ (prior) & AnomalyDINO-b & VCP-CLIP & AA-CLIP \\
\midrule
audiojack & 763/286 & \textbf{0.895} & 0.681 & 0.844 & 0.438 & 0.228 \\
bottle\_cap & 757/323 & \textbf{0.981} & 0.939 & 0.957 & 0.809 & 0.482 \\
button\_battery & 758/433 & \textbf{0.823} & 0.671 & 0.748 & 0.560 & 0.398 \\
end\_cap & 761/444 & \textbf{0.866} & 0.641 & 0.836 & 0.318 & 0.144 \\
eraser & 767/303 & \textbf{0.970} & 0.939 & 0.927 & 0.934 & 0.811 \\
fire\_hood & 754/274 & \textbf{0.947} & 0.918 & 0.906 & 0.847 & 0.499 \\
mint & 894/450 & \textbf{0.830} & 0.749 & 0.719 & 0.333 & 0.130 \\
mounts & 760/317 & \textbf{0.949} & 0.920 & 0.908 & 0.688 & 0.386 \\
pcb & 755/459 & \textbf{0.917} & 0.679 & 0.796 & 0.525 & 0.304 \\
phone\_battery & 758/322 & \textbf{0.957} & 0.776 & 0.919 & 0.698 & 0.497 \\
plastic\_nut & 751/249 & \textbf{0.964} & 0.828 & 0.923 & 0.704 & 0.213 \\
plastic\_plug & 756/280 & \textbf{0.944} & 0.723 & 0.851 & 0.758 & 0.180 \\
porcelain\_doll & 758/206 & \textbf{0.927} & 0.854 & 0.798 & 0.854 & 0.368 \\
regulator & 771/236 & \textbf{0.894} & 0.748 & 0.756 & 0.445 & 0.142 \\
rolled\_strip\_base & 761/506 & \textbf{0.968} & 0.867 & 0.939 & 0.891 & 0.624 \\
sim\_card\_set & 757/404 & \textbf{0.971} & 0.959 & 0.919 & 0.932 & 0.621 \\
switch & 764/367 & 0.740 & 0.466 & \textbf{0.899} & 0.409 & 0.244 \\
tape & 770/222 & \textbf{0.978} & 0.952 & 0.969 & 0.875 & 0.627 \\
terminalblock & 766/409 & \textbf{0.976} & 0.807 & 0.933 & 0.846 & 0.541 \\
toothbrush & 756/461 & \textbf{0.699} & 0.667 & 0.412 & 0.590 & 0.424 \\
toy & 755/415 & 0.809 & 0.573 & \textbf{0.825} & 0.497 & 0.219 \\
toy\_brick & 754/308 & \textbf{0.767} & 0.763 & 0.713 & 0.682 & 0.334 \\
transistor1 & 751/445 & \textbf{0.743} & 0.511 & 0.619 & 0.453 & 0.368 \\
u\_block & 748/257 & \textbf{0.948} & 0.905 & 0.890 & 0.826 & 0.621 \\
usb & 764/361 & \textbf{0.927} & 0.584 & 0.812 & 0.546 & 0.227 \\
usb\_adaptor & 772/369 & \textbf{0.972} & 0.852 & 0.918 & 0.756 & 0.347 \\
vcpill & 753/255 & \textbf{0.905} & 0.858 & 0.867 & 0.705 & 0.586 \\
wooden\_beads & 783/224 & 0.792 & 0.705 & \textbf{0.898} & 0.604 & 0.399 \\
woodstick & 750/141 & 0.914 & 0.899 & \textbf{0.923} & 0.801 & 0.349 \\
zipper & 750/437 & \textbf{0.936} & 0.873 & 0.825 & 0.661 & 0.727 \\
\midrule
\textbf{Macro} & 22917 & \textbf{0.897} & 0.777 & 0.842 & 0.666 & 0.401 \\
\bottomrule
\end{tabular}
\end{table}

\begin{table}[!htbp]
\centering
\caption[Sealed MVTec AD~2, four further baselines: AU-PRO@0.05 per lighting variant]{\textbf{Sealed MVTec AD~2, four further baselines: AU-PRO@0.05 at original resolution per lighting variant.} Macro over the categories that contain the variant, with category thresholds fixed from the full category (same definition as Table~7 of the main text, whose PriMuS and $B$ rows are repeated for reference). Baseline-extension preregistration, descriptive. A cell would be reported as \textit{n.r.} if a per-variant curve did not reach an FPR of 0.05; no such cell occurred for the three methods. AnomalyDINO-b was not run on MVTec AD~2 (memory). Variants with fewer categories are not comparable with the others. Bold: best of each column (rounded ties share it).}\label{tab:v6_variants}
\footnotesize
\begin{tabular}{@{}lrrrrrrr@{}}
\toprule
Method & regular & overexposed & underexposed & shift\_1 & shift\_2 & shift\_3 & shift\_4 \\
\midrule
\textbf{PriMuS} & \textbf{0.499} & \textbf{0.501} & \textbf{0.489} & \textbf{0.511} & \textbf{0.522} & \textbf{0.539} & \textbf{0.667} \\
$B$ (prior) & 0.418 & 0.419 & 0.413 & 0.430 & 0.453 & 0.458 & 0.545 \\
\midrule
AdaCLIP & 0.271 & 0.265 & 0.270 & 0.266 & 0.288 & 0.294 & 0.563 \\
VCP-CLIP & 0.257 & 0.253 & 0.255 & 0.253 & 0.290 & 0.297 & 0.639 \\
AA-CLIP & 0.240 & 0.238 & 0.244 & 0.246 & 0.252 & 0.261 & 0.665 \\
AnomalyDINO-b & \multicolumn{7}{l}{\textit{not run (memory)}} \\
\midrule
Categories / images & 8 / 184 & 8 / 184 & 8 / 184 & 8 / 184 & 7 / 164 & 7 / 164 & 1 / 20 \\
\bottomrule
\end{tabular}
\end{table}